\documentclass[10pt,twocolumn,letterpaper]{article}

\usepackage[pagenumbers]{cvpr}

\usepackage{booktabs}
\usepackage{array}
\usepackage{subcaption}
\usepackage{amsmath}
\usepackage{amssymb}
\usepackage{colortbl}
\usepackage{placeins}

\definecolor{cvprblue}{rgb}{0.21,0.49,0.74}
\usepackage[pagebackref,breaklinks,colorlinks,allcolors=cvprblue]{hyperref}
\hypersetup{
  pdftitle={TrustGS: Trustworthy 3D Gaussian Splatting via Uncertainty-Modulated Rendering},
  pdfauthor={Teng Wang, Teng Yan, Zhiyuan Huang, Zhaoyu Yang, Zhenchao Qi, Bingzhuo Zhong}
}

\def\confName{CVPR}
\def\confYear{2027}

\definecolor{bestcolor}{RGB}{255,204,153}%
\definecolor{secondcolor}{RGB}{255,242,153}%

\begin{document}

\title{TrustGS: Trustworthy 3D Gaussian Splatting via Uncertainty-Modulated Rendering}
\author{
Teng Wang\textsuperscript{1} \quad
Teng Yan\textsuperscript{1} \quad
Zhiyuan Huang\textsuperscript{1} \\
Zhaoyu Yang\textsuperscript{1} \quad
Zhenchao Qi\textsuperscript{1} \quad
Bingzhuo Zhong\textsuperscript{1,*} \\[0.5em]
\textsuperscript{1}The Hong Kong University of Science and Technology (Guangzhou), Guangzhou, China\\
{\small\texttt{bingzhuoz@hkust-gz.edu.cn}}\\[-0.15em]
{\small\textsuperscript{*}Corresponding author}
}

\maketitle

\begin{abstract}
\normalfont

3D Gaussian Splatting (3DGS) renders each pixel via alpha-compositing, whose weights form a proper probability distribution over the Gaussians along a ray. We show the resulting mixture variance $\hat{U}=\mathbb{E}[c^2]-\mathbb{E}[c]^2$ is exactly the disagreement of a weighted ensemble of per-ray scene hypotheses -- the 3DGS analogue of deep-ensemble predictive variance -- giving 3DGS a parameter-free, single-forward-pass uncertainty signal. We derive its complete analytic gradient through the compositing transmittance recursion, making $\hat{U}$ trainable, and calibrate it with a stop-gradient heteroscedastic negative-log-likelihood that prevents the model from inflating uncertainty to escape hard pixels. Across ten Deblur-NeRF motion-blur scenes and seven defocus-blur scenes, calibration improves both the correlation between $\hat{U}$ and true per-pixel error and its calibration quality (AUSE) on every scene with a paired comparison available, while also improving reconstruction quality; the raw, uncalibrated signal is only on par with free image-gradient heuristics, which collapse in low-edge regions where $\hat{U}$ does not. This calibrated, reference-free uncertainty further enables ranking novel views by expected quality without ground truth, a capability standard photometric metrics cannot offer. A controlled ablation shows heuristic image-trust weighting is a net negative for held-out reconstruction and calibration under held-out test-view evaluation, and we omit it from the final configuration.
\end{abstract}

\section{Introduction}

Reconstruction of 3D scenes from images is a fundamental problem in computer vision and robotics, with applications from autonomous navigation to cultural-heritage preservation. 3D Gaussian Splatting (3DGS)~\cite{kerbl20233d} has emerged as a leading approach, representing scenes as explicit Gaussian primitives that enable real-time differentiable rendering via rasterization, in contrast to the costly volumetric ray marching required by implicit representations such as NeRF~\cite{mildenhall2021nerf}.

\begin{figure}[t]
    \centering
    \includegraphics[width=\linewidth]{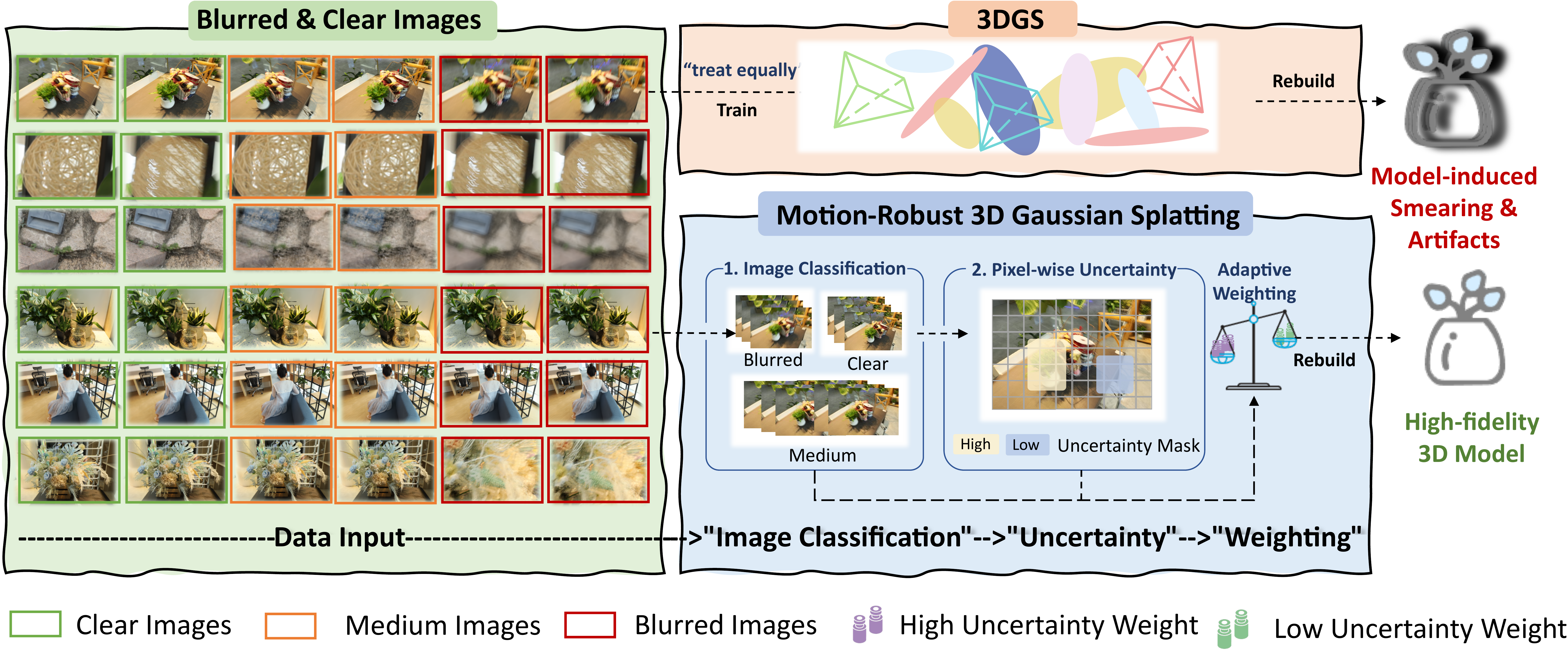}
    \caption{Overview of our approach. Given degraded (e.g., blurred) inputs, we employ hierarchical quality-aware weighting and pixel-level uncertainty estimation to reconstruct sharp 3D scenes with artifact-free novel views.}
    \label{fig:introduction}
\end{figure}

Despite this efficiency, 3DGS is vulnerable to a common real-world nuisance: motion blur. Because 3DGS trains by minimizing photometric loss against each observed image, blurred training frames force the model to reproduce blur artifacts rather than recover the underlying sharp geometry -- a failure mode especially acute in handheld capture, mobile robotics, and high-speed imaging, where classical Structure-from-Motion pipelines~\cite{schonberger2016structure} likewise struggle because blur violates the sharp-feature assumptions of feature matching. The core difficulty is disentangling geometry from degradation when blur severity varies across frames: treating all training images equally, as standard 3DGS does, under-uses clear frames while letting blurred ones inject artifacts.

We address this with \textbf{TrustGS}, a 3DGS framework built around a calibrated, parameter-free per-pixel uncertainty signal computed inside the rasterizer. Our contributions are fourfold.

\noindent\textbf{\textit{An ensemble-variance identity for 3DGS uncertainty}} (Section~\ref{sec:uncertainty-loss}): the alpha-compositing weights $w_j=\alpha_jT_j$ (plus background) sum to exactly 1, defining a proper categorical distribution over the Gaussians intersecting a ray; the rendered color is its expectation and $\hat{U}$ is its variance -- the 3DGS analogue of deep-ensemble predictive variance~\cite{lakshminarayanan2017simple}, rather than an ad hoc heuristic.

\noindent\textbf{\textit{A complete analytic gradient}} (Appendix~\ref{sec:uncertainty-derivation}): we derive and implement in CUDA the full gradient of $\hat{U}$ through the compositing transmittance recursion, making it trainable rather than merely observable; an incomplete gradient causes runaway densification and out-of-memory failure (Section~\ref{sec:ablation}). Finite differences verify the position, color, and opacity paths; scale and rotation are explicitly excluded from this numerical verification because the shared base-renderer covariance-backward path does not match finite differences.

\noindent\textbf{\textit{Stop-gradient heteroscedastic calibration}} (Section~\ref{sec:uncertainty-loss}): a two-branch heteroscedastic negative-log-likelihood~\cite{kendall2017uncertainties} that reweights the photometric loss using a frozen $\hat{U}$ while separately fitting $\hat{U}$ to a frozen residual, so the model cannot inflate uncertainty to escape hard pixels -- responsible for essentially all of the method's calibration quality.

\noindent\textbf{\textit{Reference-free downstream evaluation}} (Section~\ref{sec:ablation}): the calibrated $\hat{U}$ ranks held-out novel views by expected quality with no ground truth available, a capability plain photometric metrics cannot offer.

The hierarchical trust-weighting heuristics are evaluated in Section~\ref{sec:ablation} under held-out test-view evaluation and found to be net-negative; they are excluded from the final configuration (Section~\ref{sec:adaptive-weighting}, Appendix~\ref{sec:adaptive-weighting-appendix}).

\section{Related Work}
\label{sec:related-work}

\textbf{Neural 3D Scene Representation.} NeRF~\cite{mildenhall2021nerf} pioneered neural 3D scene representation via volumetric MLPs but requires dense ray sampling and long training times. 3D Gaussian Splatting (3DGS)~\cite{kerbl20233d} addresses this with explicit Gaussian primitives rendered through efficient rasterization; extensions cover surface-aligned representations~\cite{guedon2024sugar}, dynamic scenes~\cite{luiten2024dynamic}, and large-scale reconstruction~\cite{chen2024vast}. Robust handling of degraded input images, however, remains largely unexplored, with most methods assuming sharp captures.

\textbf{Blur Handling in 3D Reconstruction.} For NeRF, Deblur-NeRF~\cite{ma2022deblur} learns camera trajectories to model blur and DP-NeRF~\cite{lee2023dp} adds depth-aware deblurring. For 3DGS, Deblur-GS~\cite{deblur3dgs} models motion explicitly, BAGS~\cite{peng2024bags} performs bundle-adjusted sub-frame pose optimization, and BAD-Gaussians~\cite{zhao2024badgaussians} jointly estimates camera trajectory and radiance field. These methods target motion blur specifically via sub-frame pose modeling and generally lack uncertainty quantification for robust optimization under general degradation.

\textbf{Uncertainty Estimation.} Li~\etal~\cite{li2024variational} propose variational multi-scale Gaussians for ambiguous regions; Aira~\etal~\cite{aira2025modeling} model aleatoric/epistemic uncertainty via stochastic Gaussian parameters; Sun~\etal~\cite{sun2024uncertainty} apply uncertainty-guided optimal transport for sparse-view reconstruction. We instead exploit uncertainty at the pixel level to assess per-pixel reliability across heterogeneous-quality training images.

\begin{figure*}[t]
    \centering
    \includegraphics[width=\linewidth]{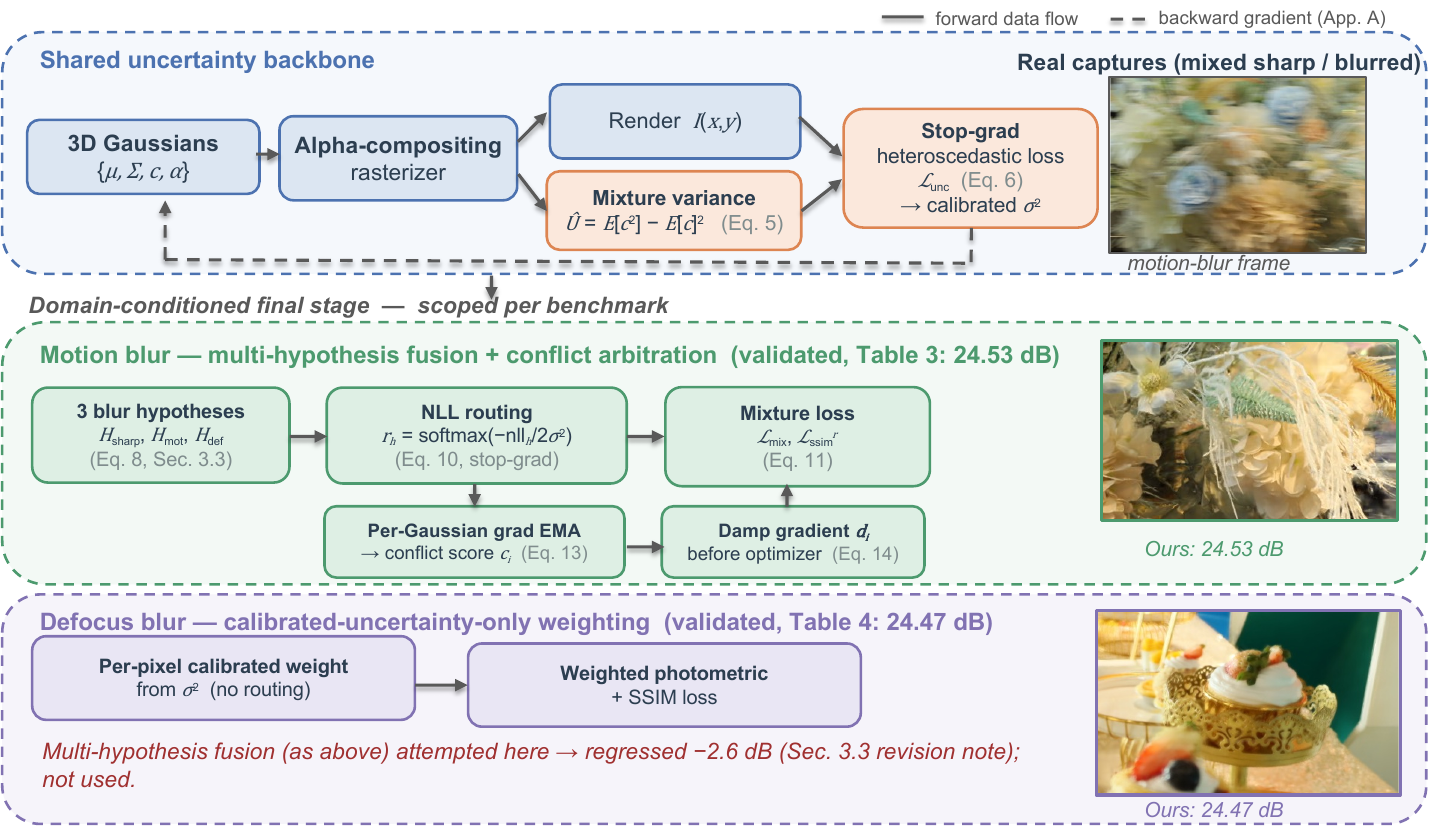}
    \caption{TrustGS pipeline. A shared backbone renders each view and its mixture-variance uncertainty $\hat{U}$ from the same alpha-compositing pass, calibrated into $\sigma^2$ (using continuous uncertainty in place of discrete classifier/mask weighting). Two frozen, domain-conditioned final stages follow: on motion blur (top), $\sigma^2$ drives per-pixel routing among three blur hypotheses plus gradient-conflict arbitration (Table~\ref{tab:deblur-nerf-full}: 24.53\,dB); on defocus blur (bottom), we retain calibrated per-pixel weighting alone, since the motion-blur configuration regresses substantially there (Table~\ref{tab:defocus-benchmark}: 24.47\,dB).}
    \label{fig:pipeline}
\end{figure*}

\section{Preliminaries}
\label{sec:preliminaries}

\noindent\textbf{3D Gaussian Splatting}~\cite{kerbl20233d}\textbf{.} A scene is represented as a set of 3D Gaussian primitives, each defined by a center $\mathbf{\mu}_i \in \mathbb{R}^3$, a full 3D covariance $\Sigma_i$, view-dependent color $\mathbf{c}_i$ (encoded via spherical harmonics), and opacity $\alpha_i \in [0,1]$. To guarantee positive semi-definiteness, the covariance is factored as
\begin{equation}
  \Sigma_i = R_i S_i S_i^\top R_i^\top,
  \label{eq:covariance}
\end{equation}
where $R_i$ is a rotation matrix and $S_i = \mathrm{diag}(s_x, s_y, s_z)$ contains the anisotropic scales. Under a perspective camera with view matrix $W$, $\Sigma_i$ is projected to a 2D covariance $\Sigma_i^{2D} = J W \Sigma_i W^\top J^\top$, where $J$ is the local affine approximation of the projection. The rendered color in pixel $(x,y)$ is obtained by depth-sorted alpha compositing:
\begin{equation}
  C(x,y) = \sum_{i} c_i\,\alpha_i\, G_i^{2D}(x,y) \prod_{j<i}\!\bigl(1-\alpha_j G_j^{2D}(x,y)\bigr),
  \label{eq:rendering}
\end{equation}
where $G_i^{2D}$ is the projected 2D Gaussian. All parameters are optimized end-to-end through photometric loss $\mathcal{L} = (1-\lambda)\mathcal{L}_1 + \lambda\mathcal{L}_\text{D-SSIM}$ between rendered and ground-truth images, together with adaptive Gaussian densification.

\noindent\textbf{Image Degradation in 3DGS Optimization.}
Real-world training images are heterogeneous in quality. A degraded observation can be modeled as $B(x,y) = \mathcal{D}(C(x,y))$, where $C(x,y)$ is the ideal sharp image and $\mathcal{D}$ subsumes any degradation (motion blur, defocus, sensor noise, or combinations). Standard 3DGS minimizes photometric loss against $B$ directly, forcing Gaussians to reproduce degradation artifacts rather than the underlying sharp geometry -- motivating our reliability-aware optimization, which down-weights degraded observations without an explicit model of the degradation type.

\section{Method}
\label{sec:method}

TrustGS addresses heterogeneous image quality through a two-tier hierarchical reliability mechanism: image-level quality-aware weighting (Section~\ref{sec:adaptive-weighting}) and pixel-level uncertainty-modulated loss (Section~\ref{sec:uncertainty-loss}), unified in a single training objective (Section~\ref{sec:training-integration}). Figure~\ref{fig:pipeline} illustrates the overall pipeline.

\subsection{Adaptive Quality-Aware Weighting}
\label{sec:adaptive-weighting}

Under a leakage-free held-out evaluation protocol (Section~\ref{sec:eval-protocol-fix}), removing the entire heuristic stack described in this section (Table~\ref{tab:smart-trust-removal}) \emph{improves} both reconstruction quality and uncertainty calibration, so we exclude it from the final configuration and describe it here as an ablation baseline (full equations in Appendix~\ref{sec:adaptive-weighting-appendix}); Section~\ref{sec:uncertainty-loss} describes the calibrated mechanism used in the final configuration.

When training images span a wide quality range, treating all frames equally causes Gaussians to overfit degradation artifacts. The heuristic weighting mechanism scores each image's sharpness from four complementary indicators (high-frequency spectral energy, Sobel gradient variance, Laplacian variance, and band-pass spectral power~\cite{pertuz2013analysis,sobel1968isotropic,canny2009computational}), fuses them into a single score $S_{\text{overall}}$ (Eq.~\ref{eq:multi-scale-sharpness}, Appendix~\ref{sec:adaptive-weighting-appendix}), and uses a three-level quantile-and-consensus rule to identify a ``clear'' image subset $\mathcal{I}_{\text{clear}}$. Clear images then receive an up-weighted training loss (Eq.~\ref{eq:weight-clear}, Appendix~\ref{sec:adaptive-weighting-appendix}) and blurred/medium images a down-weighted one, with the sharpness threshold itself re-derived at each training step from the current per-pixel uncertainty distribution $\hat{U}$ (Eq.~\ref{eq:threshold}, $\rho{=}0.5$).

\subsection{Uncertainty-Modulated Loss Function}
\label{sec:uncertainty-loss}

Image-level weighting cannot handle degradation local to part of a frame, so we add a pixel-level uncertainty signal: the per-pixel color variance of the Gaussian mixture, high where overlapping Gaussians disagree in color, which correlates with degraded or floater-contaminated regions without requiring explicit degradation modeling.

Building on Eq.~\ref{eq:rendering}, we define pixel-dependent Gaussian contribution weights:
\begin{equation}
w_j(x,y) = \alpha_j G_j(x,y) T_j(x,y), \label{eq:pixel_weights}
\end{equation}
where $\alpha_j$, $G_j$, and $T_j$ are the per-Gaussian opacity, projected Gaussian, and transmittance.

We take $w_{\text{bg}}(x,y) \triangleq T_{\text{final}}(x,y)$, the residual transmittance after the last Gaussian -- the implicit background term standard alpha compositing already carries. The telescoping transmittance recursion $T_{j+1}=T_j(1-\alpha_j G_j)$, $T_0=1$, guarantees $\sum_k w_k(x,y) + w_{\text{bg}}(x,y) = 1$ as an algebraic identity for any $(\alpha_j, G_j)$, so
\begin{equation}
p_j(x,y) \triangleq w_j(x,y), \qquad p_{\text{bg}}(x,y) \triangleq w_{\text{bg}}(x,y)
\label{eq:normalized_weights}
\end{equation}
already sum to 1 without normalization; the $p$ notation simply makes the categorical reading explicit. The pixel color expectation is then
\begin{equation}
\mathbb{E}[I(x,y)] = \sum_j p_j(x,y) c_j + p_{\text{bg}}(x,y) c_{\text{bg}}, \label{eq:color_expectation}
\end{equation}
where $c_{\text{bg}}$ is the background color, and the uncertainty (per-channel variance) is the mixture variance
\begin{equation}
\begin{aligned}
\hat{U}(x,y) = \sum_j p_j(x,y) c_j^2 + p_{\text{bg}}(x,y) c_{\text{bg}}^2 - \left(\mathbb{E}\!\left[I(x,y)\right]\right)^2.
\end{aligned}
\label{eq:uncertainty}
\end{equation}
Because $\{p_j,p_{\text{bg}}\}$ is a proper categorical distribution over the scene hypotheses (Gaussian colors, plus background) explaining the ray at $(x,y)$, Eq.~\ref{eq:color_expectation} is exactly its mean and Eq.~\ref{eq:uncertainty} exactly its variance: $\hat{U}$ is the predictive variance of a weighted ensemble of per-ray hypotheses, directly analogous to deep-ensemble uncertainty~\cite{lakshminarayanan2017simple}. Multi-view-consistent supervision pulls overlapping Gaussians' colors toward agreement, collapsing the mixture toward a point mass ($\hat{U}\to0$); where supervision conflicts across views (blur, pose error), this collapse is prevented and $\hat{U}$ stays high.

\textbf{From proxy to prediction: why $\hat{U}$ must be calibrated, not just observed.} A fixed-weight formulation uses $\hat{U}$ only as a fixed, non-trained reliability weight, $w(x,y)=1/(\hat{U}(x,y)+\epsilon)$ clipped to $[0,w_{\max}]$, gating a masked-and-weighted loss (Eq.~\ref{eq:masked_weighted}). Because gradients never flow into $\hat{U}$ itself, nothing forces it to track true reconstruction error, and (Section~\ref{sec:ablation}) it does not reliably do so -- raw $\hat{U}$ is only on par with free image-heuristic error predictors. We instead make $\hat{U}$ \emph{trainable}: Appendix~\ref{sec:uncertainty-derivation} derives its complete gradient through the compositing transmittance recursion, and Section~\ref{sec:ablation} shows the incomplete (non-recursive) gradient causes runaway densification and out-of-memory failure once $\hat{U}$ is optimized against a real target -- this correctness is a precondition for the calibrated formulation to be trainable at all.

\textbf{Stop-Gradient Heteroscedastic Calibration.} We adopt the heteroscedastic aleatoric-uncertainty formulation~\cite{kendall2017uncertainties}, treating $\sigma^2(x,y) \triangleq \mathrm{clamp}(\hat{U}(x,y), \sigma^2_{\min}, \sigma^2_{\max})$ as the predicted per-pixel noise variance, split into two branches with complementary stop-gradients so the model cannot inflate $\sigma^2$ to escape hard pixels:
\begin{equation}
\begin{aligned}
\mathcal{L}_{\text{unc}}
={}& \underbrace{
\frac{\lVert I_{\text{rendered}}-I_{\text{gt}}\rVert^2}
{2\,\mathrm{sg}[\sigma^2]}}
_{\text{(a) image fit}} \\
&+ \underbrace{
\frac{\mathrm{sg}\!\left[\lVert I_{\text{rendered}}-I_{\text{gt}}\rVert^2\right]}
{2\,\sigma^2}
+ \frac12\log\sigma^2}
_{\text{(b) variance fit}},
\end{aligned}
\label{eq:hetero-loss}
\end{equation}
where $\mathrm{sg}[\cdot]$ denotes stop-gradient: branch (a) improves the image under a frozen confidence weighting and cannot move $\sigma^2$; branch (b) can only fit $\sigma^2$ to a residual it cannot itself shrink. A naively coupled NLL (one live $\sigma^2$ shared by both terms) instead lets the model inflate uncertainty to avoid fitting hard pixels, degrading reconstruction quality (Section~\ref{sec:ablation}). The final term added to the objective is $\lambda_{\text{unc}}(t)\,\mathcal{L}_{\text{unc}}$, with $\lambda_{\text{unc}}(t)$ a warm-up schedule.

\textbf{Adaptive Loss Computation.} Following the original 3DGS framework~\cite{kerbl20233d}, we adopt a combination of L1 and SSIM losses as the base reconstruction objective, optionally combined with the image-level quality weighting of Section~\ref{sec:adaptive-weighting} via the masked-and-weighted variants $\mathcal{L}_{1}^{M,w}$, $\mathcal{L}_{\text{ssim}}^{M,w}$:
\begin{equation}
\begin{aligned}
\mathcal{L}_{\text{masked\_weighted}} = (1-\lambda_{\text{dssim}})\, \mathcal{L}_{1}^{M,w} + \lambda_{\text{dssim}} \mathcal{L}_{\text{ssim}}^{M,w}
\end{aligned}
\label{eq:masked_weighted}
\end{equation}
where, based on the ablation results above, we set $M\equiv 1$ and $w\equiv 1$ (i.e., no image-level masking/weighting) based on the ablation evidence in Section~\ref{sec:ablation}; $\mathcal{L}_{\text{unc}}$ (Eq.~\ref{eq:hetero-loss}) is added on top of $\mathcal{L}_{\text{masked\_weighted}}$ as described in Section~\ref{sec:training-integration}.
\begin{figure}[!htbp]
    \centering
    \begin{minipage}[b]{0.45\linewidth}
        \centering
        \includegraphics[width=\linewidth]{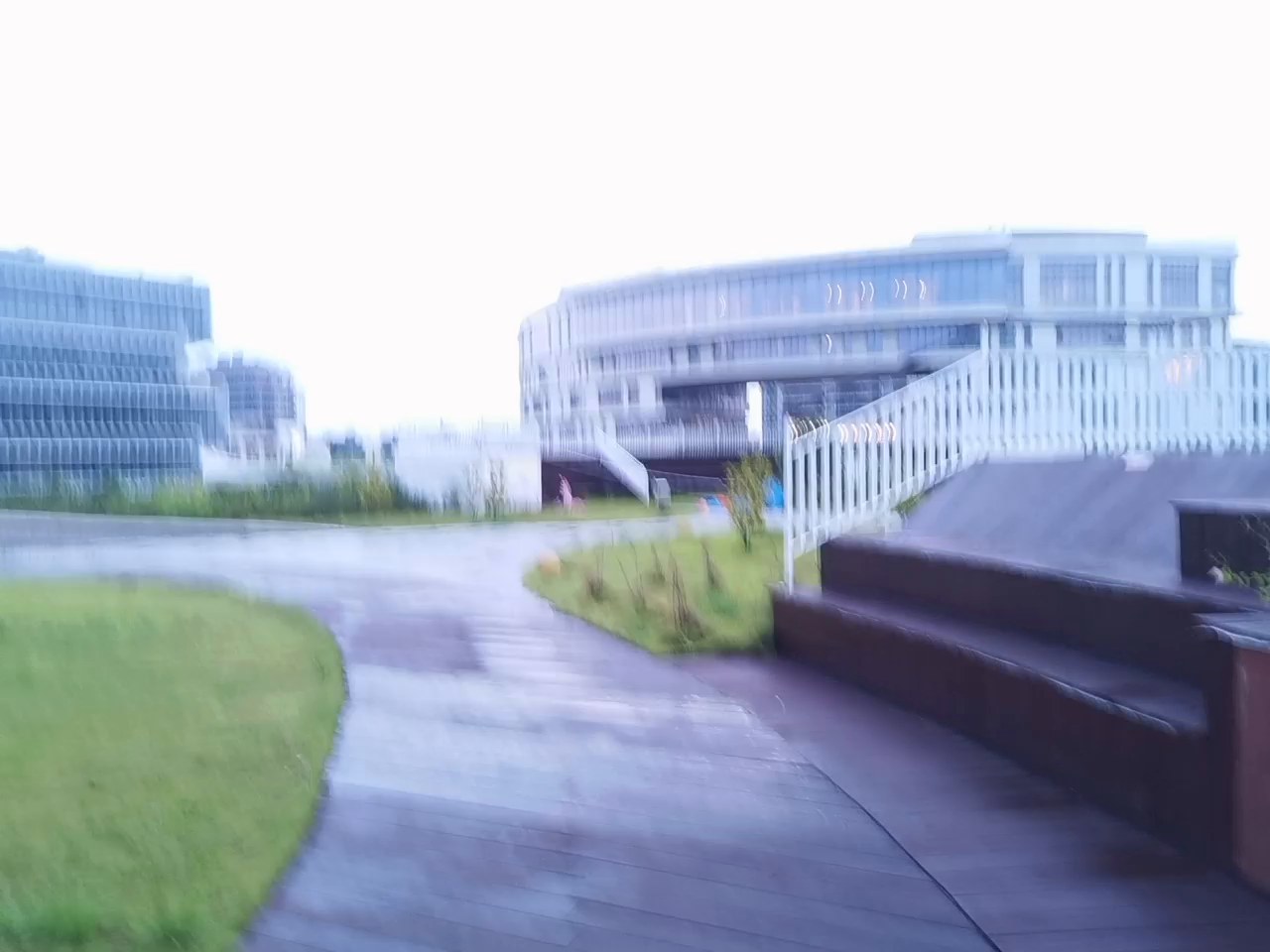}\\[-0.4em]
        {\tiny Input RGB}
    \end{minipage}%
    \hspace{0.02\linewidth}%
    \begin{minipage}[b]{0.45\linewidth}
        \centering
        \includegraphics[width=\linewidth]{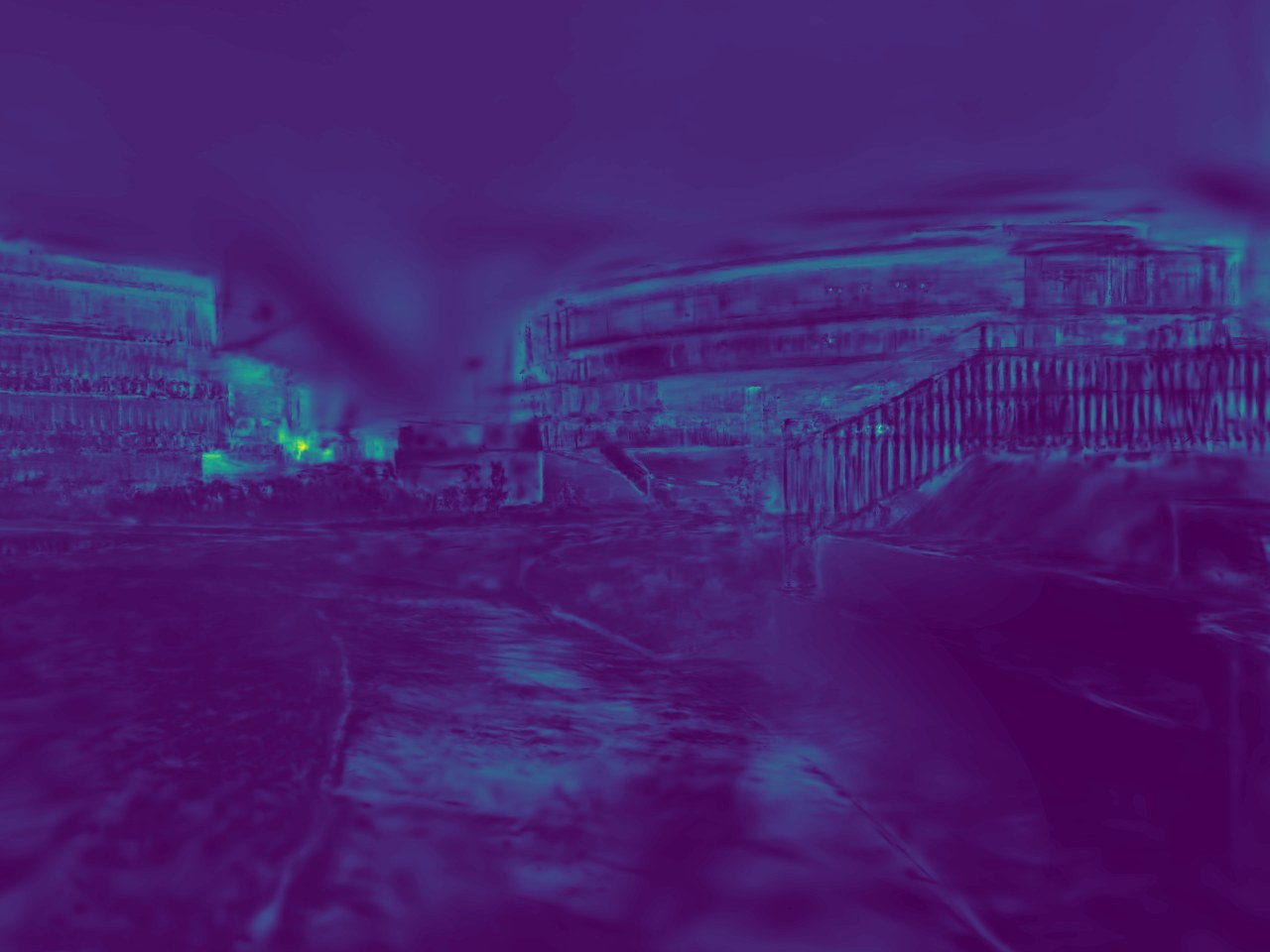}\\[-0.4em]
        {\tiny Uncertainty $\hat{U}$}
    \end{minipage}
    \caption{Rendered per-pixel uncertainty $\hat{U}$ on a held-out view (left: RGB, right: $\hat{U}$). Section~\ref{sec:ablation} quantifies how well it tracks true reconstruction error via Spearman correlation and AUSE against held-out ground truth and free edge-heuristic baselines.}
    \label{fig:uncertainty}
\end{figure}
Gradient derivations are provided in the Appendix (Appendix~\ref{sec:uncertainty-derivation}).

\subsection{Adaptive Multi-Hypothesis Blur Explaining-Away}
\label{sec:multi-hypothesis}

Sections~\ref{sec:multi-hypothesis}--\ref{sec:conflict-guidance} replace $\mathcal{L}_1^{M,w}, \mathcal{L}_{\text{ssim}}^{M,w}$ (Eq.~\ref{eq:masked_weighted}) in the \textbf{Ours} configuration of Table~\ref{tab:deblur-nerf-full}, scoped to motion blur only: a direct extension to defocus regresses substantially (7-scene mean 21.8 vs.\ 24.5\,dB), so Table~\ref{tab:defocus-benchmark} continues to report the calibrated-uncertainty-only method instead.

Removing the trust-weighting stack fixes \emph{permanently discounting} blurry pixels, but a residual failure remains: a per-camera classifier or scalar mask cannot express that part of a frame is blurry while another region of the same surface is not, so a single undifferentiated blurry target pulls Gaussians toward a compromise average wherever routing (Eq.~\ref{eq:mixture-routing}) has not yet resolved the correct explanation.

We address this by \emph{explaining}, rather than discounting, the observed blur. Alongside the ordinary render $H_{\text{sharp}}=I_{\text{rendered}}$, we generate two further candidate images via differentiable, per-camera-parameterized blur operators,
\begin{equation}
\begin{aligned}
H_{\text{motion}} &= \mathcal{B}_{\text{mot}}(H_{\text{sharp}};\,\ell,\theta), \\
H_{\text{defocus}} &= \mathcal{B}_{\text{def}}(H_{\text{sharp}}, D;\,f,\kappa),
\end{aligned}
\label{eq:blur-hypotheses}
\end{equation}
where $D$ is rendered depth, $\mathcal{B}_{\text{mot}}$ applies a directional PSF of length $\ell$ and orientation $\theta$ via multi-tap bilinear resampling, and $\mathcal{B}_{\text{def}}$ applies a depth-dependent circle-of-confusion blur (a blend of Gaussian-blurred copies of $H_{\text{sharp}}$, weighted by proximity of $\kappa|D-f|/D$ to each blur level, for focus depth $f$ and aperture $\kappa$). The four scalars $(\ell,\theta,f,\kappa)$ are per-camera parameters fit by gradient descent alone, growing only if doing so reduces that camera's photometric residual, so a well-explained camera never activates them.

Each pixel then selects among the three hypotheses using the same calibrated confidence $\sigma^2$ from Eq.~\ref{eq:hetero-loss}:
\begin{equation}
\begin{aligned}
\mathrm{nll}_h(x,y) &= \frac{\bigl(H_h(x,y)-I_{\text{gt}}(x,y)\bigr)^2}{2\,\mathrm{sg}[\sigma^2(x,y)]}, \\
&\quad h\in\{\text{sharp,mot,def}\},
\end{aligned}
\label{eq:mixture-nll}
\end{equation}
\begin{equation}
r_h(x,y) = \mathrm{sg}\!\left[\mathrm{softmax}_h\bigl(-\mathrm{nll}_h(x,y)\bigr)\right],
\label{eq:mixture-routing}
\end{equation}
with $\sigma^2$ detached for the same reason as Eq.~\ref{eq:hetero-loss}: a live $\sigma^2$ would let the model widen uncertainty rather than commit via $r_h$. The resulting loss,
\begin{equation}
\mathcal{L}_{\text{mix}} = \Bigl\langle \textstyle\sum_h r_h\,\mathrm{nll}_h \Bigr\rangle_{x,y}, \qquad \\
\mathcal{L}_{\text{ssim}}^{r} = \bigl\langle (1{-}\mathrm{SSIM})\cdot r_{\text{sharp}} \bigr\rangle_{x,y},
\label{eq:mixture-loss}
\end{equation}
replaces $\mathcal{L}_1^{M,w}, \mathcal{L}_{\text{ssim}}^{M,w}$ ($\langle\cdot\rangle$: spatial mean). A pixel routed to $H_{\text{motion}}$ or $H_{\text{defocus}}$ still back-propagates through Eq.~\ref{eq:blur-hypotheses} into $H_{\text{sharp}}$ and the underlying Gaussians, since the blur operators act on the sharp render rather than replacing it: the pixel is explained away for this camera's loss, not excluded from training, so sharper views of the same surface remain free to correct it.

We also tried replacing residual-driven routing with a small trainable classifier (MobileNetV3-Small) predicting routing weights from appearance, to break ties on flat texture. Trained end-to-end through $\mathcal{L}_{\text{mix}}$, it collapsed to routing almost everything away from $H_{\text{sharp}}$ (mean $r_{\text{sharp}}$: $0.33\to0.002$, a $\sim$2\,dB regression), since higher-DOF blur hypotheses can always fit residual at least as well. A decoupled variant -- trained only by cross-entropy against confidence-masked pseudo-labels, fully stop-gradiented from the reconstruction loss -- avoids collapse but is high-variance across scenes ($+0.2$\,dB on one, $-0.7$\,dB on another); we exclude it from the recommended configuration and report it as a negative result.

\subsection{Gradient-Conflict Arbitration}
\label{sec:conflict-guidance}

Eq.~\ref{eq:mixture-routing} resolves \emph{what kind} of blur a pixel shows, but two cameras can still send contradictory gradients to the same Gaussian after routing, and the optimizer settles at whichever compromise minimizes their sum. We detect this as a free byproduct of $\mathcal{L}_{\text{mix}}$'s backward pass -- the backward-pass dual of $\hat U$ (Section~\ref{sec:uncertainty-loss}): where $\hat U$ measures disagreement among Gaussians in one pixel, the statistic below measures disagreement among views supervising one Gaussian over time.

For each Gaussian $i$, we maintain exponential moving averages of its per-iteration color gradient $g_i\in\mathbb{R}^3$, both as a vector and as a magnitude,
\begin{equation}
\bar g_i \leftarrow \beta \bar g_i + (1{-}\beta) g_i, \qquad
\bar m_i \leftarrow \beta \bar m_i + (1{-}\beta) \lVert g_i\rVert,
\label{eq:conflict-ema}
\end{equation}
with $\beta=0.9$, updated only when Gaussian $i$ is visible. Agreeing views grow $\bar g_i,\bar m_i$ together ($\lVert\bar g_i\rVert/\bar m_i\to1$); disagreeing views cancel inside $\bar g_i$ while $\bar m_i$ keeps accumulating magnitude, so the ratio falls. We take
\begin{equation}
c_i = \Bigl(1 - \tfrac{\lVert\bar g_i\rVert}{\bar m_i+\epsilon}\Bigr)^{+} \in[0,1]
\label{eq:conflict-score}
\end{equation}
as a per-Gaussian conflict score (clamped to 0 with no accumulated gradient).

We use $c_i$ to arbitrate, not merely to report: after each backward pass, before the optimizer step, we damp the just-computed gradient on every parameter of Gaussian $i$ by
\begin{equation}
d_i = \max\!\bigl(0.05,\; 1 - s\cdot c_i \cdot (1 - v)\bigr),
\label{eq:conflict-damping}
\end{equation}
where $v=\langle r_{\text{sharp}}(x,y)\rangle_{x,y}$ is this iteration's mean sharp-responsibility (Eq.~\ref{eq:mixture-routing}) and $s=0.5$ is a fixed strength. A trusted view ($v\to1$) is never damped regardless of $c_i$; an untrusted view ($v\to0$) is damped only where contested ($c_i\to1$), never below a 5\% floor -- disputed regions are adjudicated toward the views most likely to be right, not whichever is sampled most or last.

Table~\ref{tab:conflict-ablation} shows a neutral mean effect (PSNR $+0.00$, within noise) but a targeted gain: \textit{stair} -- the worst-calibrated scene in Table~\ref{tab:calibration-heuristics} ($r_s{\approx}0.32$ vs.\ $0.61$ average) -- improves $+0.38$\,dB with no other scene regressing more than $0.10$\,dB. We report this as a targeted robustness mechanism for cross-view-disagreement bottlenecks rather than a general quality lever.

\begin{table}[!htbp]
\centering
\caption{Effect of gradient-conflict arbitration (Eq.~\ref{eq:conflict-damping}, $s{=}0.5$) added on top of multi-hypothesis fusion alone (Section~\ref{sec:multi-hypothesis}), 10-scene Deblur-NeRF motion-blur mean and the one scene it visibly moves.}
\label{tab:conflict-ablation}
\resizebox{\columnwidth}{!}{%
\begin{tabular}{@{}lccc@{}}
\toprule
\textbf{Configuration} & PSNR↑ & SSIM↑ & LPIPS↓ \\
\midrule
Fusion only (Section~\ref{sec:multi-hypothesis}) & \cellcolor{bestcolor}24.53 & \cellcolor{bestcolor}0.774 & \cellcolor{bestcolor}0.311 \\
\textbf{+ Conflict arbitration (Eq.~\ref{eq:conflict-damping})} & \cellcolor{bestcolor}24.53 & 0.773 & 0.312 \\
\midrule
\multicolumn{4}{@{}l}{\footnotesize \textit{stair} only (10-scene worst case): $24.91\!\to\!25.28$ ($+0.38$ dB PSNR)} \\
\bottomrule
\end{tabular}%
}
\end{table}

\subsection{Training Strategy Integration}
\label{sec:training-integration}

The two weighting mechanisms operate at complementary granularities. At the image level, each frame is scored by our sharpness module and assigned a quality weight $w_k^\text{quality}$:
\begin{equation}
\mathcal{L}_{\text{image-level}} = \sum_{k=1}^{K} w_k^{\text{quality}} \mathcal{L}_{\text{uncertainty}}(I_k, \hat{I}_k),
\end{equation}
where $\mathcal{L}_{\text{uncertainty}}$ is the pixel-level uncertainty-modulated loss from Section~\ref{sec:uncertainty-loss}. For clear images we additionally add an anti-smearing regularizer $\mathcal{L}_{\text{anti-smear}}$ (Laplacian high-frequency + Gabor texture terms; full form in Appendix~\ref{sec:adaptive-weighting-appendix}) that, like the rest of Section~\ref{sec:adaptive-weighting}, is part of the heuristic stack excluded from the final configuration.

\textbf{Final Optimization Objective.} The complete training objective is
\begin{equation}
\mathcal{L}_{\text{total}} = \mathcal{L}_{\text{image-level}} + \lambda_{\text{anti}} \mathcal{L}_{\text{anti-smear}} + \lambda_{\text{reg}} \mathcal{L}_{\text{reg}},
\end{equation}
where $\mathcal{L}_{\text{reg}}$ includes standard 3DGS regularization terms.

\section{Experiments}
\label{sec:experiments}

We present an experimental evaluation of TrustGS on real-world and benchmark datasets covering motion-blur and defocus-blur degradation, including quantitative metrics, qualitative comparisons, and ablation studies.

\subsection{Experimental Setup}

\textbf{Datasets.}
We evaluate three datasets: (i) our real-world dataset, four motion-blur scenes (indoor/outdoor, clear/blurred) with 90--200 smartphone viewpoints; (ii) Deblur-NeRF motion-blur~\cite{ma2022deblur}, 10 scenes with real camera-shake blur; (iii) Deblur-NeRF defocus-blur~\cite{ma2022deblur}, 7 scenes with varying aperture/focus. All splits use the standard 87.5\%/12.5\% train/test partition.

\textbf{Implementation.} TrustGS is trained on NVIDIA A6000 GPUs, following standard 3DGS optimization with Adam. We report PSNR, SSIM, and LPIPS~\cite{zhang2018unreasonable}, plus Laplacian Variance and High-Frequency Energy Ratio~\cite{pertuz2013analysis} as complementary sharpness indicators, since standard metrics can understate high-frequency recovery in blur-restoration settings. Full hyperparameters are given in Appendix~\ref{sec:adaptive-weighting-appendix}.

\subsection{Quantitative Results}

We compare TrustGS with 3DGS~\cite{kerbl20233d}, BAGS~\cite{peng2024bags}, BAD-Gaussians~\cite{zhao2024badgaussians}, and Deblur-GS~\cite{deblur3dgs}. BAGS needs $>$48\,GB VRAM at full resolution, so it is benchmarked at $1/2\times$ resolution throughout.

\textbf{Results of Our Real-world Dataset.}
Table~\ref{tab:quantitative-results} shows results on four scenarios: indoor/outdoor × clear/blurred (100ms and 80ms exposure). All methods are evaluated at full resolution. Our method performs best on clear images and outdoor blur, while BAGS leads on indoor blur scenes.

\begin{table*}[!htbp]
\centering
\caption{Quantitative results across all dataset scenarios (test set evaluation). Best results are highlighted in \colorbox{bestcolor}{light orange}.}
\label{tab:quantitative-results}
\resizebox{\textwidth}{!}{%
\begin{tabular}{@{}lcccccccccccc@{}}
\toprule
& \multicolumn{3}{c}{\textbf{Indoor Clear}} & \multicolumn{3}{c}{\textbf{Outdoor Clear}} & \multicolumn{3}{c}{\textbf{Indoor Blur (100ms)}} & \multicolumn{3}{c}{\textbf{Outdoor Blur (80ms)}} \\
\cmidrule(lr){2-4} \cmidrule(lr){5-7} \cmidrule(lr){8-10} \cmidrule(lr){11-13}
\textbf{Method} & PSNR↑ & SSIM↑ & LPIPS↓ & PSNR↑ & SSIM↑ & LPIPS↓ & PSNR↑ & SSIM↑ & LPIPS↓ & PSNR↑ & SSIM↑ & LPIPS↓ \\
\midrule
3DGS-Original~\cite{kerbl20233d} & 29.35 & 0.9280 & 0.1493 & 21.24 & 0.7082 & 0.3411 & 16.10 & 0.8509 & 0.3346 & 23.18 & 0.7812 & 0.3268 \\
BAGS~\cite{peng2024bags} & 28.78 & 0.9168 & 0.1674 & 20.60 & 0.7019 & \cellcolor{bestcolor}0.2848 & \cellcolor{bestcolor}20.51 & \cellcolor{bestcolor}0.8736 & \cellcolor{bestcolor}0.2884 & 23.34 & 0.7482 & \cellcolor{bestcolor}0.2992 \\
BAD-Gaussians~\cite{zhao2024badgaussians} & 23.63 & 0.8440 & 0.2100 & 18.78 & 0.4957 & 0.2936 & 15.81 & 0.8100 & 0.4200 & 21.57 & 0.7000 & 0.3300 \\
Deblur-GS~\cite{deblur3dgs} & 23.69 & 0.8369 & 0.2444 & 19.58 & 0.5639 & 0.3966 & 17.45 & 0.8359 & 0.3300 & 21.75 & 0.5639 & 0.3966 \\
\midrule
\textbf{Ours (full)} & \cellcolor{bestcolor}29.88 & \cellcolor{bestcolor}0.9320 & \cellcolor{bestcolor}0.1401 & \cellcolor{bestcolor}22.24 & \cellcolor{bestcolor}0.7236 & 0.3149 & 17.90 & 0.8673 & 0.3157 & \cellcolor{bestcolor}24.61 & \cellcolor{bestcolor}0.8010 & 0.3144 \\
\bottomrule
\end{tabular}%
}
\end{table*}

\begin{figure*}[!htbp]
    \centering

    \begin{minipage}[t]{\linewidth}
        \centering
        {\small \textbf{Basket}}\\[0.1em]
        \begin{subfigure}[b]{0.198\linewidth}
            \includegraphics[width=\linewidth]{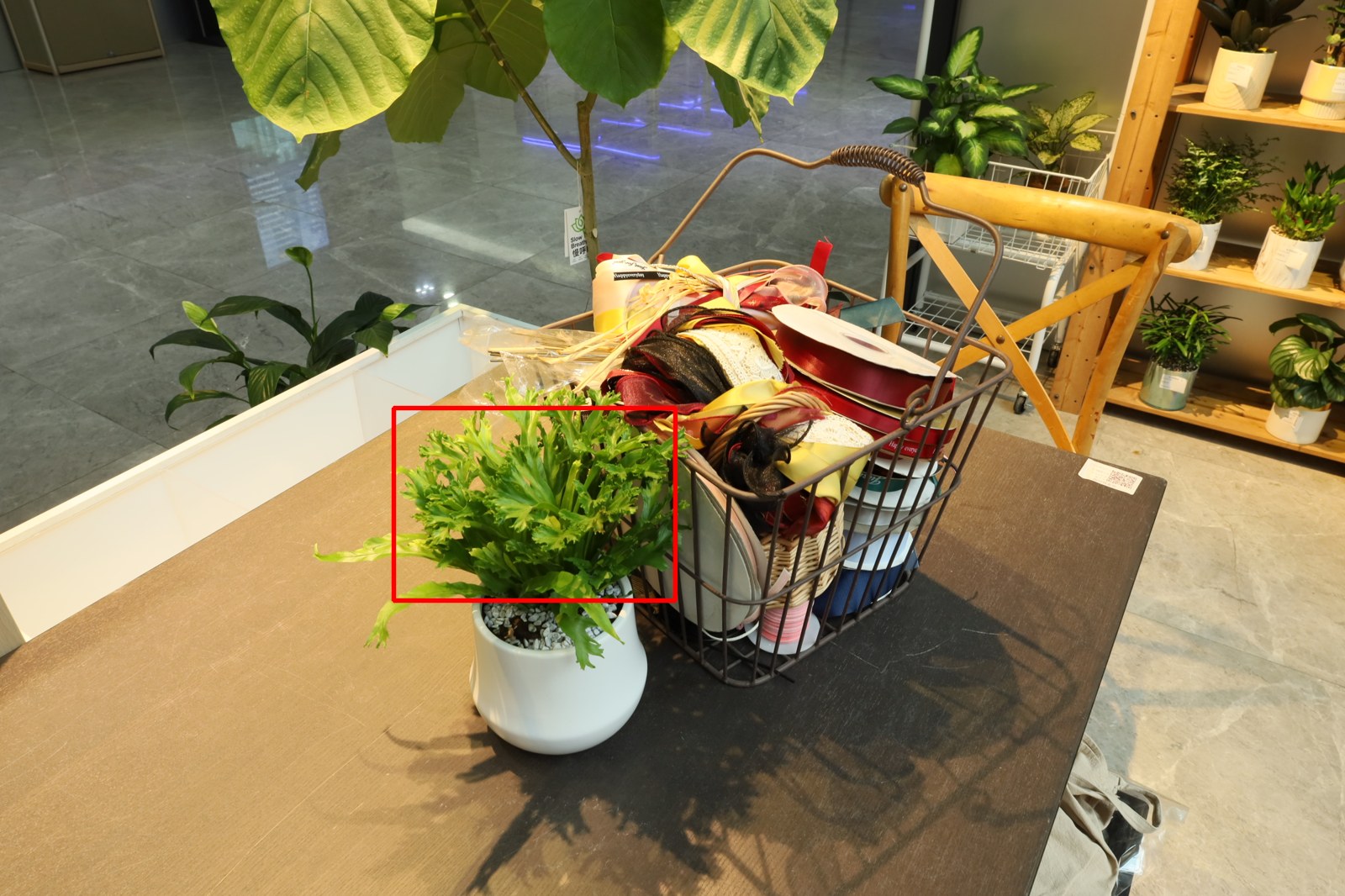}
        \end{subfigure}\hfill
        \begin{subfigure}[b]{0.198\linewidth}
            \includegraphics[width=\linewidth]{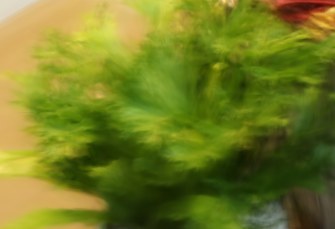}
        \end{subfigure}\hfill
        \begin{subfigure}[b]{0.198\linewidth}
            \includegraphics[width=\linewidth]{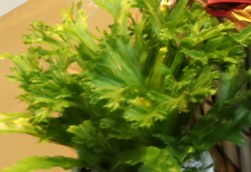}
        \end{subfigure}\hfill
        \begin{subfigure}[b]{0.198\linewidth}
            \includegraphics[width=\linewidth]{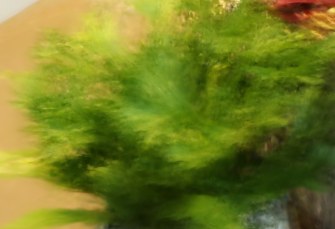}
        \end{subfigure}\hfill
        \begin{subfigure}[b]{0.198\linewidth}
            \includegraphics[width=\linewidth]{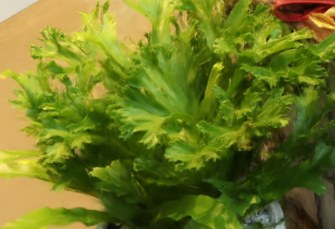}
        \end{subfigure}
    \end{minipage}

    \vspace{0.3em}

    \begin{minipage}[t]{\linewidth}
        \centering
        {\small \textbf{Decoration}}\\[0.1em]
        \begin{subfigure}[b]{0.198\linewidth}
            \includegraphics[width=\linewidth]{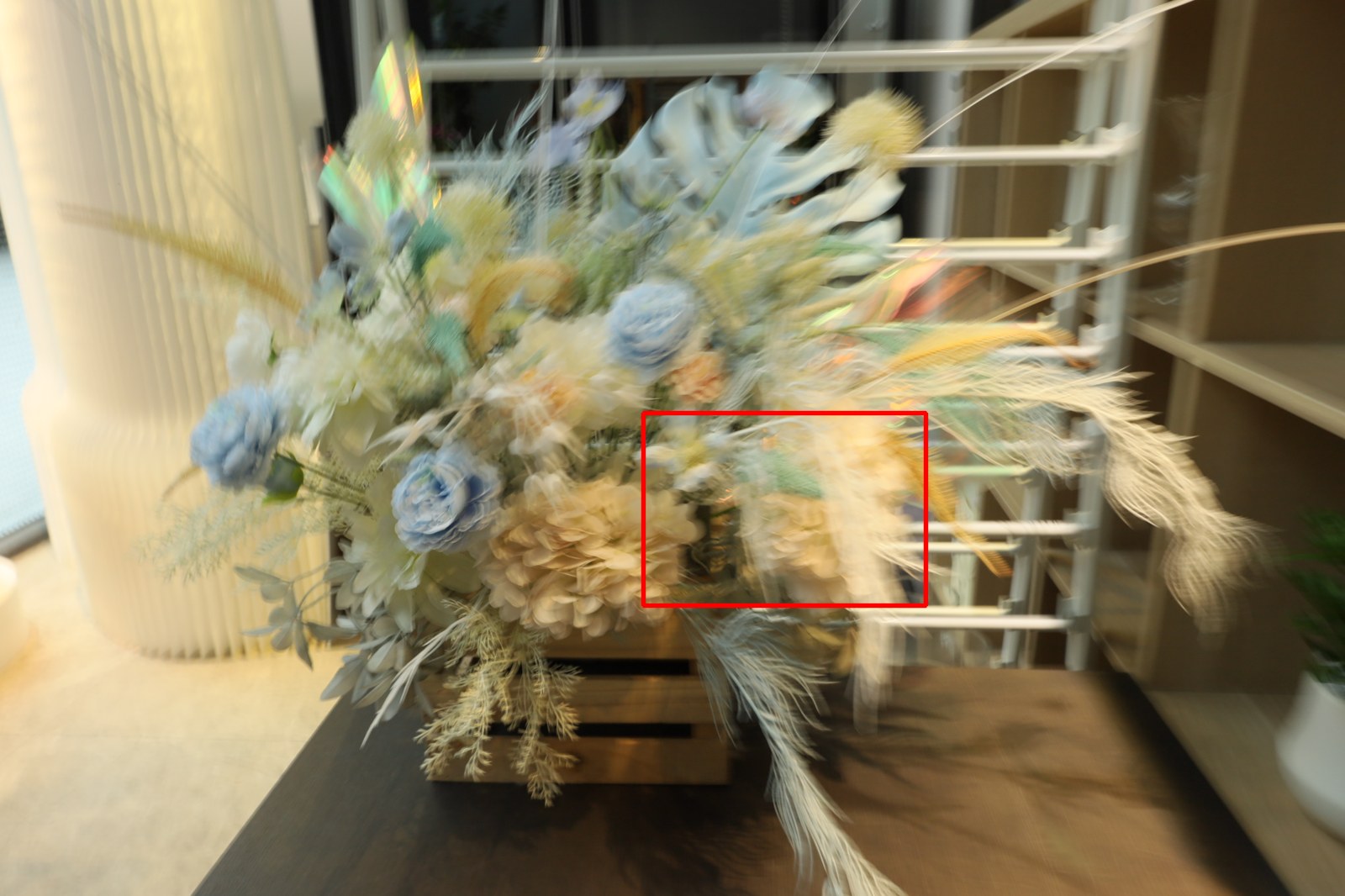}
        \end{subfigure}\hfill
        \begin{subfigure}[b]{0.198\linewidth}
            \includegraphics[width=\linewidth]{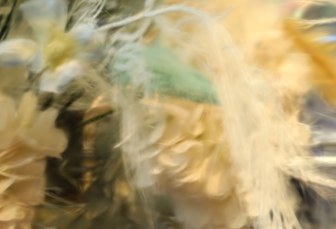}
        \end{subfigure}\hfill
        \begin{subfigure}[b]{0.198\linewidth}
            \includegraphics[width=\linewidth]{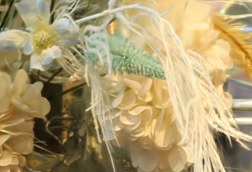}
        \end{subfigure}\hfill
        \begin{subfigure}[b]{0.198\linewidth}
            \includegraphics[width=\linewidth]{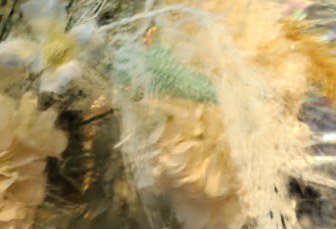}
        \end{subfigure}\hfill
        \begin{subfigure}[b]{0.198\linewidth}
            \includegraphics[width=\linewidth]{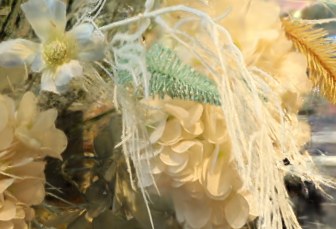}
        \end{subfigure}
    \end{minipage}

    \vspace{0.3em}

    \begin{minipage}[t]{\linewidth}
        \centering
        {\small \textbf{Girl}}\\[0.1em]
        \begin{subfigure}[b]{0.198\linewidth}
            \includegraphics[width=\linewidth]{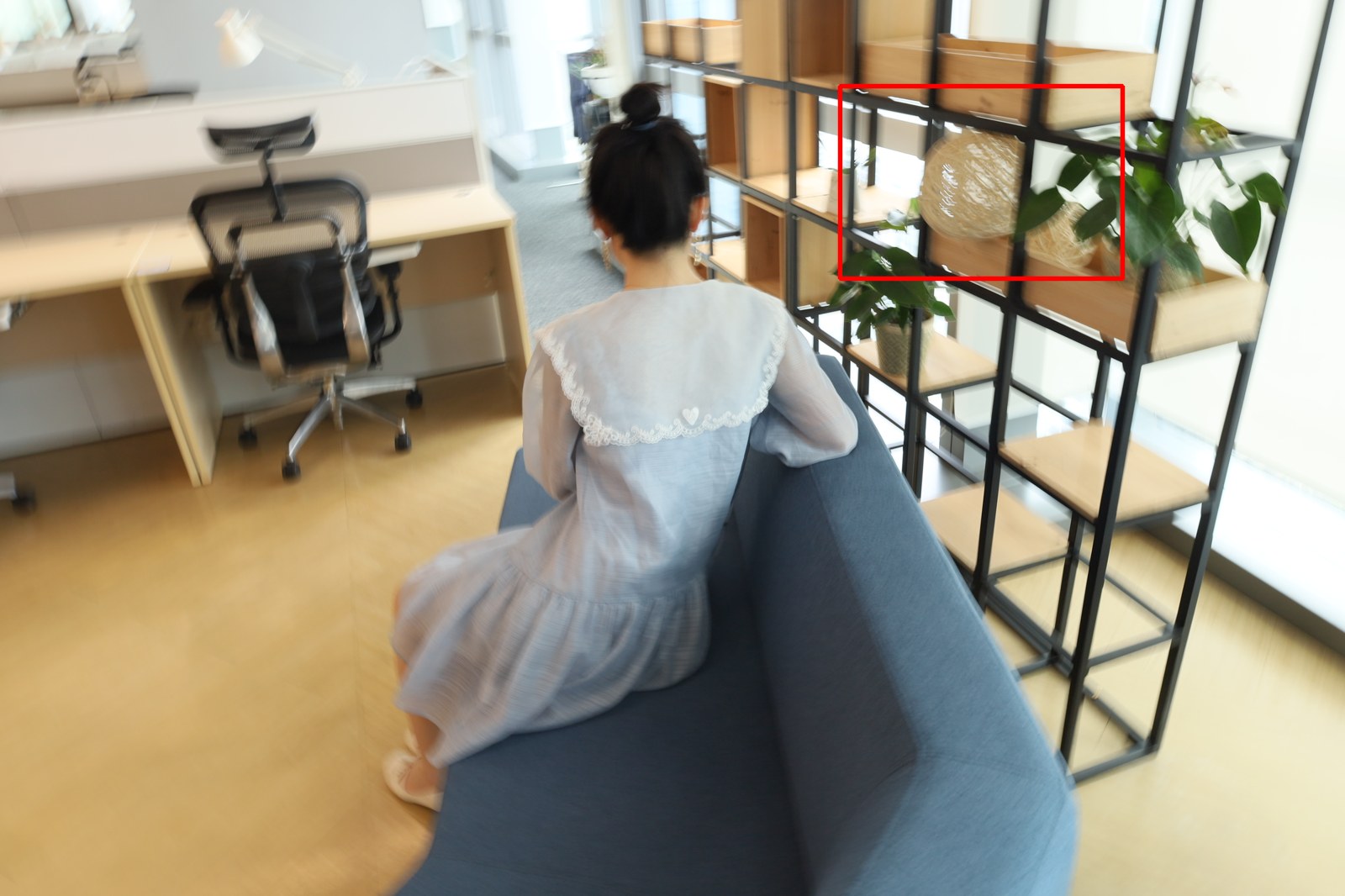}
        \end{subfigure}\hfill
        \begin{subfigure}[b]{0.198\linewidth}
            \includegraphics[width=\linewidth]{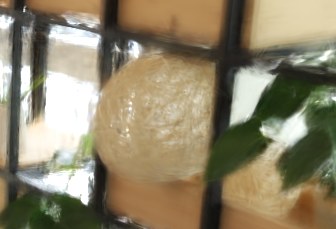}
        \end{subfigure}\hfill
        \begin{subfigure}[b]{0.198\linewidth}
            \includegraphics[width=\linewidth]{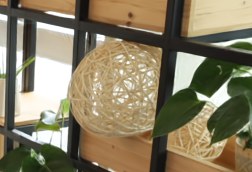}
        \end{subfigure}\hfill
        \begin{subfigure}[b]{0.198\linewidth}
            \includegraphics[width=\linewidth]{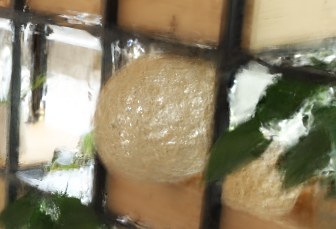}
        \end{subfigure}\hfill
        \begin{subfigure}[b]{0.198\linewidth}
            \includegraphics[width=\linewidth]{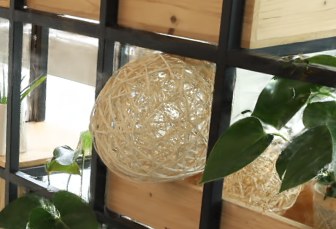}
        \end{subfigure}
    \end{minipage}

    \vspace{0.3em}

    \begin{minipage}[t]{\linewidth}
        \centering
        {\small \textbf{Puppet}}\\[0.1em]
        \begin{subfigure}[b]{0.198\linewidth}
            \includegraphics[width=\linewidth]{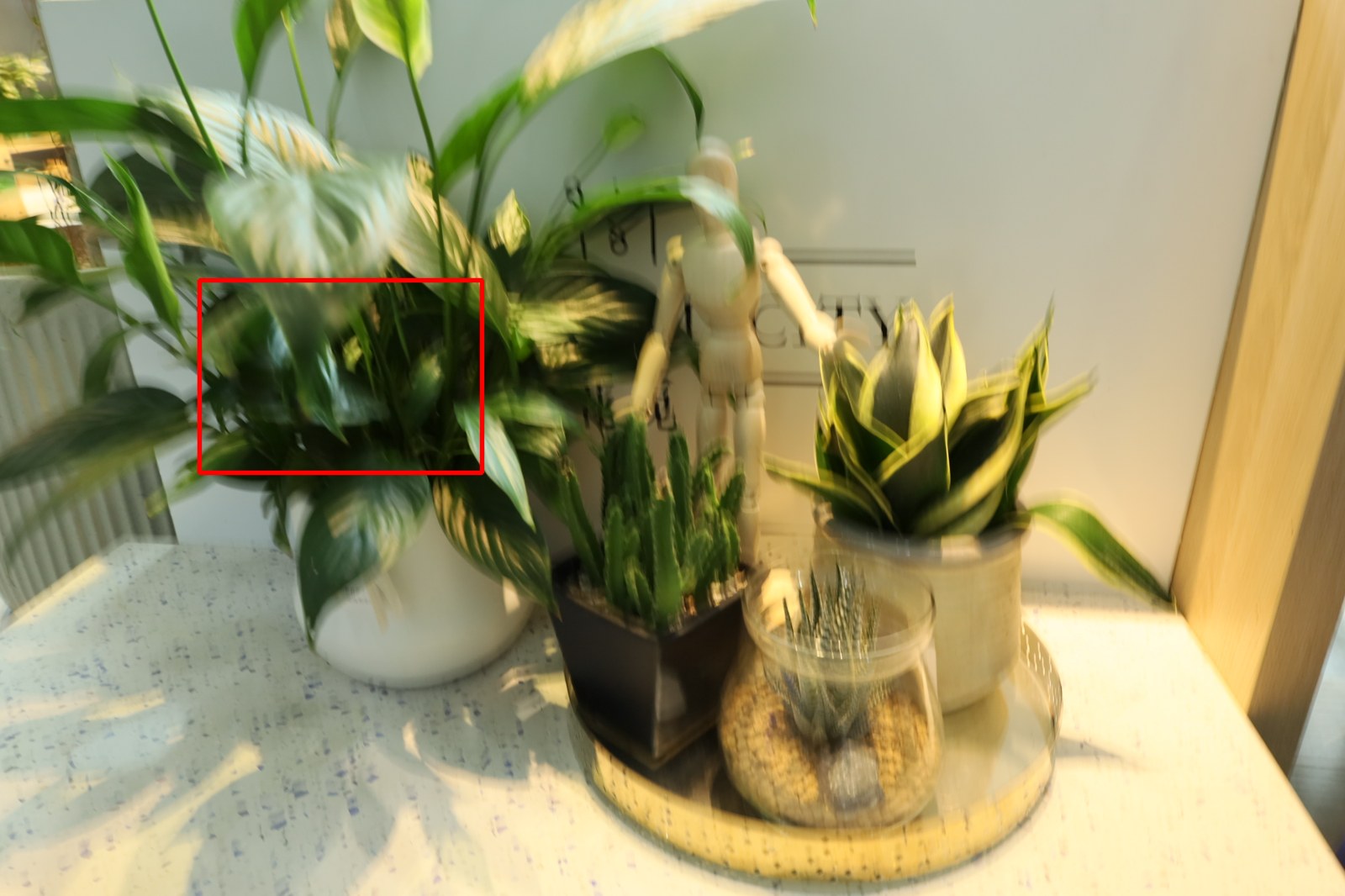}
        \end{subfigure}\hfill
        \begin{subfigure}[b]{0.198\linewidth}
            \includegraphics[width=\linewidth]{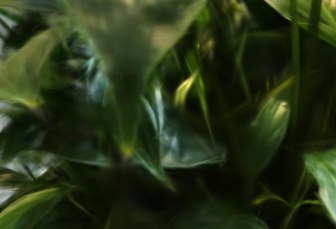}
        \end{subfigure}\hfill
        \begin{subfigure}[b]{0.198\linewidth}
            \includegraphics[width=\linewidth]{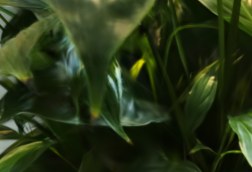}
        \end{subfigure}\hfill
        \begin{subfigure}[b]{0.198\linewidth}
            \includegraphics[width=\linewidth]{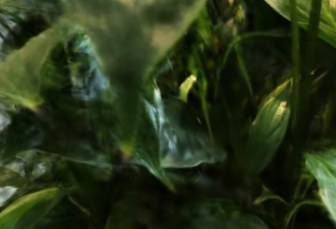}
        \end{subfigure}\hfill
        \begin{subfigure}[b]{0.198\linewidth}
            \includegraphics[width=\linewidth]{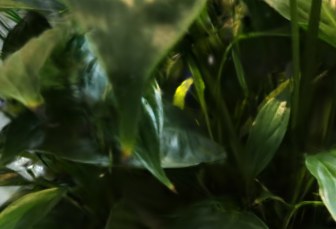}
        \end{subfigure}
    \end{minipage}

    \vspace{0.3em}

    \begin{minipage}[t]{\linewidth}
        \centering
        {\small \textbf{Stair}}\\[0.1em]
        \begin{subfigure}[b]{0.198\linewidth}
            \includegraphics[width=\linewidth]{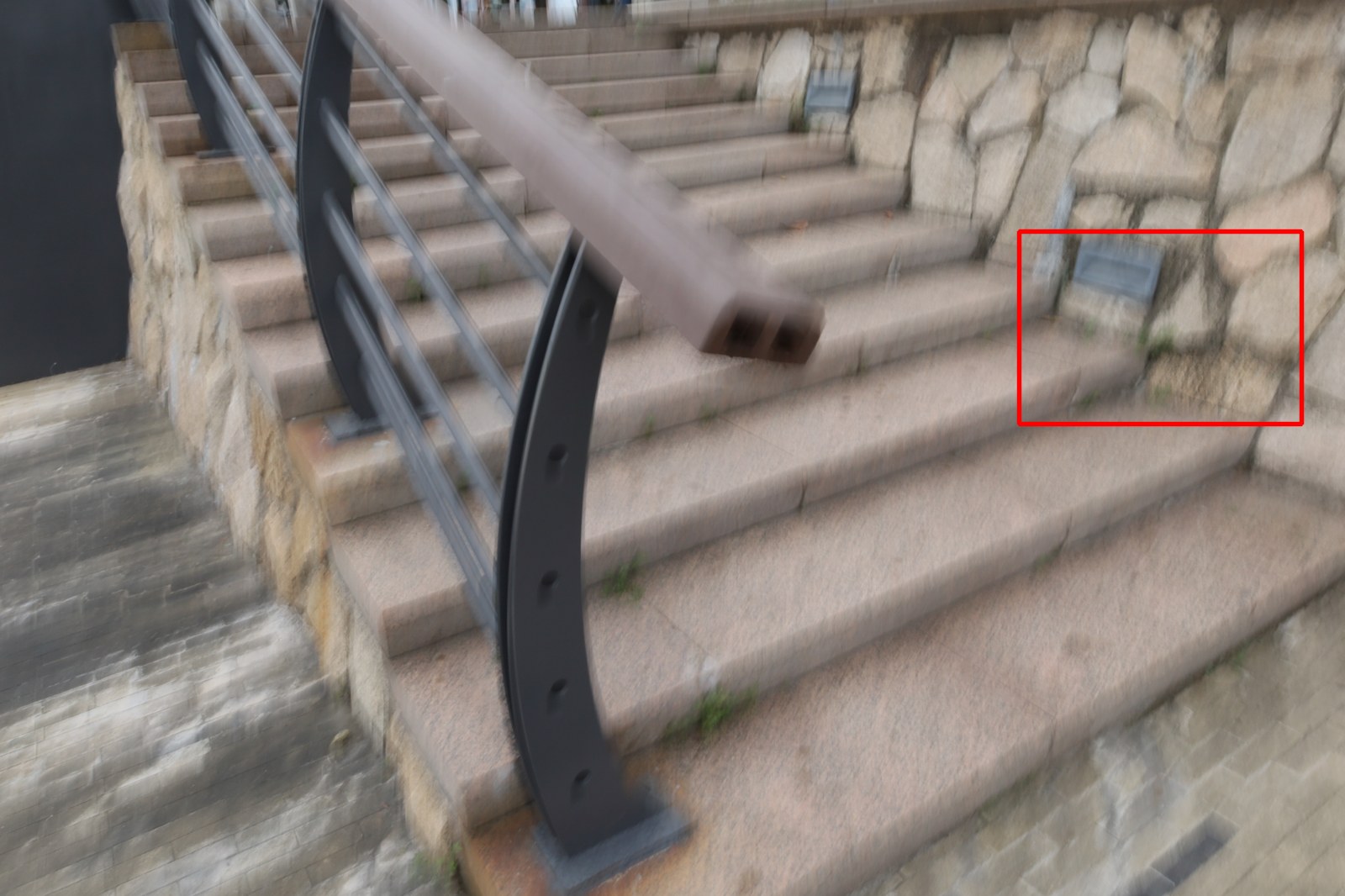}
            \caption*{GT(Full)}
        \end{subfigure}\hfill
        \begin{subfigure}[b]{0.198\linewidth}
            \includegraphics[width=\linewidth]{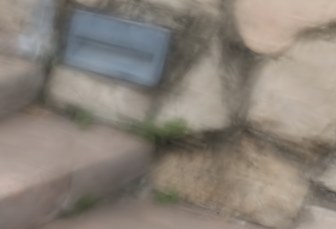}
            \caption*{3DGS}
        \end{subfigure}\hfill
        \begin{subfigure}[b]{0.198\linewidth}
            \includegraphics[width=\linewidth]{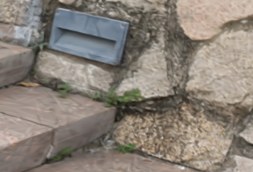}
            \caption*{BAD-GS}
        \end{subfigure}\hfill
        \begin{subfigure}[b]{0.198\linewidth}
            \includegraphics[width=\linewidth]{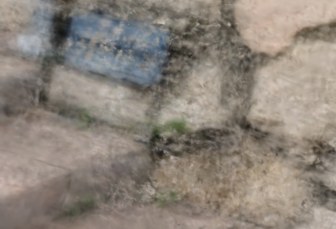}
            \caption*{DeblurGS}
        \end{subfigure}\hfill
        \begin{subfigure}[b]{0.198\linewidth}
            \includegraphics[width=\linewidth]{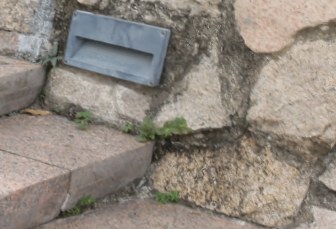}
            \caption*{Ours}
        \end{subfigure}
    \end{minipage}

    \caption{Qualitative comparison on the Deblur-NeRF benchmark. TrustGS preserves finer texture and edge details consistently across diverse motion blur patterns.}
    \label{fig:deblurnerf-comparison}
\end{figure*}

\textbf{Results on Deblur-NeRF Benchmark.}
Table~\ref{tab:deblur-nerf-full} compares all methods on ten scenes under the held-out evaluation protocol (Section~\ref{sec:eval-protocol-fix}; per-scene breakdown in Appendix~\ref{sec:detailed-ablation}). TrustGS leads on average PSNR and SSIM, ahead of BAGS at half resolution, though behind on LPIPS -- a genuine but metric-dependent improvement, since BAGS's kernel-based blur modeling recovers more high-frequency content at $>\!3\times$ the training cost and $>\!2\times$ the memory (Table~\ref{tab:efficiency}). Figure~\ref{fig:deblurnerf-comparison} shows qualitative crops across all five scenes: TrustGS preserves finer texture and edge detail consistently across diverse motion blur patterns.

\textbf{Results on Deblur-NeRF Defocus Benchmark.}
Table~\ref{tab:defocus-benchmark} evaluates defocus generalization (per-scene breakdown in Appendix~\ref{sec:detailed-ablation}). TrustGS leads on average PSNR/LPIPS and is competitive on SSIM. We use the calibrated-uncertainty-only configuration for defocus and restrict multi-hypothesis fusion to motion blur because applying it to defocus substantially reduced reconstruction quality.

\subsection{Efficiency Analysis}

Table~\ref{tab:efficiency} summarizes training cost over all 17 evaluated scenes. TrustGS is the only full-resolution method with training time and VRAM comparable to Deblur-GS, while BAGS and BAD-GS are impractical at full resolution due to excessive memory requirements.

\begin{table}[!htbp]
\centering
\small
\caption{Deblur-NeRF benchmark~\cite{ma2022deblur}, 10-scene average (per-scene breakdown: Appendix~\ref{sec:detailed-ablation}, Table~\ref{tab:deblur-nerf-full-appendix}). BAGS at $1/2\times$ resolution. Best highlighted in \colorbox{bestcolor}{light orange}, second-best in \colorbox{secondcolor}{light yellow}.}
\label{tab:deblur-nerf-full}
\resizebox{0.7\columnwidth}{!}{%
\begin{tabular}{@{}lccc@{}}
\toprule
\textbf{Method} & PSNR↑ & SSIM↑ & LPIPS↓ \\
\midrule
3DGS~\cite{kerbl20233d} & 20.42 & 0.687 & 0.393 \\
BAD-GS~\cite{zhao2024badgaussians} & 22.07 & 0.716 & 0.358 \\
Deblur-GS~\cite{deblur3dgs} & 23.18 & 0.735 & 0.369 \\
BAGS~\cite{peng2024bags} ($1/2\times$) & \cellcolor{secondcolor}24.09 & \cellcolor{secondcolor}0.767 & \cellcolor{bestcolor}0.273 \\
\textbf{Ours} & \cellcolor{bestcolor}24.53 & \cellcolor{bestcolor}0.773 & \cellcolor{secondcolor}0.312 \\
\bottomrule
\end{tabular}%
}
\vspace{2pt}

\end{table}

\begin{table}[!htbp]
\centering
\small
\caption{Deblur-NeRF defocus benchmark~\cite{ma2022deblur}, 7-scene average (per-scene breakdown: Appendix~\ref{sec:detailed-ablation}, Table~\ref{tab:defocus-benchmark-appendix}). Best highlighted in \colorbox{bestcolor}{light orange}, second-best in \colorbox{secondcolor}{light yellow}.}
\label{tab:defocus-benchmark}
\resizebox{0.7\columnwidth}{!}{%
\begin{tabular}{@{}lccc@{}}
\toprule
\textbf{Method} & PSNR↑ & SSIM↑ & LPIPS↓ \\
\midrule
3DGS~\cite{kerbl20233d} & 23.44 & \cellcolor{bestcolor}0.833 & 0.332 \\
Deblur-GS~\cite{deblur3dgs} & \cellcolor{secondcolor}24.17 & \cellcolor{bestcolor}0.833 & 0.319 \\
BAGS~\cite{peng2024bags} & 23.55 & 0.785 & \cellcolor{secondcolor}0.295 \\
\textbf{Ours} & \cellcolor{bestcolor}24.47 & \cellcolor{secondcolor}0.826 & \cellcolor{bestcolor}0.274 \\
\bottomrule
\end{tabular}%
}
\vspace{2pt}
\end{table}

\begin{table}[!htbp]
\centering
\caption{Computational efficiency (avg.\ over 17 scenes: 10 motion-blur + 7 defocus, 30k iter.). Methods at full resolution unless noted.}
\label{tab:efficiency}
\small
\resizebox{0.7\columnwidth}{!}{%
\begin{tabular}{@{}lcc@{}}
\toprule
\textbf{Method} & \textbf{Time (h)}↓ & \textbf{VRAM (GB)}↓ \\
\midrule
3DGS~\cite{kerbl20233d} & 0.6 & 5.8 \\
BAGS~\cite{peng2024bags} ($1/2\times$) & 1.6 & 20.3 \\
BAD-GS~\cite{zhao2024badgaussians} (full) & -- & $\geq$48 \\
Deblur-GS~\cite{deblur3dgs} & 1.1 & 9.8 \\
\midrule
\textbf{Ours} & 1.5 & 9.2 \\
\bottomrule
\end{tabular}
}
\end{table}

\subsection{Evaluation Protocol Correction}
\label{sec:eval-protocol-fix}

Our evaluation script previously wrote test and train metrics to the same results key, so training-view metrics could silently overwrite held-out test-view metrics whenever both splits' renders existed on disk. The discrepancy can be extreme: one internal checkpoint's reported 31.9\,dB PSNR corresponds to a true held-out PSNR of 15.4\,dB -- overfitting masked by the bug. We fixed the script and re-measured every number attributed to our method (Tables~\ref{tab:deblur-nerf-full}--\ref{tab:defocus-benchmark} and below) under the corrected protocol, which directly motivates the finding below: components that looked beneficial under contaminated evaluation are, in several cases, net-negative for genuine novel-view quality.

\subsection{Ablation Studies}
\label{sec:ablation}

The original component-contribution claim (``+1.90\,dB / +1.28\,dB / +0.95\,dB'') was computed before the evaluation-protocol fix above and is superseded by it. The ablations below were run end-to-end under the corrected protocol.

\textbf{Removing the heuristic trust-weighting stack.} Table~\ref{tab:smart-trust-removal} isolates Section~\ref{sec:adaptive-weighting}'s image/pixel weighting and anti-smearing machinery (jointly, ``smart-trust'') on \textit{basket}, under held-out evaluation, with the calibrated loss (Eq.~\ref{eq:hetero-loss}) fixed. Removing smart-trust entirely \emph{improves} every metric, including calibration ($r_s$, AUSE) -- opposite the original, leakage-contaminated component ablation. We attribute this to smart-trust's per-image weighting encouraging overfitting to nominally-sharp views, masked by the leakage bug. We exclude it from the final configuration.

\begin{table}[!htbp]
\centering
\caption{Removing the heuristic trust-weighting stack (\textit{basket}, held-out evaluation). Best highlighted in \colorbox{bestcolor}{light orange}.}
\label{tab:smart-trust-removal}
\resizebox{\columnwidth}{!}{%
\begin{tabular}{@{}lccccc@{}}
\toprule
\textbf{Configuration} & PSNR↑ & SSIM↑ & LPIPS↓ & $r_s(\hat U,|e|)$↑ & AUSE↓ \\
\midrule
Smart-trust enabled ($\lambda_{\text{unc}}{=}0.005$, mainline) & 24.73 & 0.812 & \cellcolor{bestcolor}0.295$^\ast$ & 0.639 & 0.191 \\
\textbf{Smart-trust disabled} ($\lambda_{\text{unc}}{=}0.005$) & \cellcolor{bestcolor}24.97 & \cellcolor{bestcolor}0.819 & 0.324 & \cellcolor{bestcolor}0.675 & \cellcolor{bestcolor}0.177 \\
\bottomrule
\end{tabular}%
}
\vspace{1pt}

\end{table}

\textbf{Loss-weight sensitivity.} Sweeping $\lambda_{\text{unc}}$ (\textit{basket}; full sweep in Appendix~\ref{sec:detailed-ablation}, Table~\ref{tab:lambda-sensitivity}) shows a shallow calibration optimum near $\lambda_{\text{unc}}{=}0.005$, with reconstruction quality largely insensitive across the range.

\textbf{Gradient correctness is a precondition, not a refinement.} Against the incomplete gradient (no transmittance recursion), with the calibrated loss (Eq.~\ref{eq:hetero-loss}) active in both cases: on \textit{basket}, the incomplete gradient causes runaway densification (1.96M Gaussians by iteration 9000 vs.\ 310K with the complete gradient, $6.3\times$) and an out-of-memory failure before iteration 9500, while the complete gradient (Appendix~\ref{sec:uncertainty-derivation}) trains stably. Without the $k>i$ recursion term, the opacity/position/covariance gradients miss their dominant contribution, which we hypothesize triggers the uncontrolled splitting.

\textbf{Calibration quality vs.\ free heuristics.} Table~\ref{tab:calibration-heuristics} compares rendered $\hat{U}$ against Sobel gradient magnitude, computable from the image alone. Without calibration, raw mixture variance is only on par with these; with calibration, $\hat{U}$ wins on both $r_s$ and AUSE on most scenes and retains predictive power in the low-edge half of pixels ($r_s\approx0.45$) where free heuristics collapse ($r_s\approx0.10$) -- i.e., it is not simply a re-encoded edge detector.

\begin{table}[!htbp]
\centering
\caption{Uncertainty calibration quality vs.\ free heuristics (motion-blur: 10 scenes; defocus: 6 paired scenes). Best per benchmark highlighted in \colorbox{bestcolor}{light orange}.}
\label{tab:calibration-heuristics}
\resizebox{\columnwidth}{!}{%
\begin{tabular}{@{}lcccc@{}}
\toprule
& \multicolumn{2}{c}{\textbf{Motion blur (10 scenes)}} & \multicolumn{2}{c}{\textbf{Defocus (6 scenes)}} \\
\cmidrule(lr){2-3}\cmidrule(lr){4-5}
& $r_s(\cdot,|e|)$↑ & AUSE↓ & $r_s(\cdot,|e|)$↑ & AUSE↓ \\
\midrule
$|\nabla I_{\text{rendered}}|$ (Sobel, free) & 0.541 & 0.234 & -- & -- \\
$\hat{U}$, uncalibrated & 0.566 & 0.219 & 0.394 & 0.309 \\
$\hat{U}$, calibrated (ours) & \cellcolor{bestcolor}0.612 & \cellcolor{bestcolor}0.200 & \cellcolor{bestcolor}0.466 & \cellcolor{bestcolor}0.276 \\
\midrule
\multicolumn{5}{@{}l}{\footnotesize Calibration wins $r_s$ and AUSE on 10/10 motion-blur and 6/6 paired defocus scenes.} \\
\bottomrule
\end{tabular}%
}
\end{table}

\textbf{Downstream application: reference-free novel-view quality ranking.} A calibrated $\hat{U}$ enables ranking novel views by \emph{expected} quality with no ground truth available -- the decision primitive for active-capture or next-best-view selection. Averaging $\hat{U}$ per held-out view gives a pooled Spearman correlation with true mean error of $0.59$ (calibrated) vs.\ $0.43$ (uncalibrated); the worst-quality view is top-ranked in 5/9 scenes and top-2 in 7/9 (chance: 20\%/40\%). We view this, rather than raw PSNR gains, as the primary practical payoff of calibration (limitation: Section~\ref{sec:conclusion}).

\FloatBarrier
\section{Conclusions}
\label{sec:conclusion}

We presented \textbf{TrustGS}, centered on the observation that the per-pixel color variance $\hat{U}$ computed by 3DGS's rasterizer is the variance of a proper weighted-ensemble distribution over per-ray scene hypotheses -- a parameter-free signal analogous to deep-ensemble predictive variance. We derived its complete gradient through the transmittance recursion, showing this correctness is a precondition: an incomplete gradient causes runaway densification and OOM failure once $\hat{U}$ is optimized. We calibrate $\hat{U}$ with a stop-gradient heteroscedastic NLL against the true residual rather than a hand-crafted target; this calibration -- not the raw signal, only on par with free edge heuristics -- drives essentially all of the uncertainty-quality gains, tracking true error across seventeen scenes and enabling reference-free view ranking. The heuristic trust-weighting machinery proved net-negative and is excluded from the final configuration.

{
\small
\bibliographystyle{ieeenat_fullname}
\bibliography{main}
}

\clearpage
\section*{Technical Appendix}

\section{Detailed Ablation Results}
\label{sec:detailed-ablation}

\begin{table}[!htbp]
\centering
\caption{Sensitivity to the uncertainty-loss weight $\lambda_{\text{unc}}$ (\textit{basket}, smart-trust enabled), referenced in Section~\ref{sec:ablation}. Best per column highlighted in \colorbox{bestcolor}{light orange}.}
\label{tab:lambda-sensitivity}
\resizebox{0.85\columnwidth}{!}{%
\begin{tabular}{@{}lccc@{}}
\toprule
$\lambda_{\text{unc}}$ & PSNR↑ & $r_s(\hat U,|e|)$↑ & AUSE↓ \\
\midrule
0.001 & 24.66 & 0.616 & 0.193 \\
0.005 (default) & 24.73 & \cellcolor{bestcolor}0.639 & \cellcolor{bestcolor}0.191 \\
0.02  & \cellcolor{bestcolor}24.91 & 0.617 & 0.221 \\
\bottomrule
\end{tabular}%
}
\end{table}

\subsection{Per-Scene Main Results}

Table~\ref{tab:deblur-nerf-full-appendix} and Table~\ref{tab:defocus-benchmark-appendix} give the full per-scene breakdown underlying the summary averages in Table~\ref{tab:deblur-nerf-full} and Table~\ref{tab:defocus-benchmark} (Section~\ref{sec:experiments}).

\begin{table*}[htbp]
\centering
\caption{Quantitative results on the Deblur-NeRF benchmark~\cite{ma2022deblur}, per scene. BAGS evaluated at $1/2\times$ resolution. Best highlighted in \colorbox{bestcolor}{light orange}, second-best in \colorbox{secondcolor}{light yellow}.}
\label{tab:deblur-nerf-full-appendix}
\resizebox{\textwidth}{!}{%
\begin{tabular}{@{}lcccccccccccccccc@{}}
\toprule
& \multicolumn{3}{c}{\textbf{3DGS}~\cite{kerbl20233d}} & \multicolumn{3}{c}{\textbf{BAD-GS}~\cite{zhao2024badgaussians}} & \multicolumn{3}{c}{\textbf{Deblur-GS}~\cite{deblur3dgs}} & \multicolumn{3}{c}{\textbf{BAGS}~\cite{peng2024bags}} & \multicolumn{3}{c}{\textbf{Ours}} \\
\cmidrule(lr){2-4}\cmidrule(lr){5-7}\cmidrule(lr){8-10}\cmidrule(lr){11-13}\cmidrule(lr){14-16}
\textbf{Scene} & PSNR↑ & SSIM↑ & LPIPS↓ & PSNR↑ & SSIM↑ & LPIPS↓ & PSNR↑ & SSIM↑ & LPIPS↓ & PSNR↑ & SSIM↑ & LPIPS↓ & PSNR↑ & SSIM↑ & LPIPS↓ \\
\midrule
ball       & 17.50 & 0.620 & 0.470 & 18.10 & 0.628 & 0.470 & 24.31 & 0.686 & 0.382 & \cellcolor{secondcolor}25.01 & \cellcolor{secondcolor}0.707 & \cellcolor{bestcolor}0.298 & \cellcolor{bestcolor}25.96 & \cellcolor{bestcolor}0.741 & \cellcolor{secondcolor}0.353 \\
basket     & 22.89 & 0.770 & 0.350 & 22.80 & 0.771 & 0.351 & \cellcolor{secondcolor}24.55 & \cellcolor{bestcolor}0.822 & 0.359 & 23.88 & 0.793 & \cellcolor{bestcolor}0.320 & \cellcolor{bestcolor}24.79 & \cellcolor{secondcolor}0.819 & \cellcolor{secondcolor}0.337 \\
buick      & 14.89 & 0.640 & 0.470 & 21.10 & 0.712 & 0.401 & \cellcolor{secondcolor}22.35 & \cellcolor{secondcolor}0.761 & 0.363 & 22.09 & 0.738 & \cellcolor{bestcolor}0.272 & \cellcolor{bestcolor}23.18 & \cellcolor{bestcolor}0.773 & \cellcolor{secondcolor}0.297 \\
coffee     & 28.56 & 0.910 & 0.200 & 28.20 & 0.901 & 0.190 & 28.11 & 0.906 & 0.225 & \cellcolor{bestcolor}29.88 & \cellcolor{bestcolor}0.918 & \cellcolor{bestcolor}0.162 & \cellcolor{secondcolor}29.58 & \cellcolor{bestcolor}0.918 & \cellcolor{secondcolor}0.180 \\
decoration & 22.31 & 0.720 & 0.340 & 22.14 & 0.712 & 0.330 & 21.41 & 0.685 & 0.392 & \cellcolor{secondcolor}24.04 & \cellcolor{bestcolor}0.761 & \cellcolor{bestcolor}0.264 & \cellcolor{bestcolor}24.18 & \cellcolor{secondcolor}0.760 & \cellcolor{secondcolor}0.303 \\
girl       & 16.80 & 0.700 & 0.420 & 20.88 & 0.812 & 0.274 & 21.71 & 0.825 & 0.316 & \cellcolor{secondcolor}22.08 & \cellcolor{secondcolor}0.842 & \cellcolor{bestcolor}0.238 & \cellcolor{bestcolor}22.74 & \cellcolor{bestcolor}0.850 & \cellcolor{secondcolor}0.259 \\
heron      & 16.66 & 0.490 & 0.530 & 19.21 & 0.549 & 0.484 & 19.13 & 0.528 & 0.524 & \cellcolor{bestcolor}20.95 & \cellcolor{bestcolor}0.668 & \cellcolor{bestcolor}0.366 & \cellcolor{secondcolor}20.63 & \cellcolor{secondcolor}0.590 & \cellcolor{secondcolor}0.477 \\
parterre   & 17.85 & 0.580 & 0.510 & 22.18 & 0.658 & 0.410 & 23.24 & 0.697 & 0.382 & \cellcolor{secondcolor}23.47 & \cellcolor{secondcolor}0.713 & \cellcolor{bestcolor}0.291 & \cellcolor{bestcolor}24.21 & \cellcolor{bestcolor}0.728 & \cellcolor{secondcolor}0.332 \\
puppet     & 23.26 & 0.770 & 0.310 & 23.10 & 0.762 & 0.325 & 23.41 & 0.767 & 0.322 & \cellcolor{bestcolor}25.02 & \cellcolor{bestcolor}0.821 & \cellcolor{bestcolor}0.220 & \cellcolor{secondcolor}24.75 & \cellcolor{secondcolor}0.814 & \cellcolor{secondcolor}0.258 \\
stair      & 23.50 & 0.670 & 0.330 & 22.95 & 0.655 & 0.342 & 23.57 & 0.668 & 0.421 & \cellcolor{secondcolor}24.52 & \cellcolor{secondcolor}0.707 & \cellcolor{bestcolor}0.299 & \cellcolor{bestcolor}25.28 & \cellcolor{bestcolor}0.732 & \cellcolor{secondcolor}0.322 \\
\midrule
\textbf{Avg.} & 20.42 & 0.687 & 0.393 & 22.07 & 0.716 & 0.358 & 23.18 & 0.735 & 0.369 & \cellcolor{secondcolor}24.09 & \cellcolor{secondcolor}0.767 & \cellcolor{bestcolor}0.273 & \cellcolor{bestcolor}24.53 & \cellcolor{bestcolor}0.773 & \cellcolor{secondcolor}0.312 \\
\bottomrule
\end{tabular}%
}
\vspace{1pt}
{\footnotesize \textbf{Ours} is evaluated under the held-out protocol (30k iterations, resolution factor 2, transmittance-recursive CUDA gradient, multi-hypothesis blur explaining-away + gradient-conflict arbitration in place of image/pixel trust weighting, Sections~\ref{sec:multi-hypothesis}--\ref{sec:conflict-guidance}, calibrated heteroscedastic loss, $\lambda_{\text{unc}}{=}0.005$); baseline columns contain reported values from the cited methods and use their respective evaluation protocols. \textbf{Ours} beats BAGS on PSNR and SSIM on 7/10 scenes and on the average of both, but on LPIPS on 0/10 scenes and the average. Best/second-best colors indicate the metric rankings across all methods in this table.}
\end{table*}

\begin{table*}[htbp]
\centering
\caption{Quantitative results on the deblur-NeRF defocus benchmark~\cite{ma2022deblur}, per scene. Best highlighted in \colorbox{bestcolor}{light orange}, second-best in \colorbox{secondcolor}{light yellow}.}
\label{tab:defocus-benchmark-appendix}
\resizebox{\textwidth}{!}{%
\begin{tabular}{@{}lcccccccccccc@{}}
\toprule
& \multicolumn{3}{c}{\textbf{3DGS}~\cite{kerbl20233d}} & \multicolumn{3}{c}{\textbf{Deblur-GS}~\cite{deblur3dgs}} & \multicolumn{3}{c}{\textbf{BAGS}~\cite{peng2024bags}} & \multicolumn{3}{c}{\textbf{Ours}} \\
\cmidrule(lr){2-4}\cmidrule(lr){5-7}\cmidrule(lr){8-10}\cmidrule(lr){11-13}
\textbf{Scene} & PSNR↑ & SSIM↑ & LPIPS↓ & PSNR↑ & SSIM↑ & LPIPS↓ & PSNR↑ & SSIM↑ & LPIPS↓ & PSNR↑ & SSIM↑ & LPIPS↓ \\
\midrule
bush      & \cellcolor{secondcolor}26.76 & \cellcolor{bestcolor}0.882 & \cellcolor{secondcolor}0.329 & \cellcolor{bestcolor}26.81 & \cellcolor{secondcolor}0.874 & 0.336 & 25.16 & 0.798 & 0.337 & 25.85 & 0.848 & \cellcolor{bestcolor}0.294 \\
cake      & 21.57 & 0.825 & 0.369 & \cellcolor{secondcolor}25.17 & \cellcolor{bestcolor}0.855 & 0.311 & 24.96 & 0.829 & \cellcolor{secondcolor}0.272 & \cellcolor{bestcolor}25.59 & \cellcolor{secondcolor}0.839 & \cellcolor{bestcolor}0.270 \\
sausage   & \cellcolor{bestcolor}24.81 & \cellcolor{bestcolor}0.858 & \cellcolor{secondcolor}0.290 & \cellcolor{secondcolor}24.64 & 0.851 & 0.291 & 20.99 & 0.632 & 0.402 & 24.25 & \cellcolor{secondcolor}0.853 & \cellcolor{bestcolor}0.242 \\
cisco     & 23.15 & 0.877 & 0.284 & \cellcolor{secondcolor}24.58 & \cellcolor{bestcolor}0.890 & 0.254 & 24.35 & \cellcolor{secondcolor}0.881 & \cellcolor{bestcolor}0.216 & \cellcolor{bestcolor}24.69 & 0.879 & \cellcolor{secondcolor}0.219 \\
seal      & 22.74 & 0.716 & 0.420 & 21.56 & 0.689 & 0.425 & \cellcolor{secondcolor}24.16 & \cellcolor{bestcolor}0.760 & \cellcolor{bestcolor}0.298 & \cellcolor{bestcolor}24.71 & \cellcolor{secondcolor}0.752 & \cellcolor{secondcolor}0.323 \\
coral     & 21.35 & \cellcolor{bestcolor}0.838 & 0.351 & \cellcolor{bestcolor}22.83 & \cellcolor{bestcolor}0.838 & 0.335 & 21.82 & 0.780 & \cellcolor{bestcolor}0.301 & \cellcolor{secondcolor}22.74 & \cellcolor{secondcolor}0.800 & \cellcolor{secondcolor}0.319 \\
cupcake   & \cellcolor{bestcolor}23.74 & \cellcolor{bestcolor}0.838 & 0.278 & \cellcolor{secondcolor}23.60 & \cellcolor{secondcolor}0.832 & 0.284 & 23.44 & 0.818 & \cellcolor{bestcolor}0.237 & 23.47 & 0.809 & \cellcolor{secondcolor}0.249 \\
\midrule
\textbf{Avg.} & 23.44 & \cellcolor{bestcolor}0.833 & 0.332 & \cellcolor{secondcolor}24.17 & \cellcolor{bestcolor}0.833 & 0.319 & 23.55 & 0.785 & \cellcolor{secondcolor}0.295 & \cellcolor{bestcolor}24.47 & \cellcolor{secondcolor}0.826 & \cellcolor{bestcolor}0.274 \\
\bottomrule
\end{tabular}%
}
{\footnotesize \textbf{Ours} is evaluated under the held-out protocol (Table~\ref{tab:deblur-nerf-full-appendix} caption); \textit{seal} uses the calibrated-loss variant only, and no uncalibrated result is reported for this scene. Baseline columns contain reported values from the cited methods and use their respective evaluation protocols. Best/second-best colors indicate the metric rankings across all methods.}
\end{table*}

\section{Additional Qualitative Results}
\label{sec:qualitative-appendix}

\begin{figure*}[t]
    \centering

    \begin{minipage}[t]{\linewidth}
        \centering
        {\small \textbf{Indoor Clear}}\\[0.1em]
        \begin{subfigure}[b]{0.14\linewidth}
            \includegraphics[width=\linewidth]{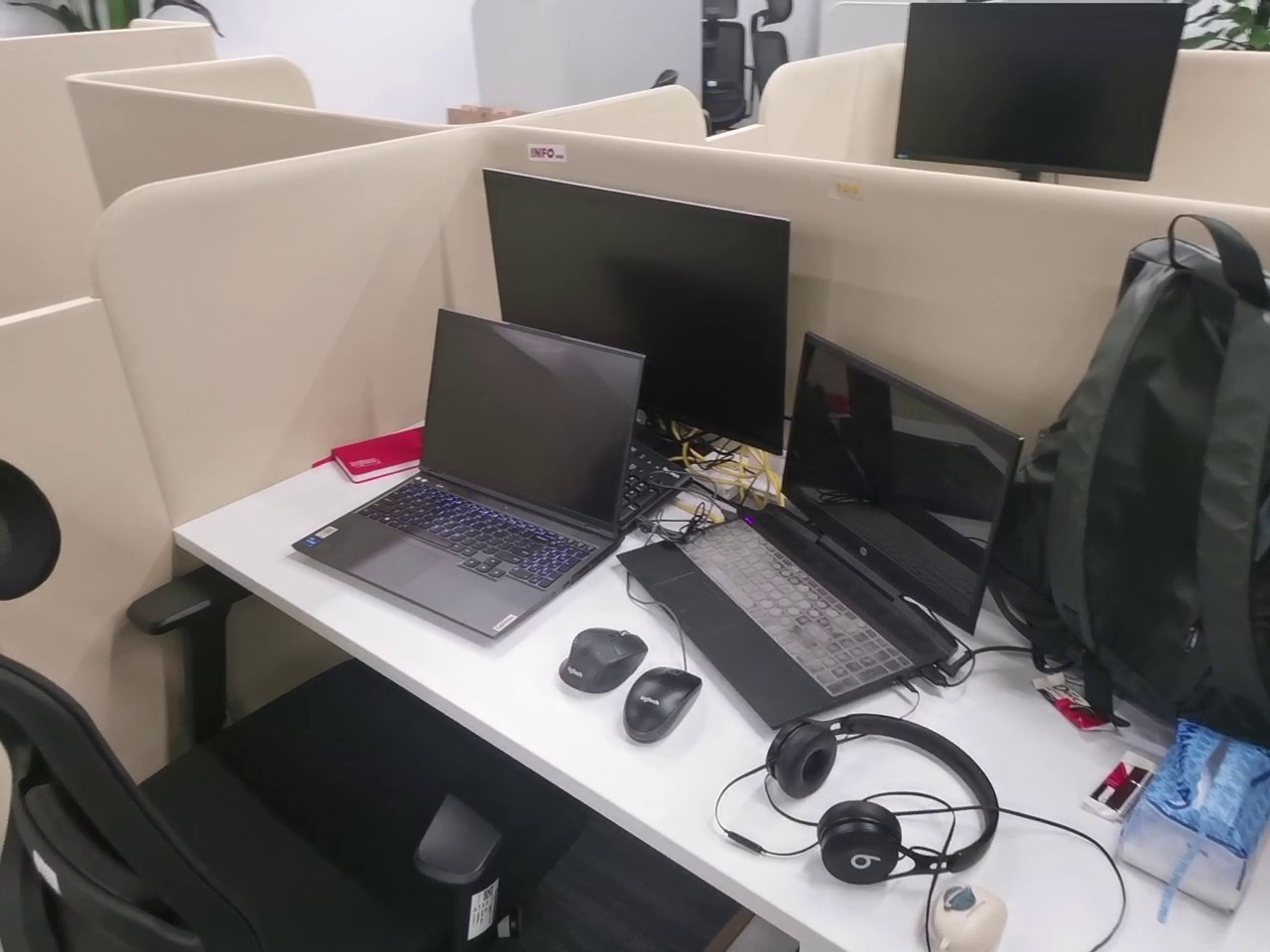}
        \end{subfigure}\hfill
        \begin{subfigure}[b]{0.14\linewidth}
            \includegraphics[width=\linewidth]{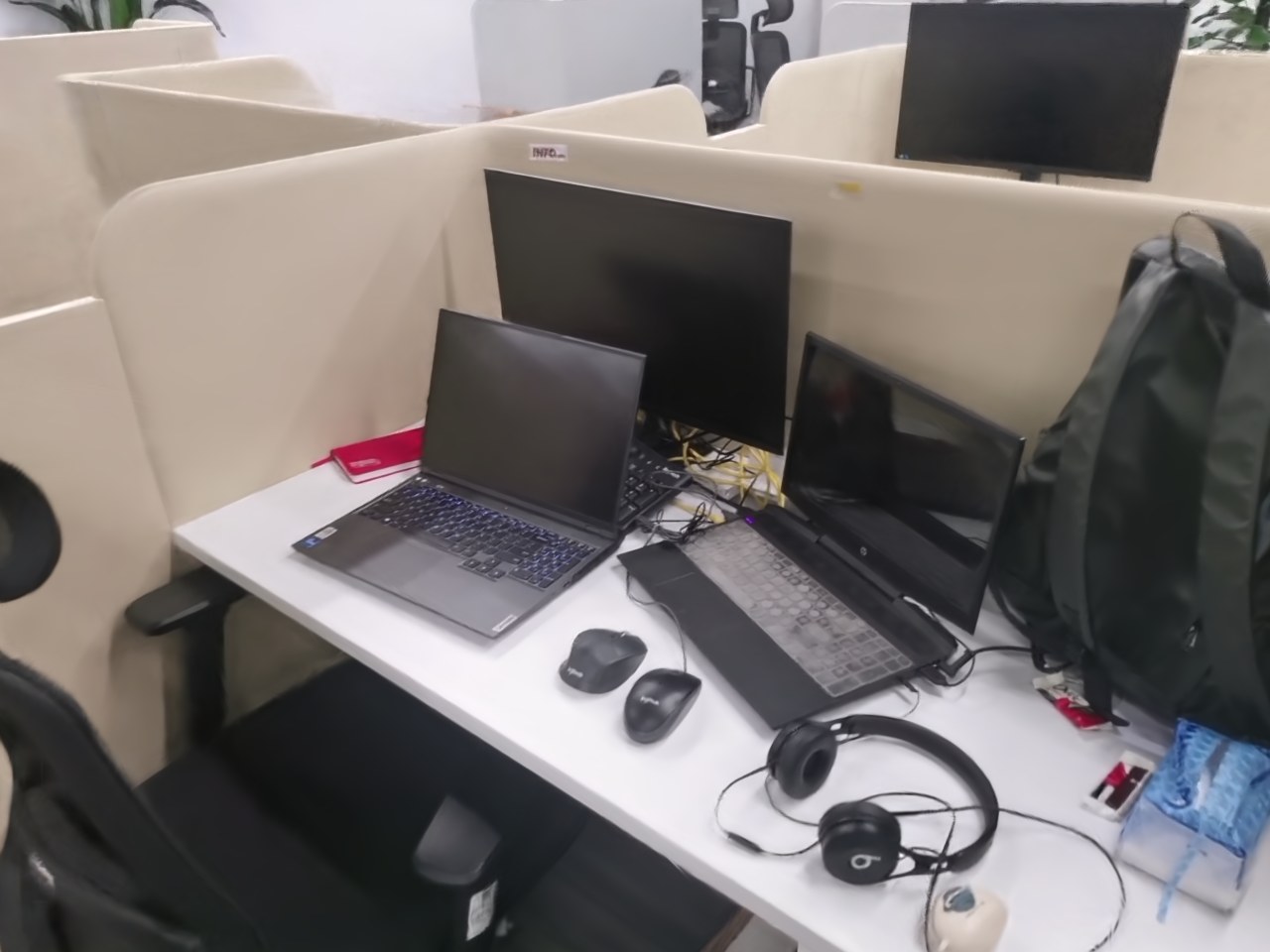}
        \end{subfigure}\hfill
        \begin{subfigure}[b]{0.14\linewidth}
            \includegraphics[width=\linewidth]{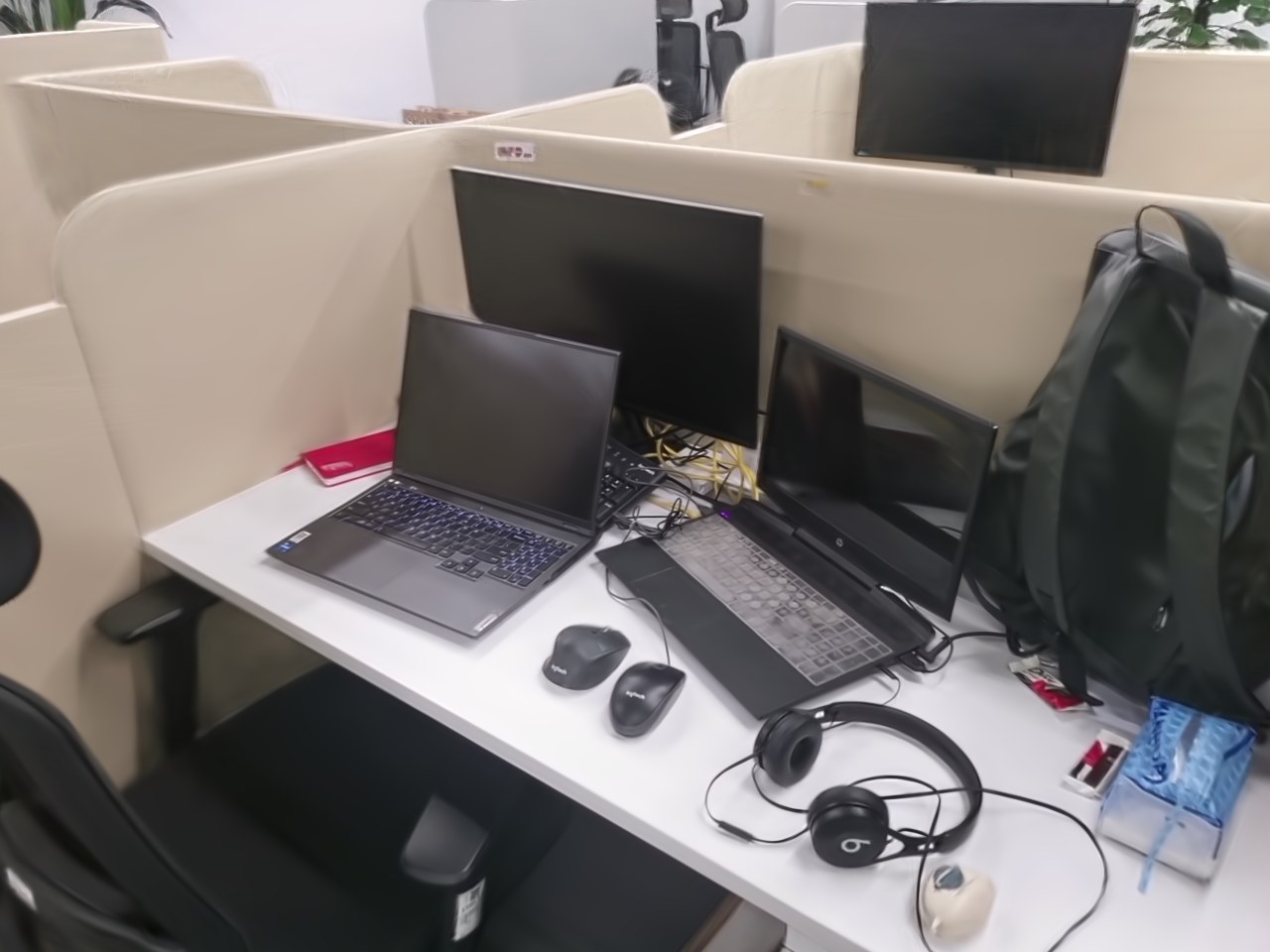}
        \end{subfigure}\hfill
        \begin{subfigure}[b]{0.14\linewidth}
            \includegraphics[width=\linewidth]{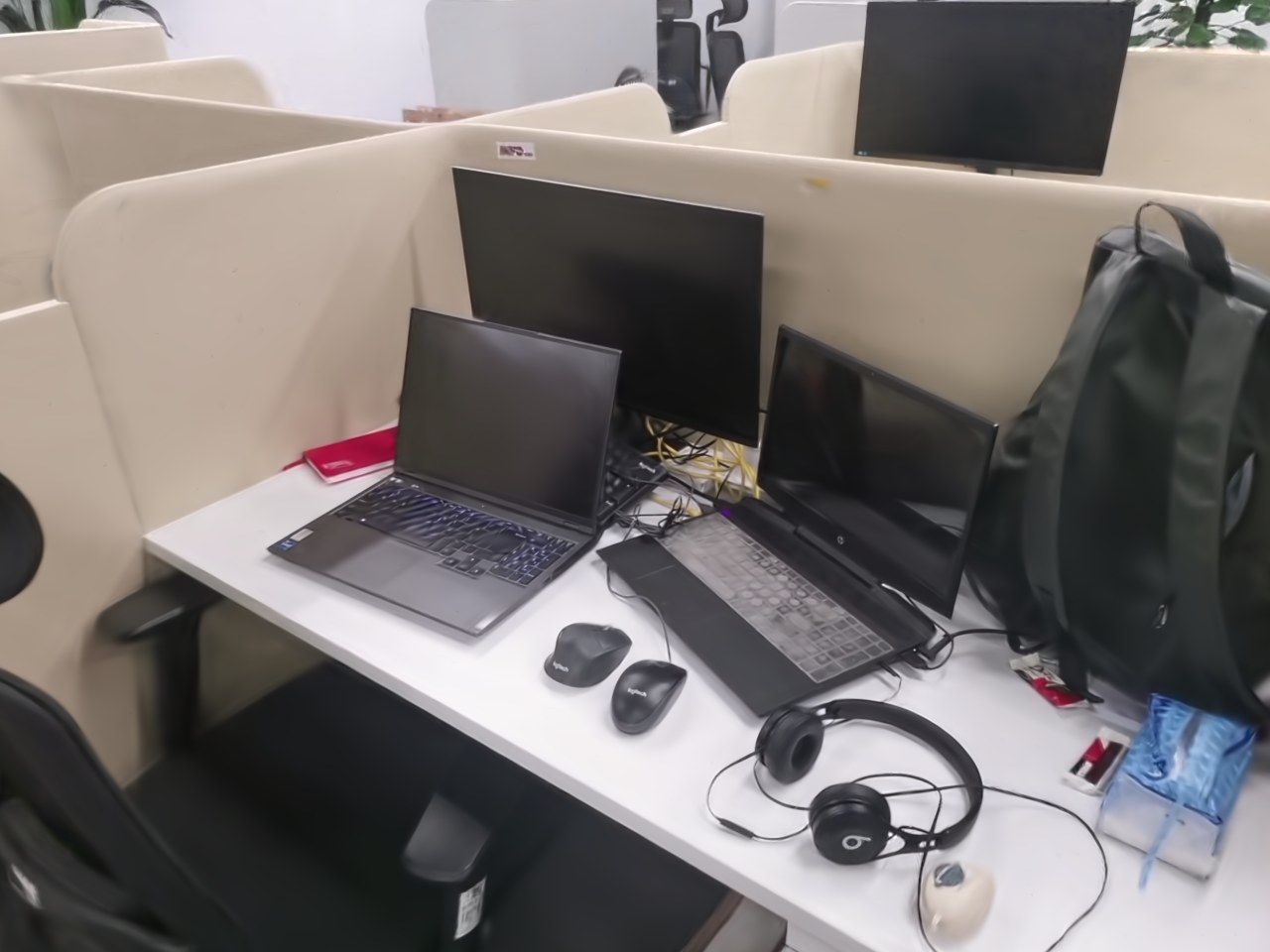}
        \end{subfigure}\hfill
        \begin{subfigure}[b]{0.14\linewidth}
            \includegraphics[width=\linewidth]{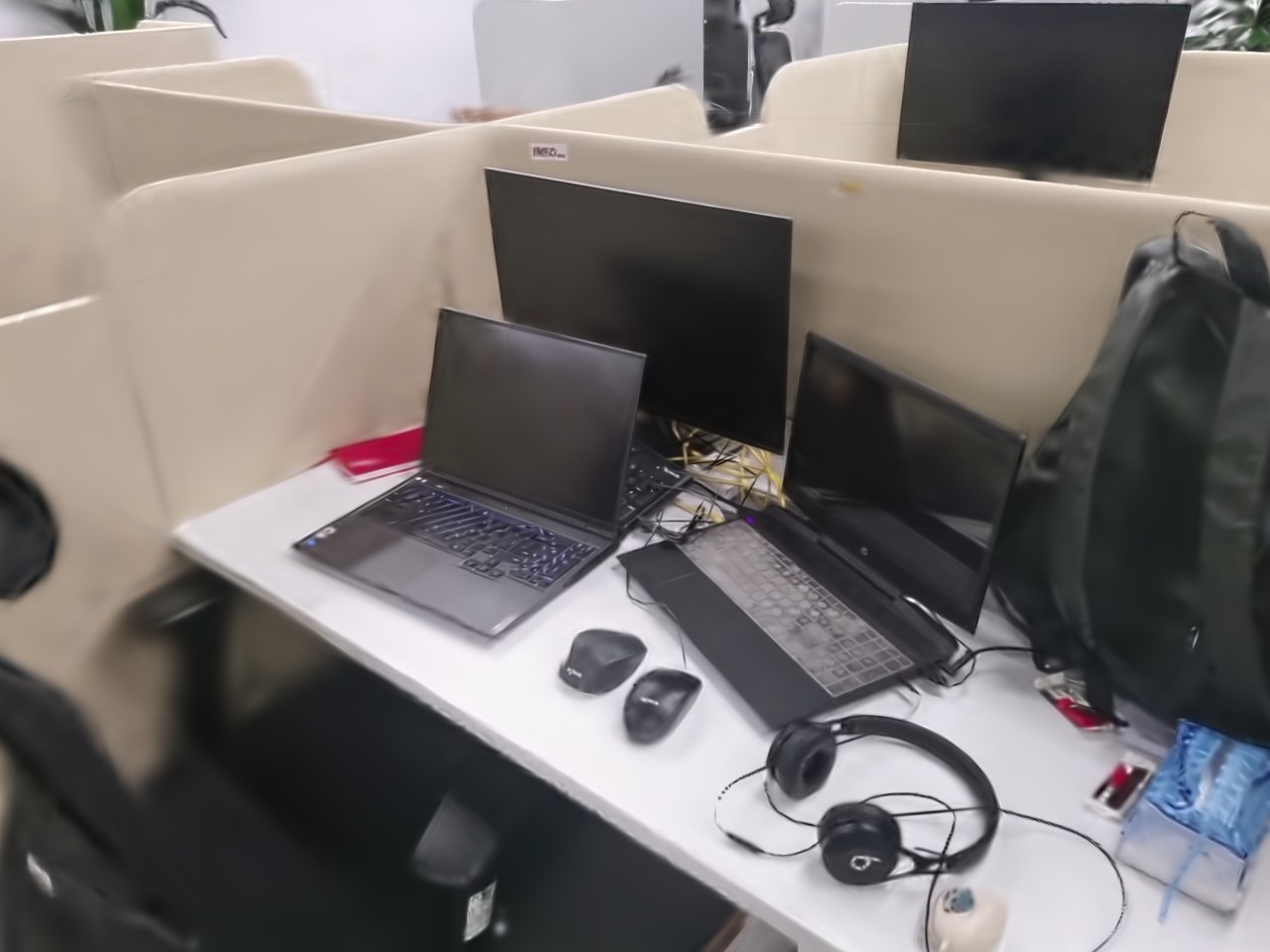}
        \end{subfigure}\hfill
        \begin{subfigure}[b]{0.14\linewidth}
            \includegraphics[width=\linewidth]{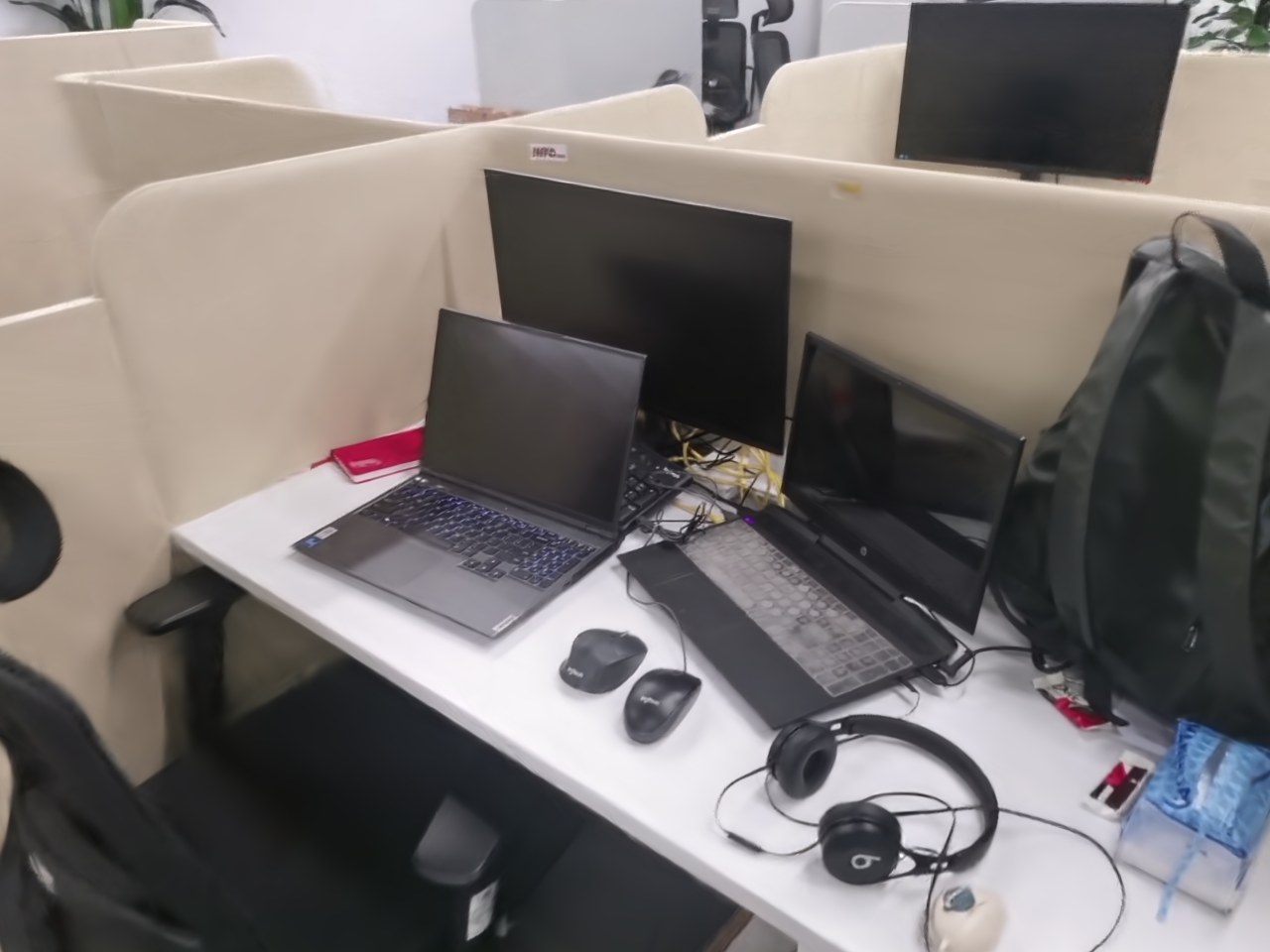}
        \end{subfigure}\hfill
        \begin{subfigure}[b]{0.14\linewidth}
            \includegraphics[width=\linewidth]{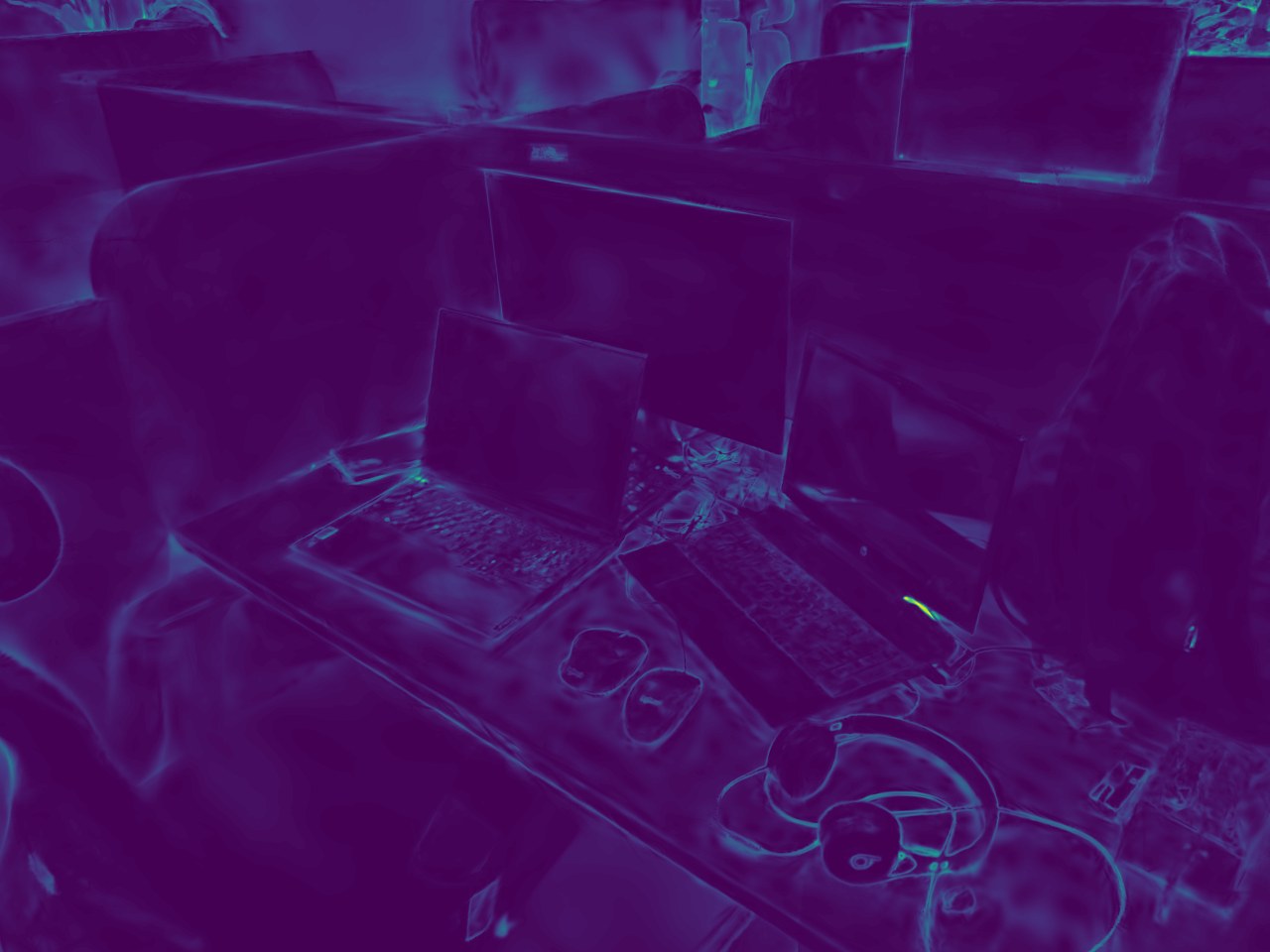}
        \end{subfigure}
    \end{minipage}

    \vspace{0.3em}

    \begin{minipage}[t]{\linewidth}
        \centering
        {\small \textbf{Outdoor Clear}}\\[0.1em]
        \begin{subfigure}[b]{0.14\linewidth}
            \includegraphics[width=\linewidth]{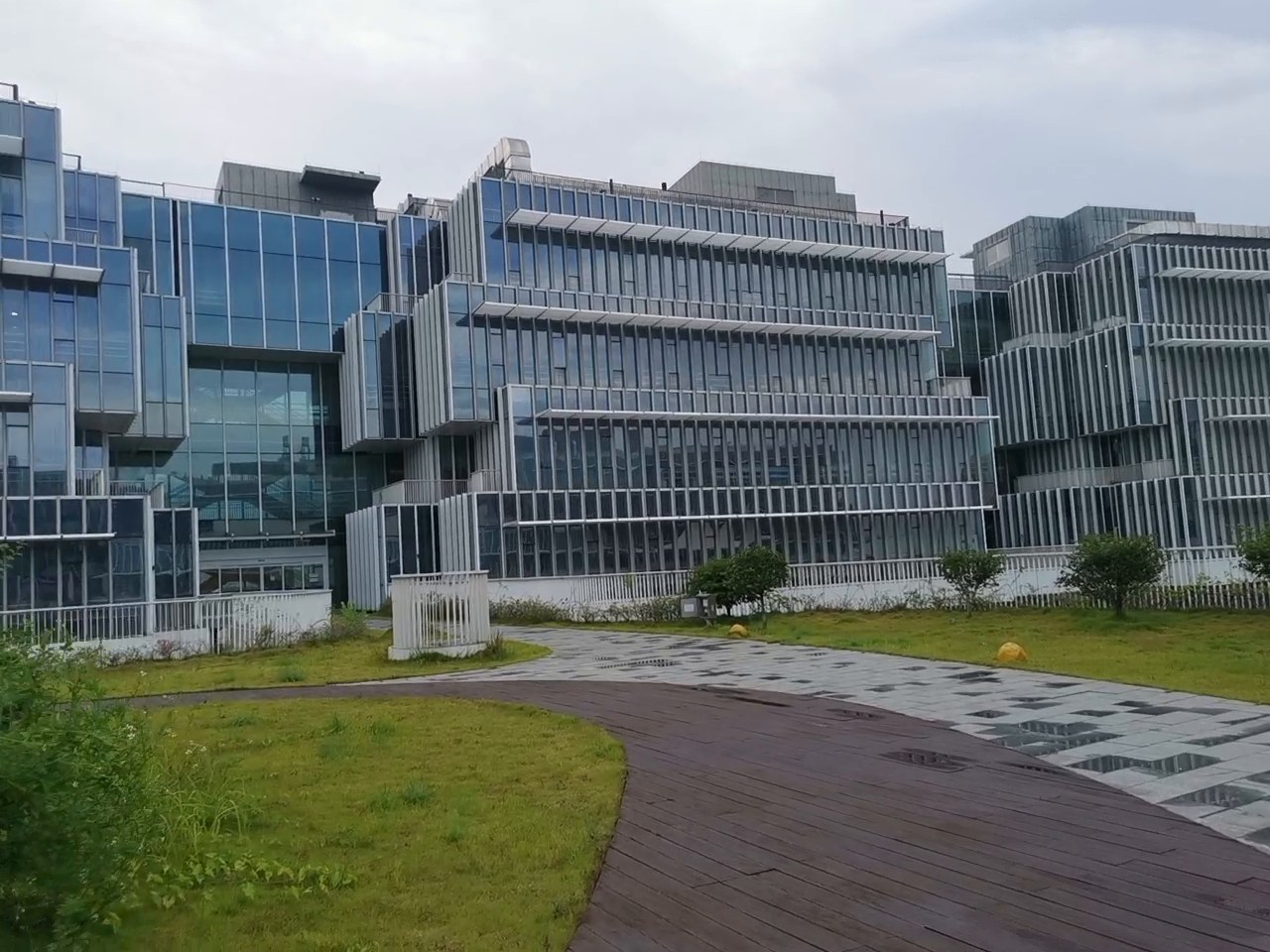}
        \end{subfigure}\hfill
        \begin{subfigure}[b]{0.14\linewidth}
            \includegraphics[width=\linewidth]{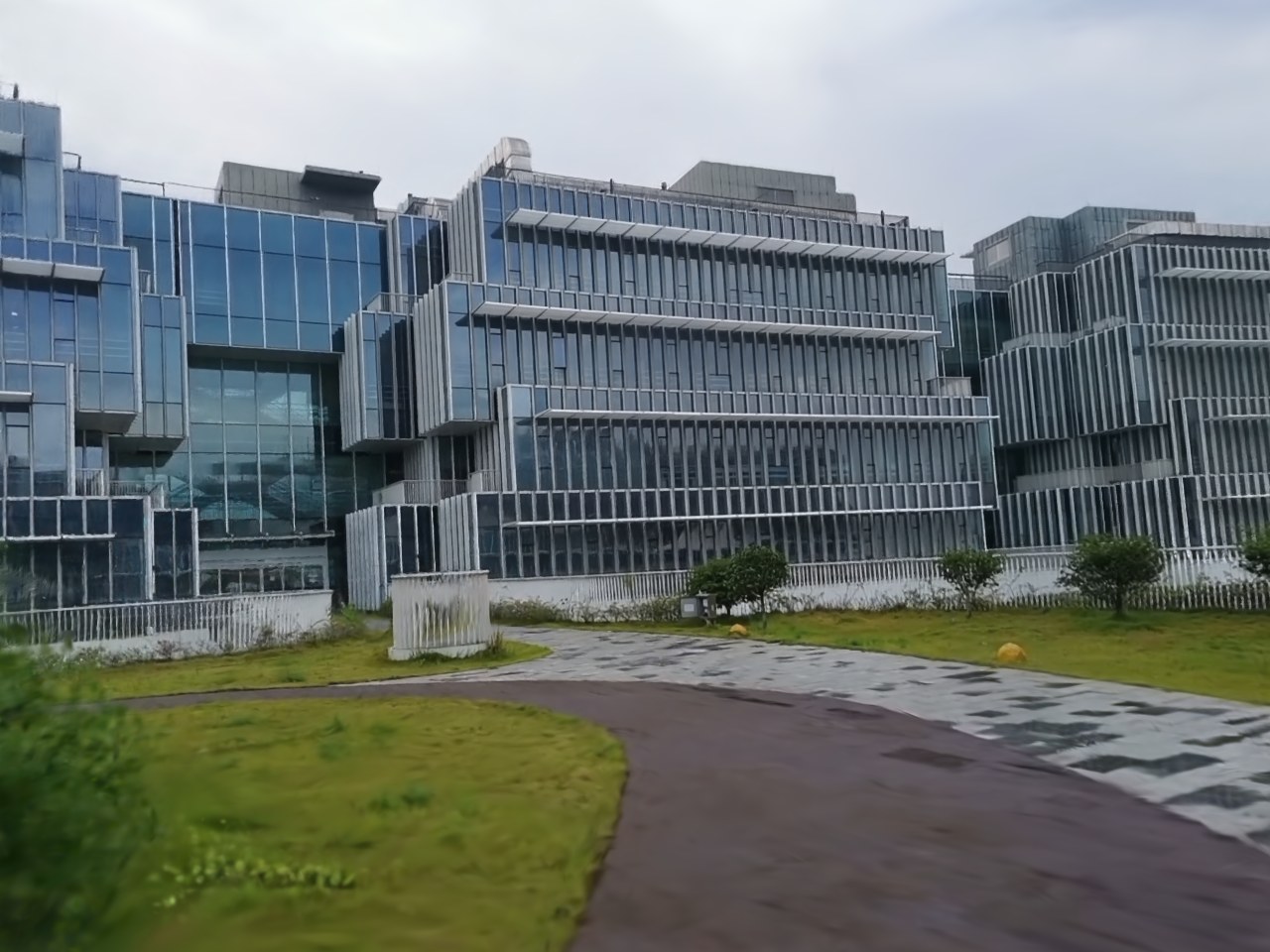}
        \end{subfigure}\hfill
        \begin{subfigure}[b]{0.14\linewidth}
            \includegraphics[width=\linewidth]{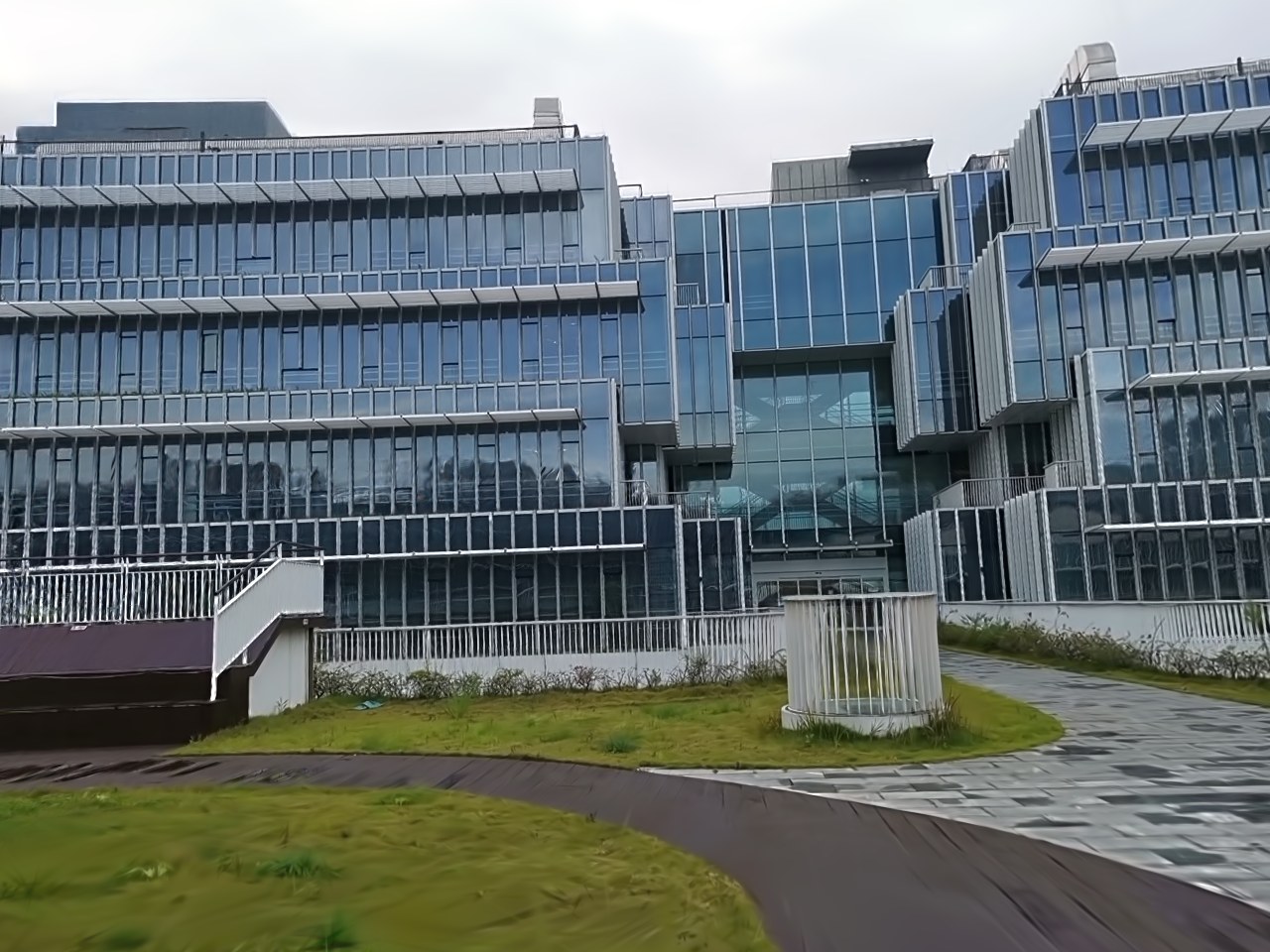}
        \end{subfigure}\hfill
        \begin{subfigure}[b]{0.14\linewidth}
            \includegraphics[width=\linewidth]{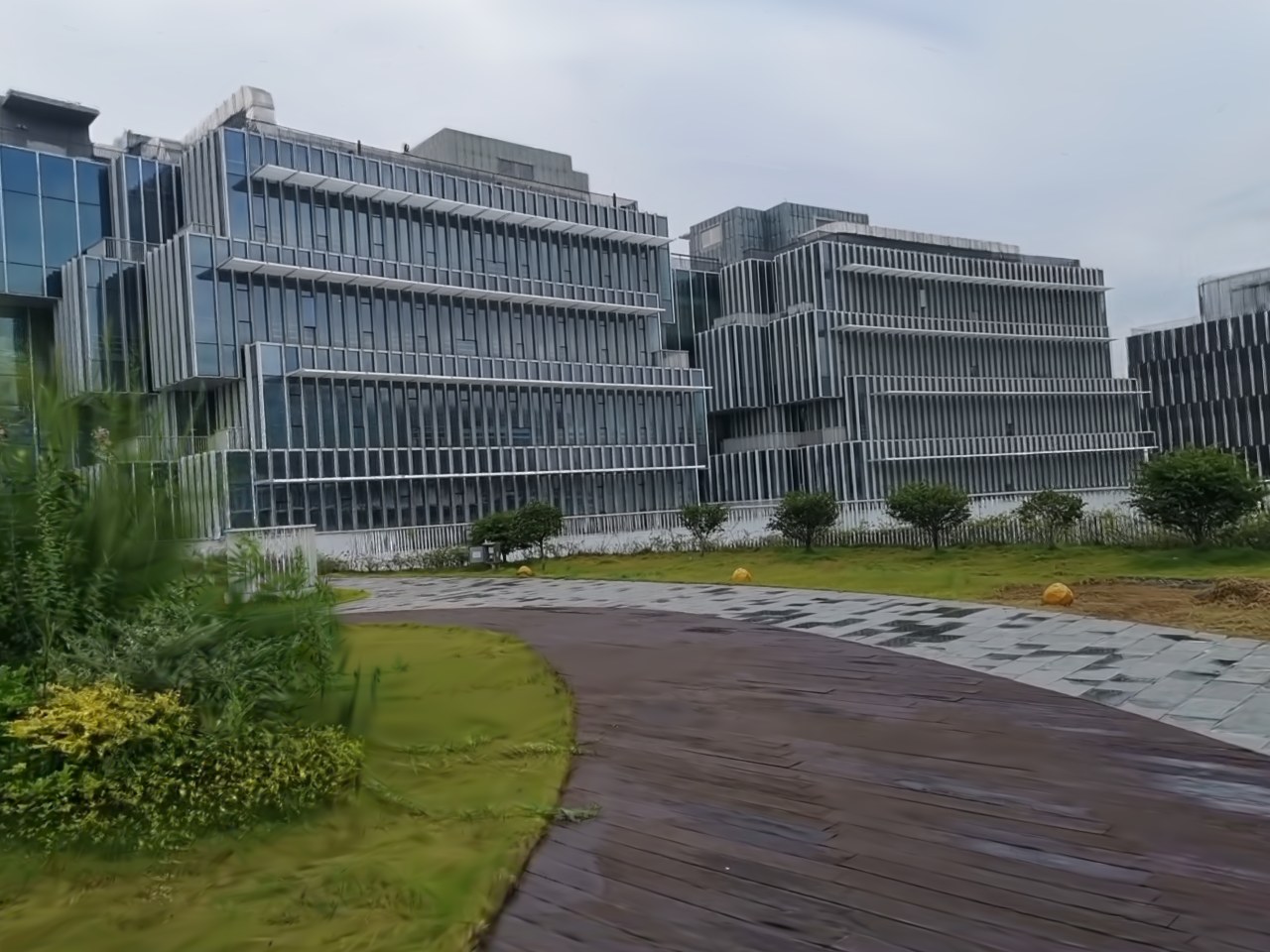}
        \end{subfigure}\hfill
        \begin{subfigure}[b]{0.14\linewidth}
            \includegraphics[width=\linewidth]{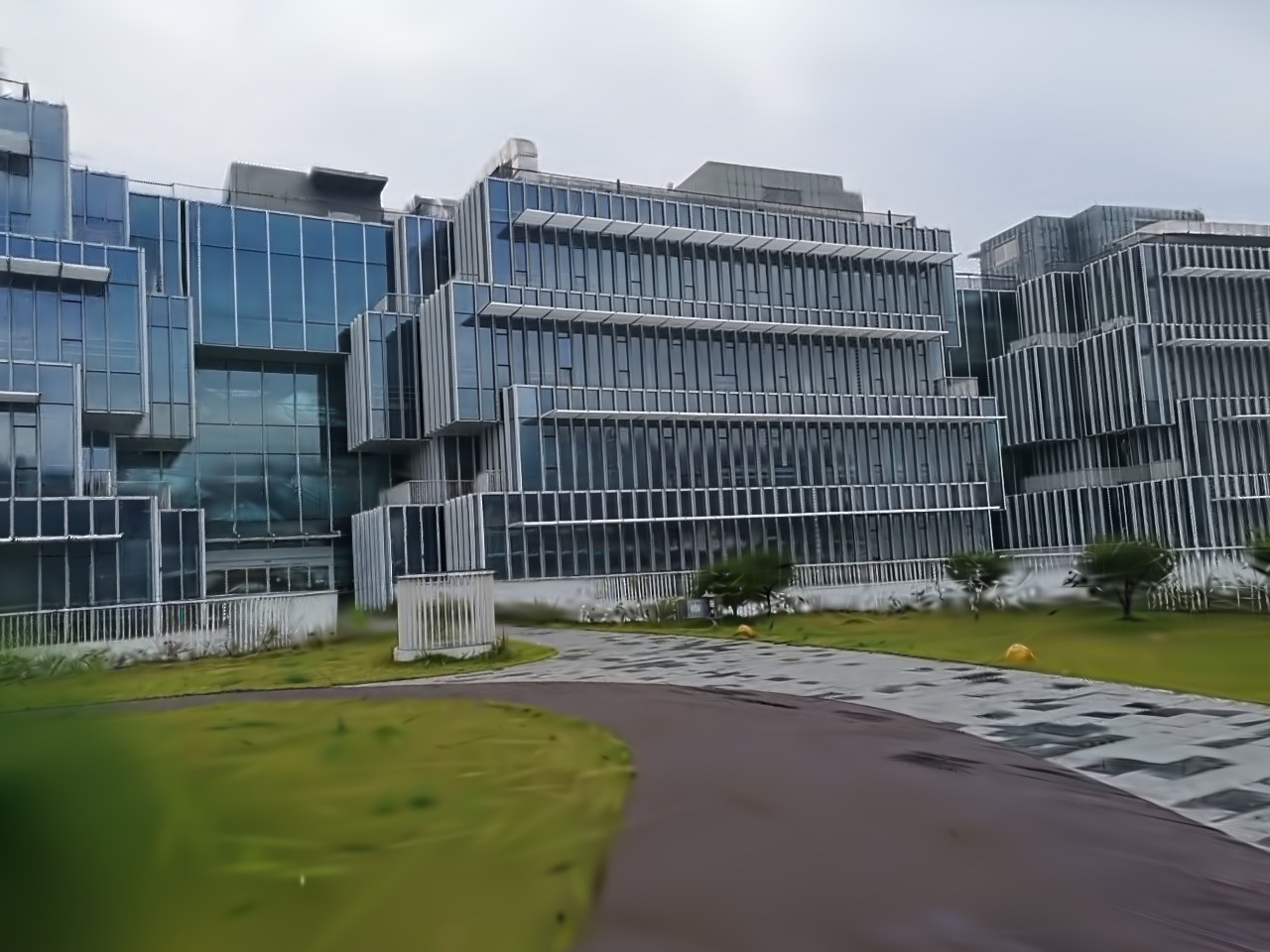}
        \end{subfigure}\hfill
        \begin{subfigure}[b]{0.14\linewidth}
            \includegraphics[width=\linewidth]{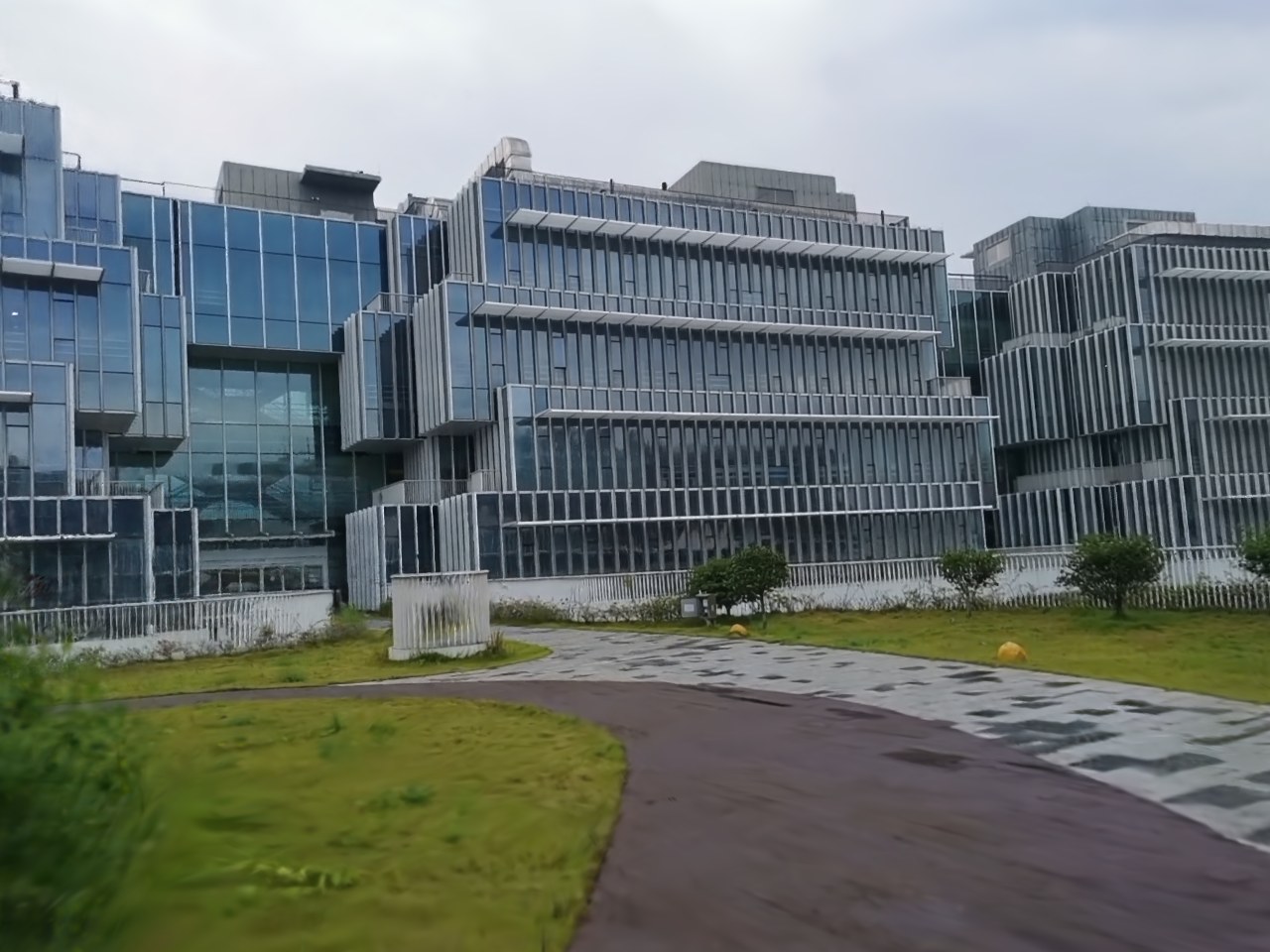}
        \end{subfigure}\hfill
        \begin{subfigure}[b]{0.14\linewidth}
            \includegraphics[width=\linewidth]{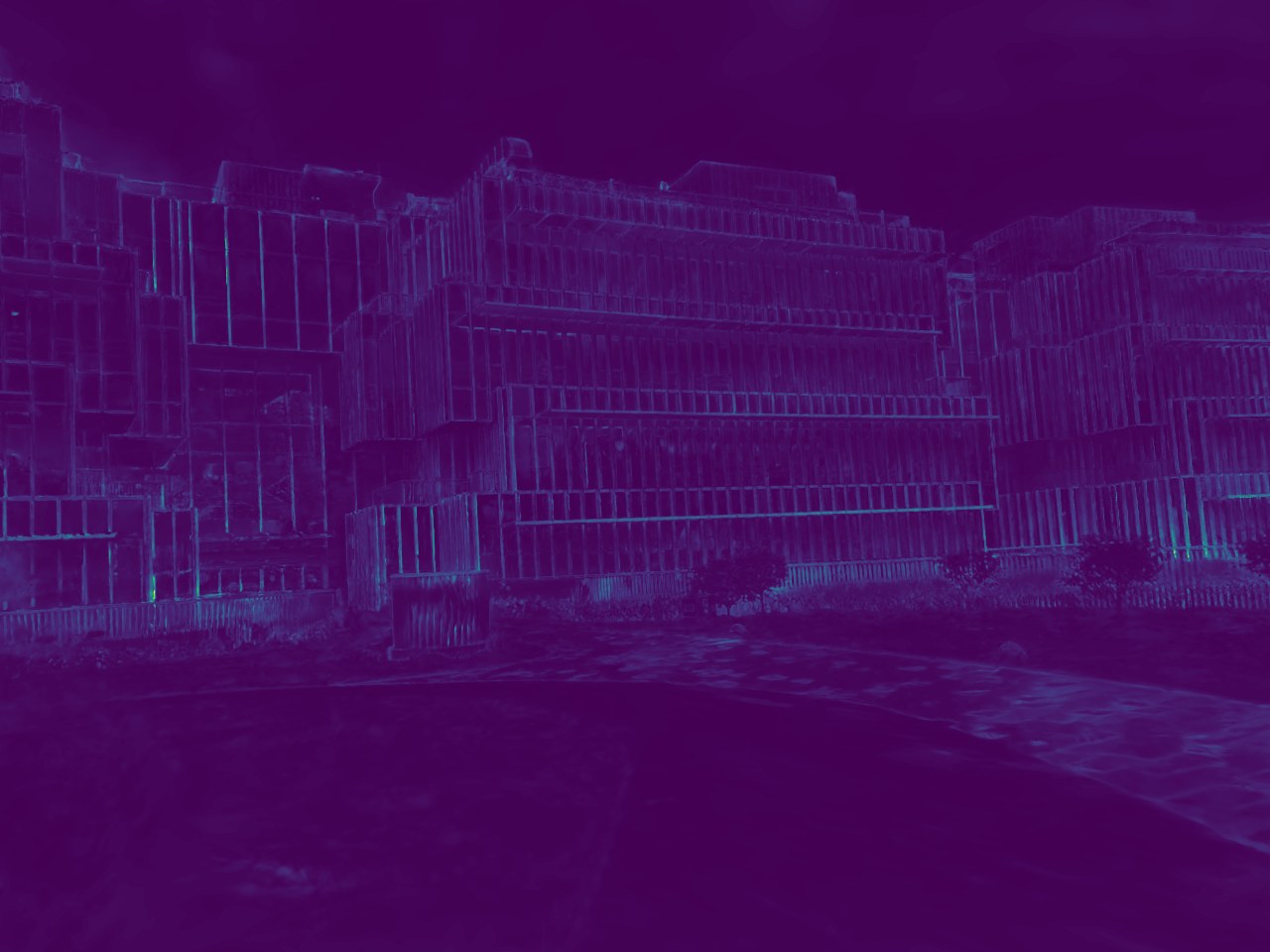}
        \end{subfigure}
    \end{minipage}

    \vspace{0.3em}

    \begin{minipage}[t]{\linewidth}
        \centering
        {\small \textbf{Indoor Blur}}\\[0.1em]
        \begin{subfigure}[b]{0.14\linewidth}
            \includegraphics[width=\linewidth]{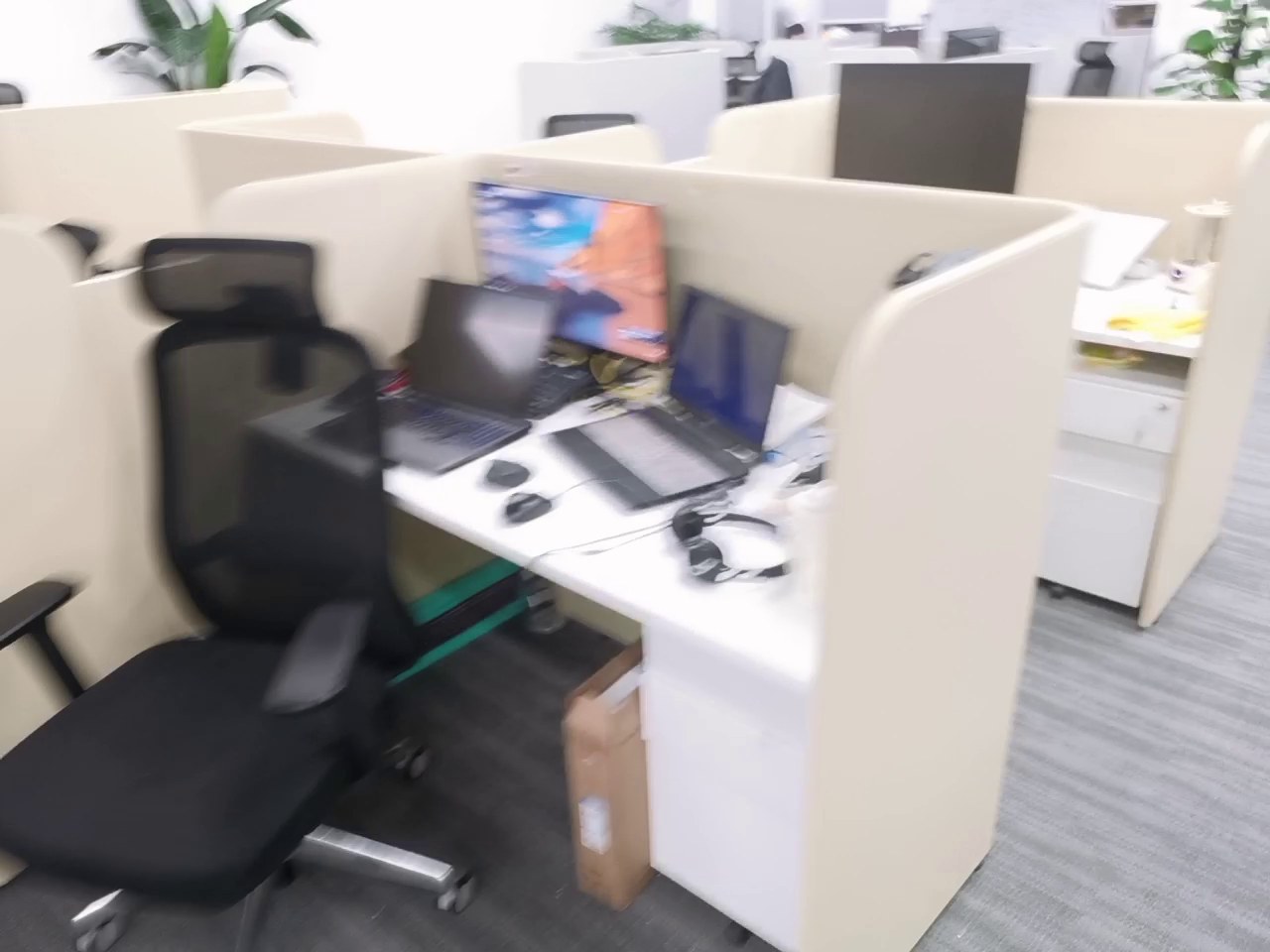}
        \end{subfigure}\hfill
        \begin{subfigure}[b]{0.14\linewidth}
            \includegraphics[width=\linewidth]{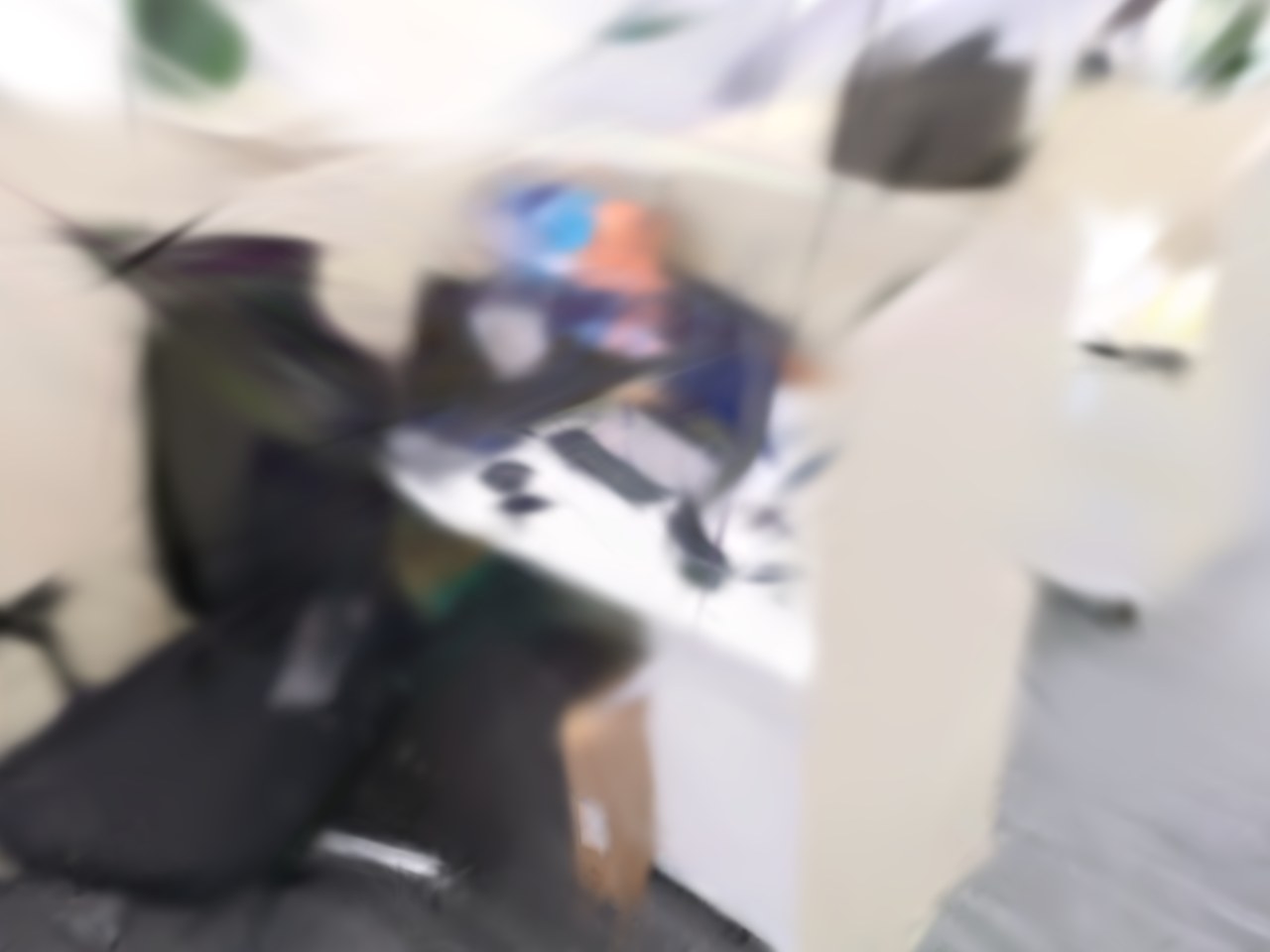}
        \end{subfigure}\hfill
        \begin{subfigure}[b]{0.14\linewidth}
            \includegraphics[width=\linewidth]{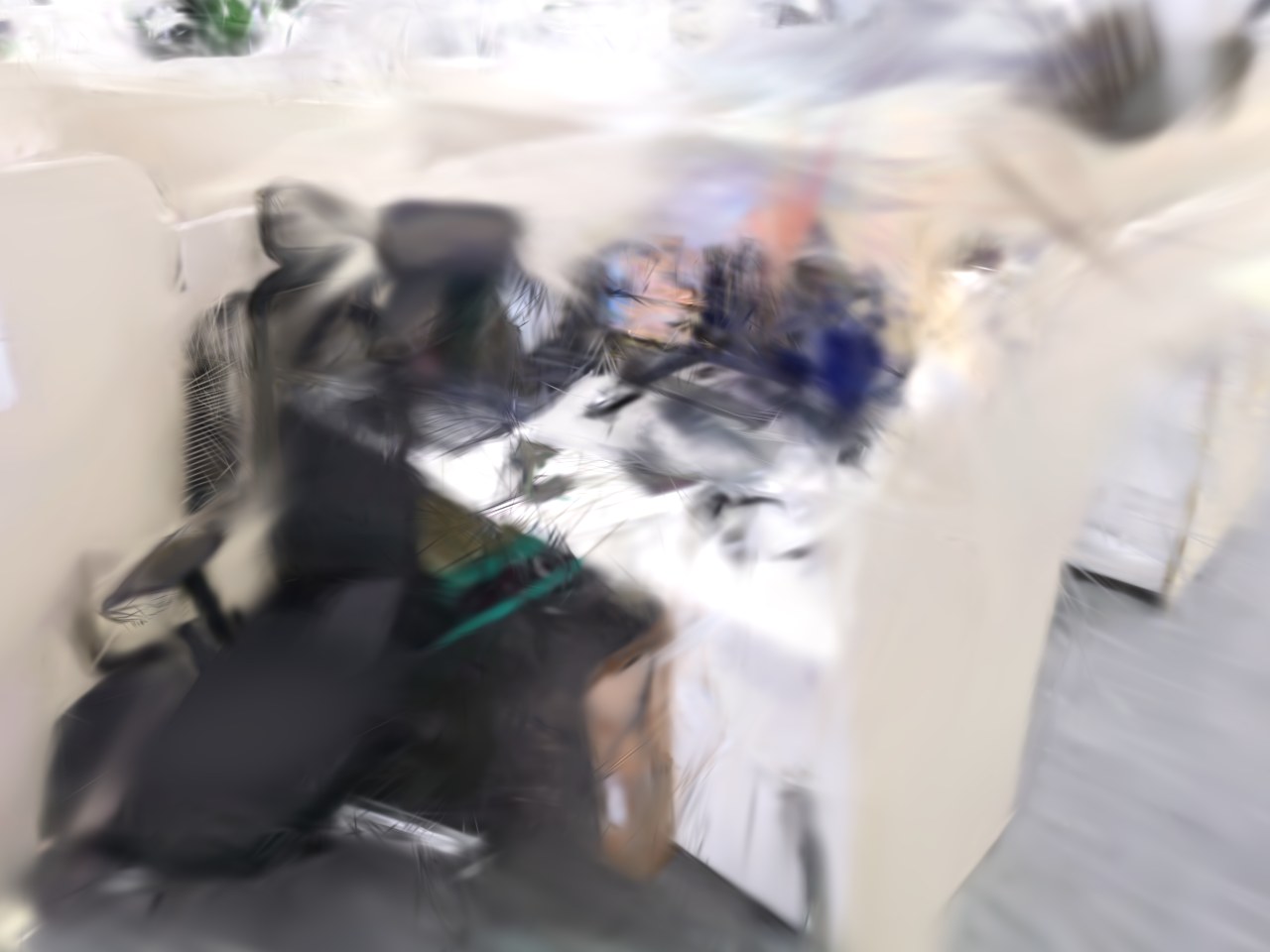}
        \end{subfigure}\hfill
        \begin{subfigure}[b]{0.14\linewidth}
            \includegraphics[width=\linewidth]{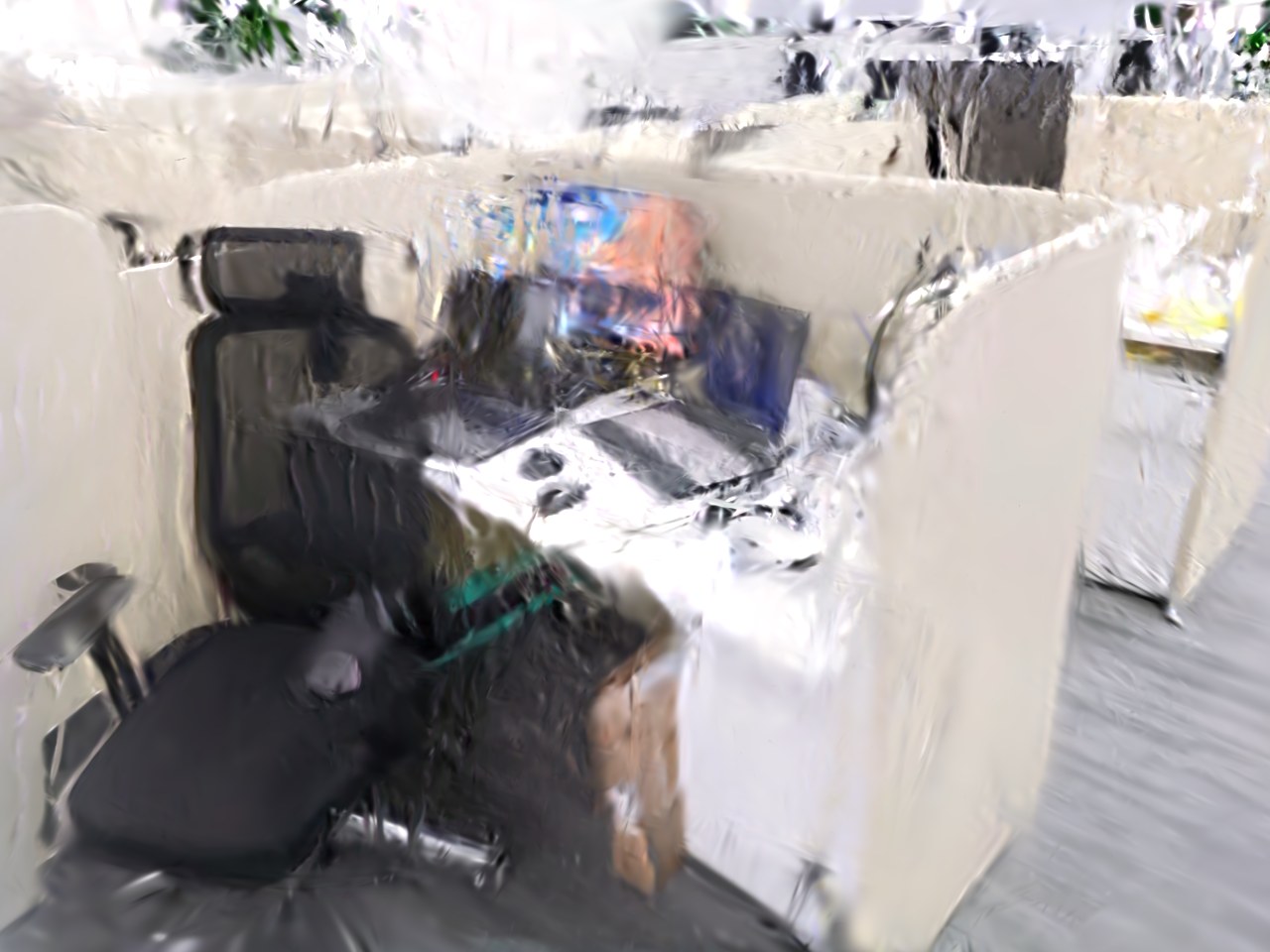}
        \end{subfigure}\hfill
        \begin{subfigure}[b]{0.14\linewidth}
            \includegraphics[width=\linewidth]{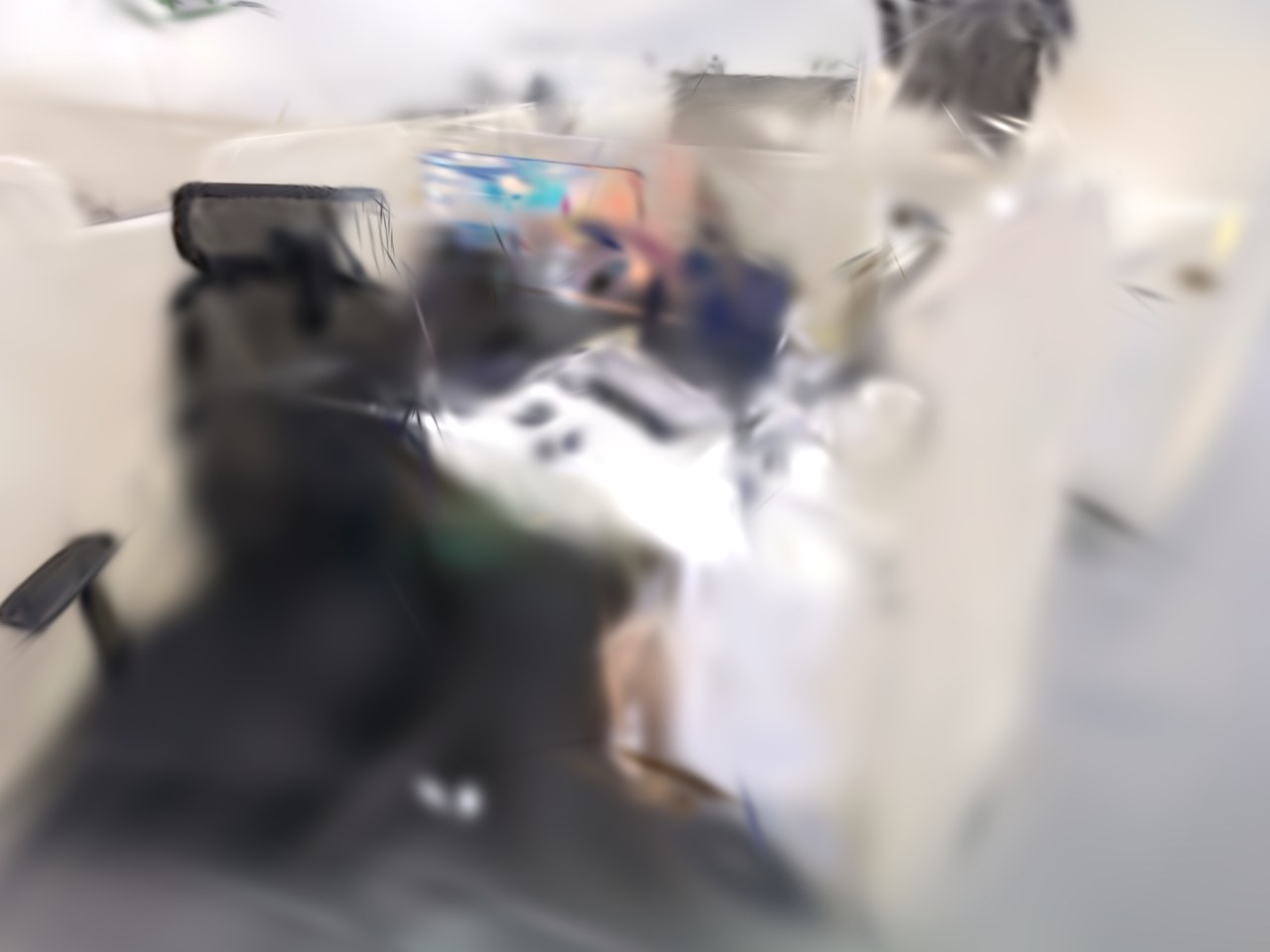}
        \end{subfigure}\hfill
        \begin{subfigure}[b]{0.14\linewidth}
            \includegraphics[width=\linewidth]{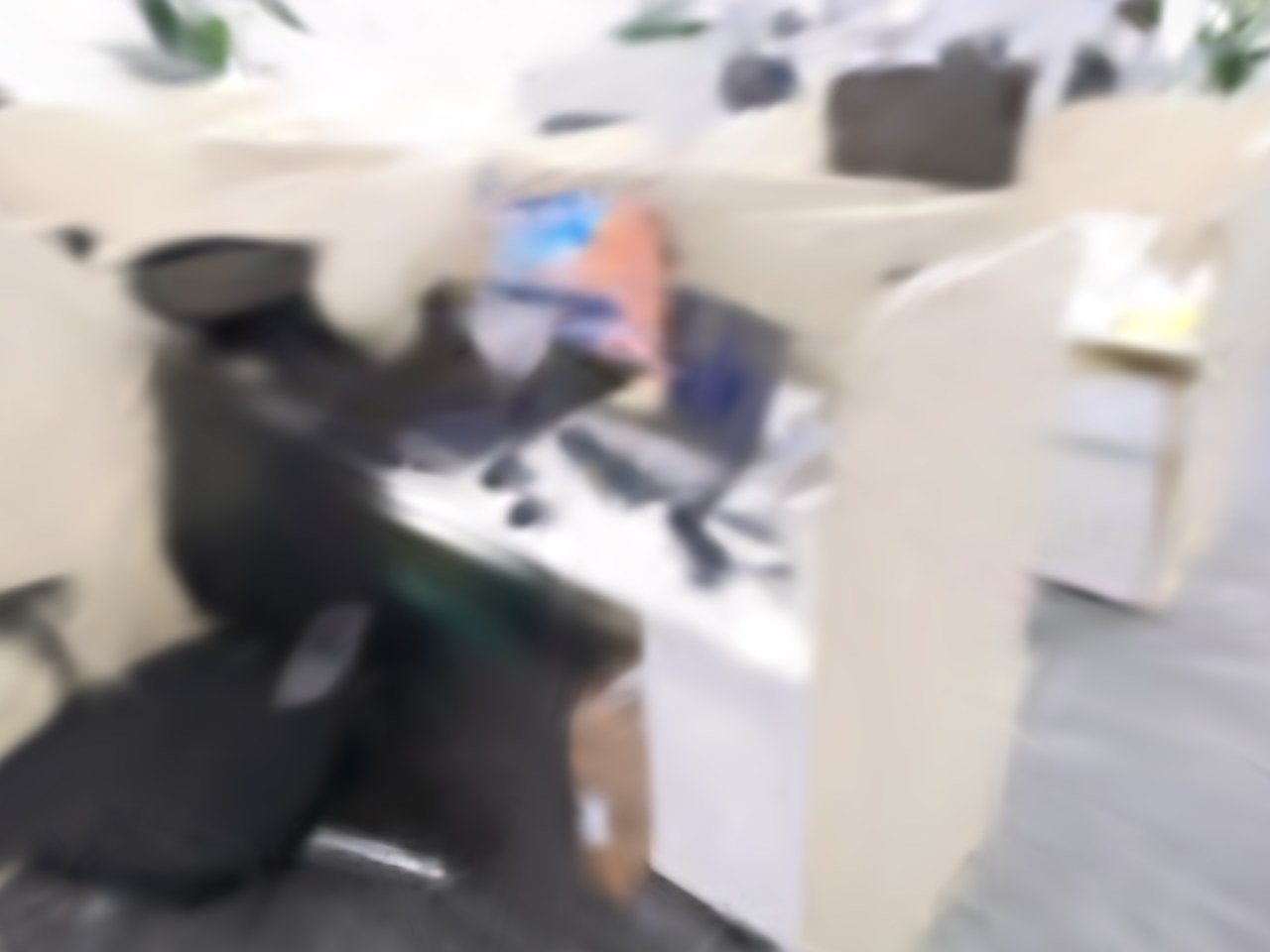}
        \end{subfigure}\hfill
        \begin{subfigure}[b]{0.14\linewidth}
            \includegraphics[width=\linewidth]{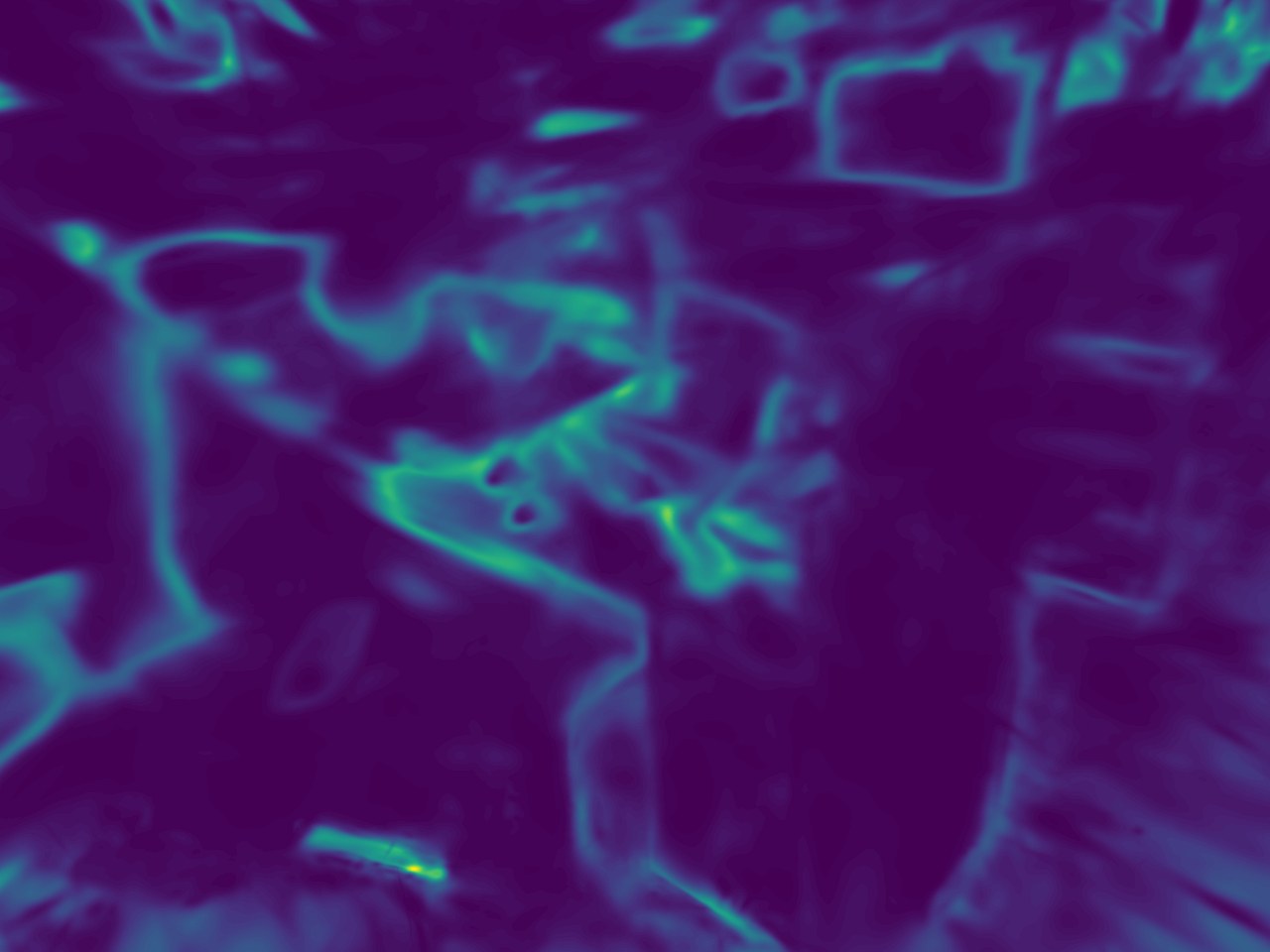}
        \end{subfigure}
    \end{minipage}

    \vspace{0.3em}

    \begin{minipage}[t]{\linewidth}
        \centering
        {\small \textbf{Outdoor Blur}}\\[0.1em]
        \begin{subfigure}[b]{0.14\linewidth}
            \includegraphics[width=\linewidth]{figures/gt4.jpg}
            \caption*{GT}
        \end{subfigure}\hfill
        \begin{subfigure}[b]{0.14\linewidth}
            \includegraphics[width=\linewidth]{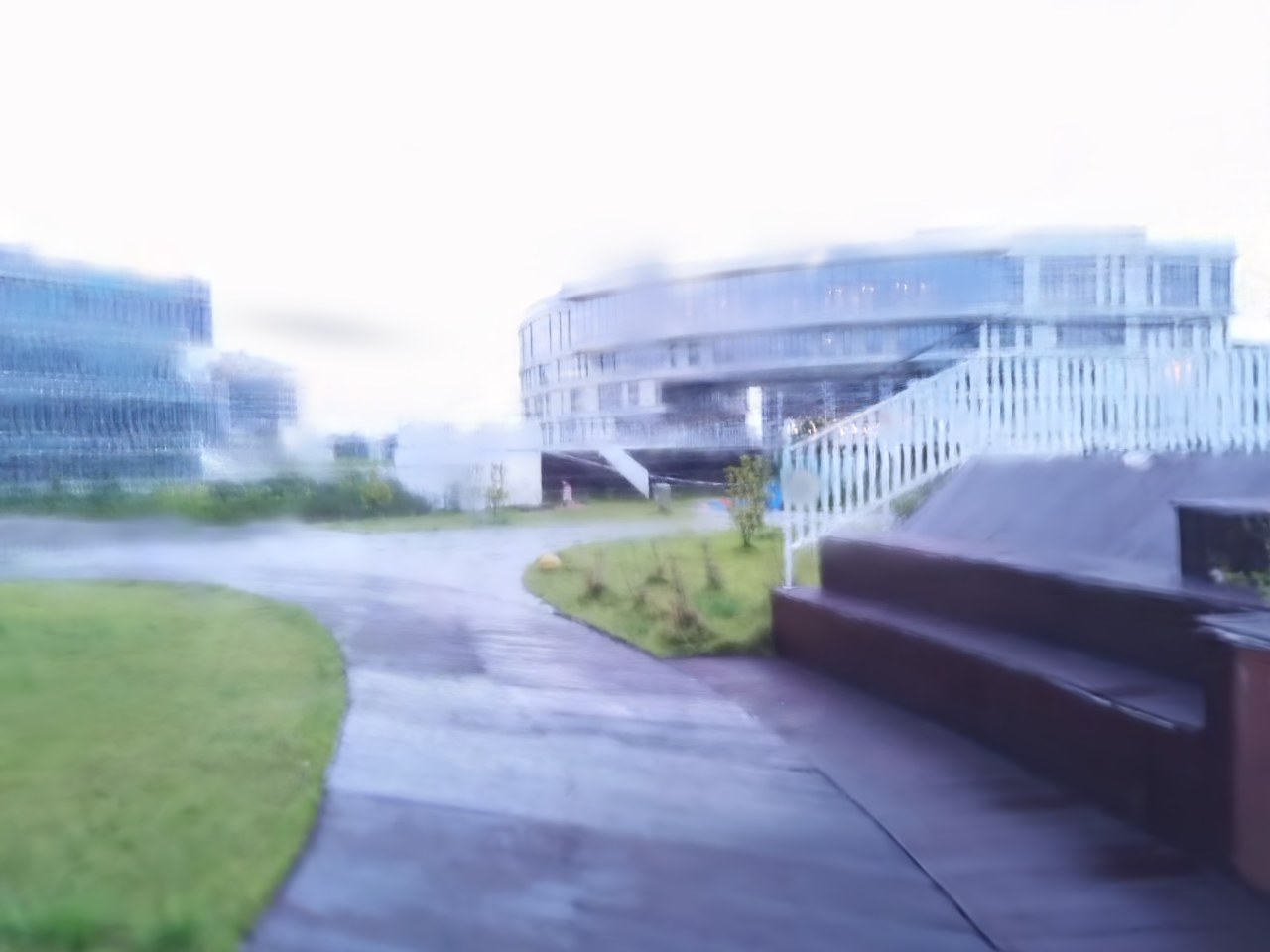}
            \caption*{3DGS}
        \end{subfigure}\hfill
        \begin{subfigure}[b]{0.14\linewidth}
            \includegraphics[width=\linewidth]{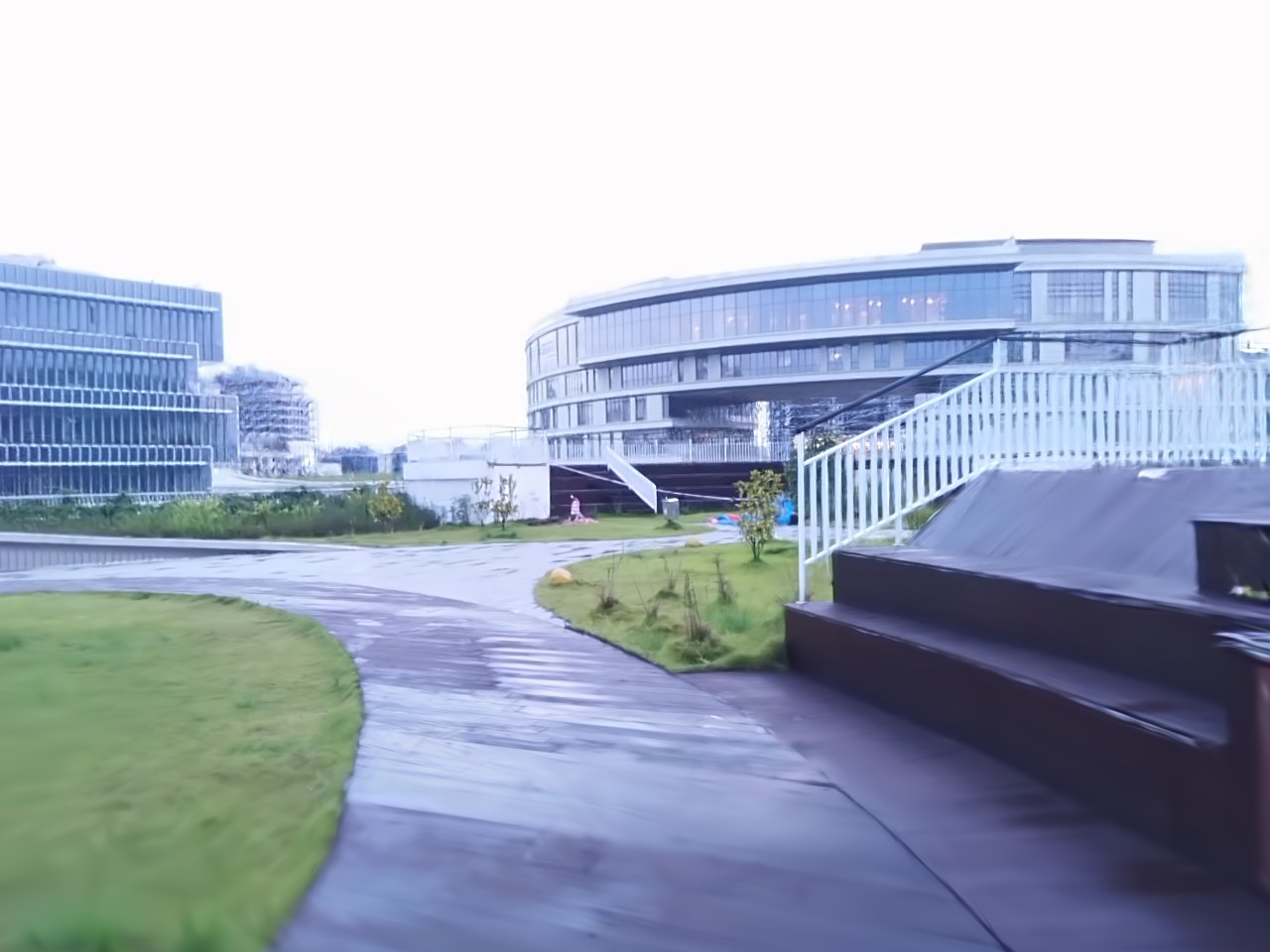}
            \caption*{BAGS}
        \end{subfigure}\hfill
        \begin{subfigure}[b]{0.14\linewidth}
            \includegraphics[width=\linewidth]{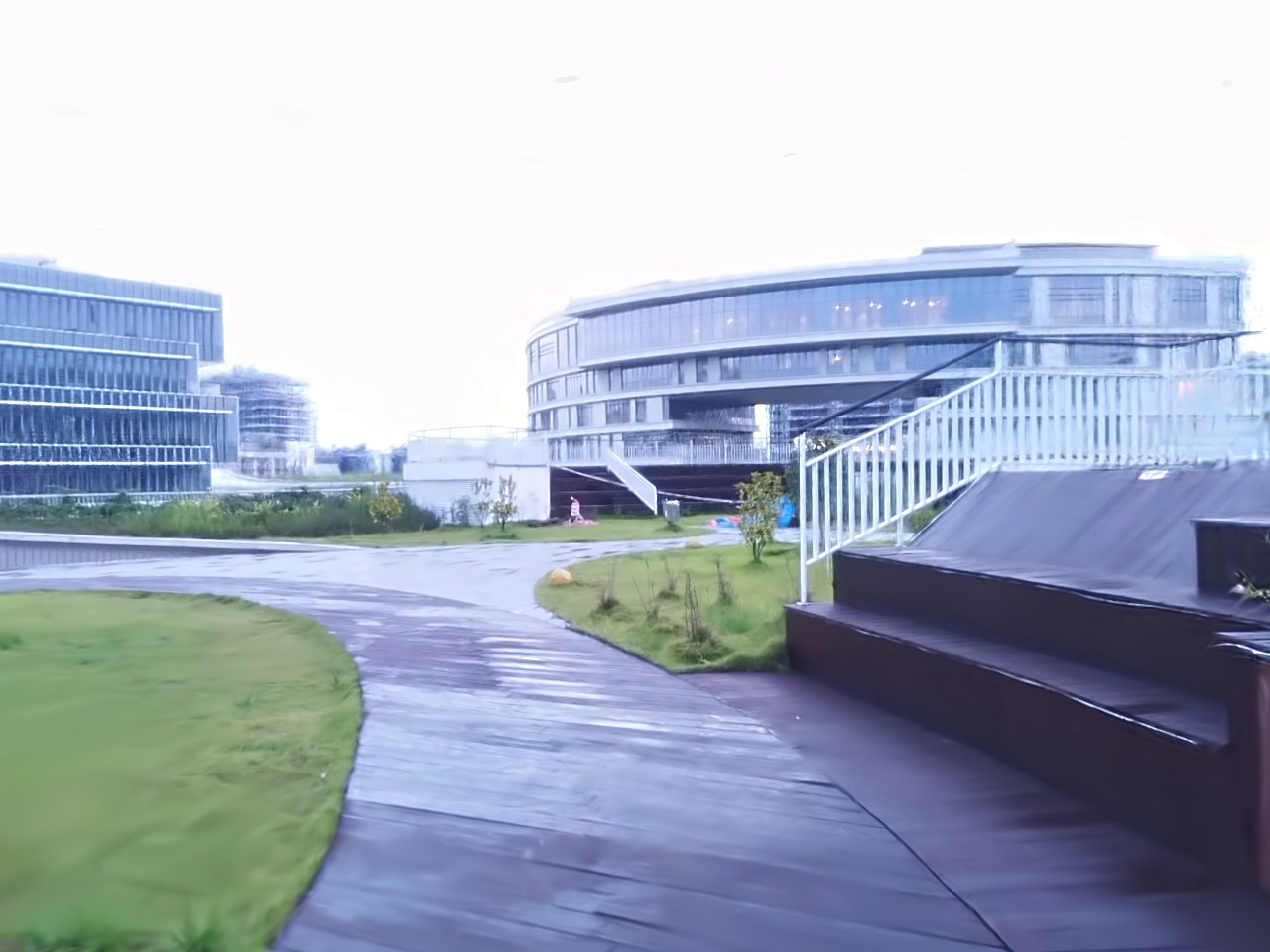}
            \caption*{BAD-GS}
        \end{subfigure}\hfill
        \begin{subfigure}[b]{0.14\linewidth}
            \includegraphics[width=\linewidth]{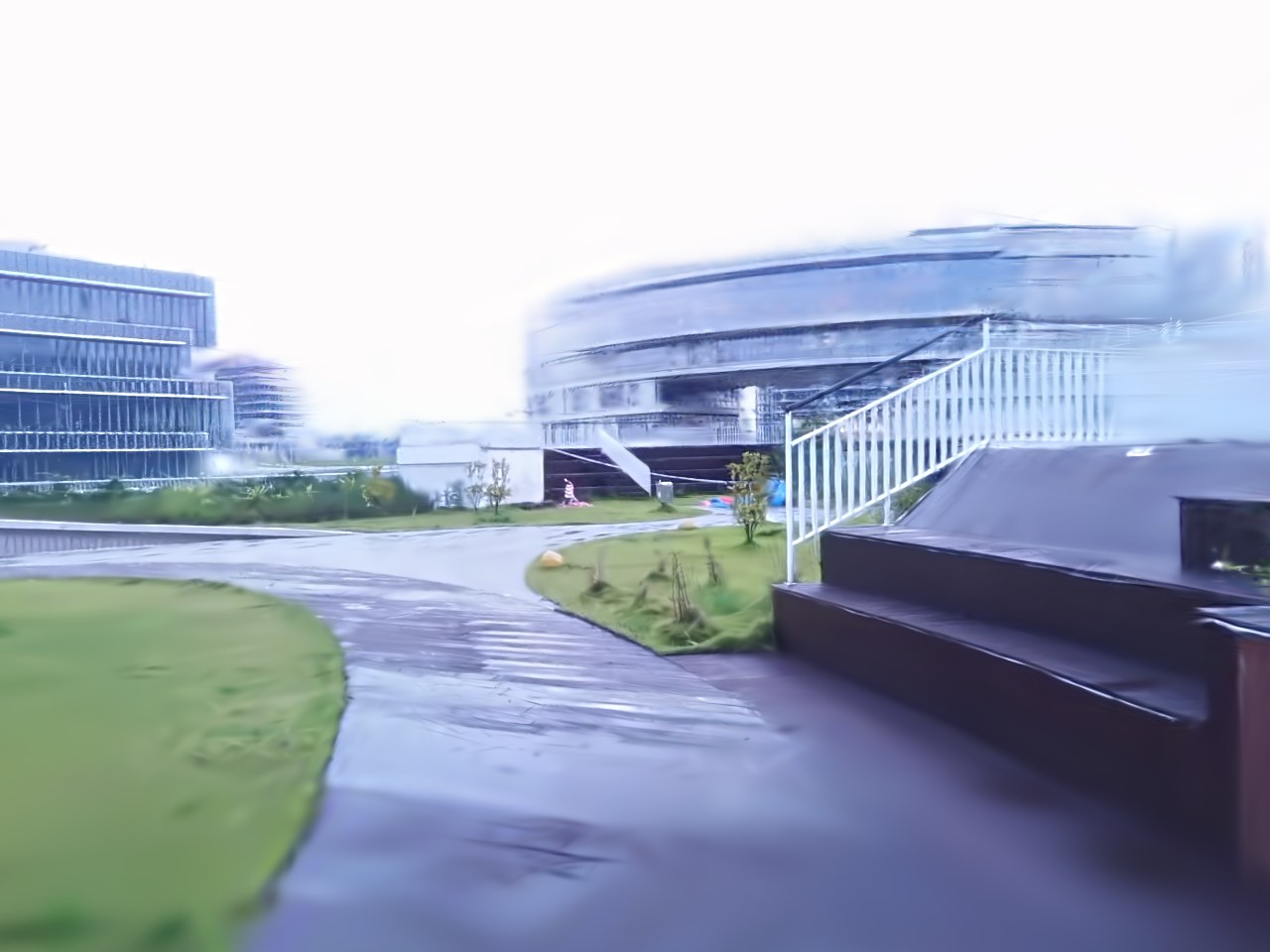}
            \caption*{Deblur-GS}
        \end{subfigure}\hfill
        \begin{subfigure}[b]{0.14\linewidth}
            \includegraphics[width=\linewidth]{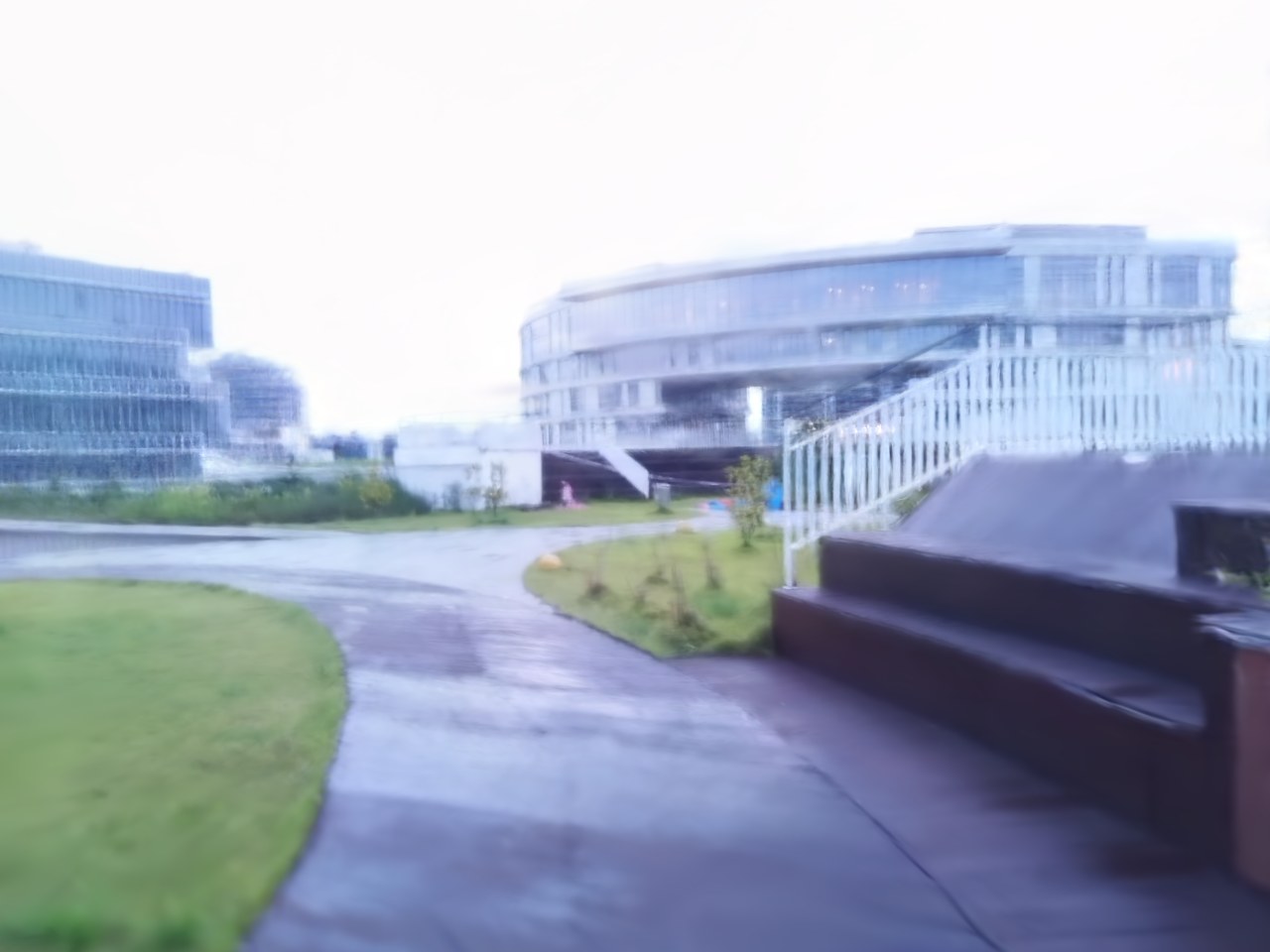}
            \caption*{Ours (RGB)}
        \end{subfigure}\hfill
        \begin{subfigure}[b]{0.14\linewidth}
            \includegraphics[width=\linewidth]{figures/6_4_color.jpg}
            \caption*{Ours (Unc.)}
        \end{subfigure}
    \end{minipage}

    \caption{Qualitative comparison on our real-world dataset. Each row represents a scenario (indoor clear, outdoor clear, indoor blur, outdoor blur). Columns: GT, 3DGS, BAGS, BAD-GS, Deblur-GS, Ours (RGB), and Ours (Uncertainty). Our method produces sharper reconstructions while the uncertainty map correctly localizes degraded regions.}
    \label{fig:qualitative-comparison}
\end{figure*}

\begin{figure*}[t]
    \centering

    \begin{minipage}[t]{\linewidth}
        \centering
        {\small \textbf{Cake}}\\[0.1em]
        \begin{subfigure}[b]{0.198\linewidth}
            \includegraphics[width=\linewidth]{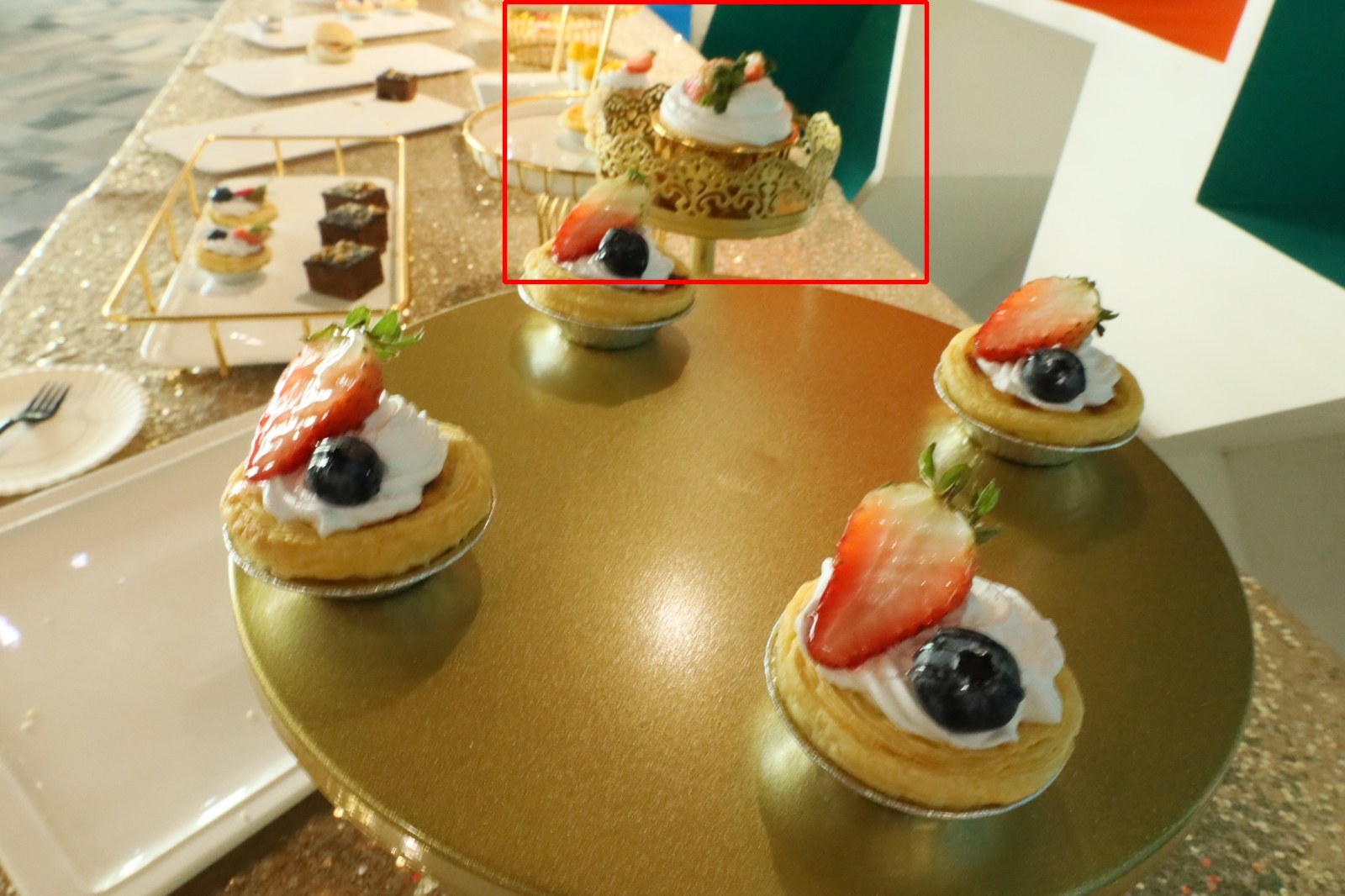}
        \end{subfigure}\hfill
        \begin{subfigure}[b]{0.198\linewidth}
            \includegraphics[width=\linewidth]{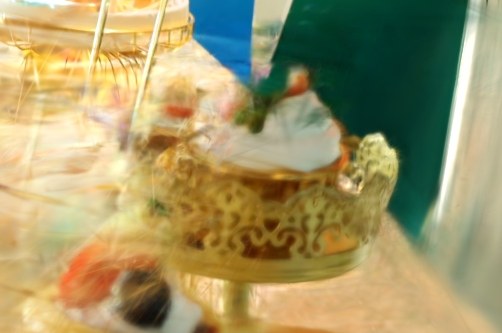}
        \end{subfigure}\hfill
        \begin{subfigure}[b]{0.198\linewidth}
            \includegraphics[width=\linewidth]{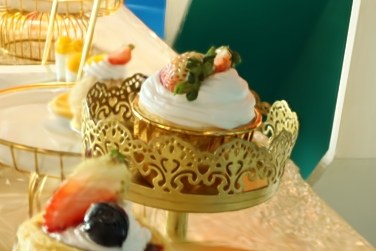}
        \end{subfigure}\hfill
        \begin{subfigure}[b]{0.198\linewidth}
            \includegraphics[width=\linewidth]{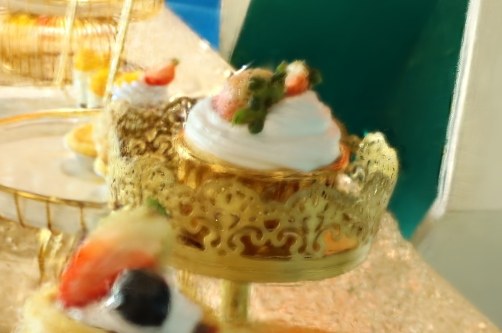}
        \end{subfigure}\hfill
        \begin{subfigure}[b]{0.198\linewidth}
            \includegraphics[width=\linewidth]{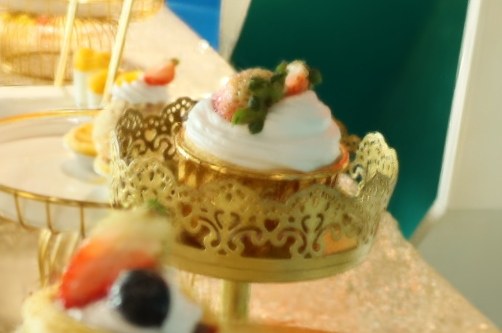}
        \end{subfigure}
    \end{minipage}

    \vspace{0.3em}

    \begin{minipage}[t]{\linewidth}
        \centering
        {\small \textbf{Cisco}}\\[0.1em]
        \begin{subfigure}[b]{0.198\linewidth}
            \includegraphics[width=\linewidth]{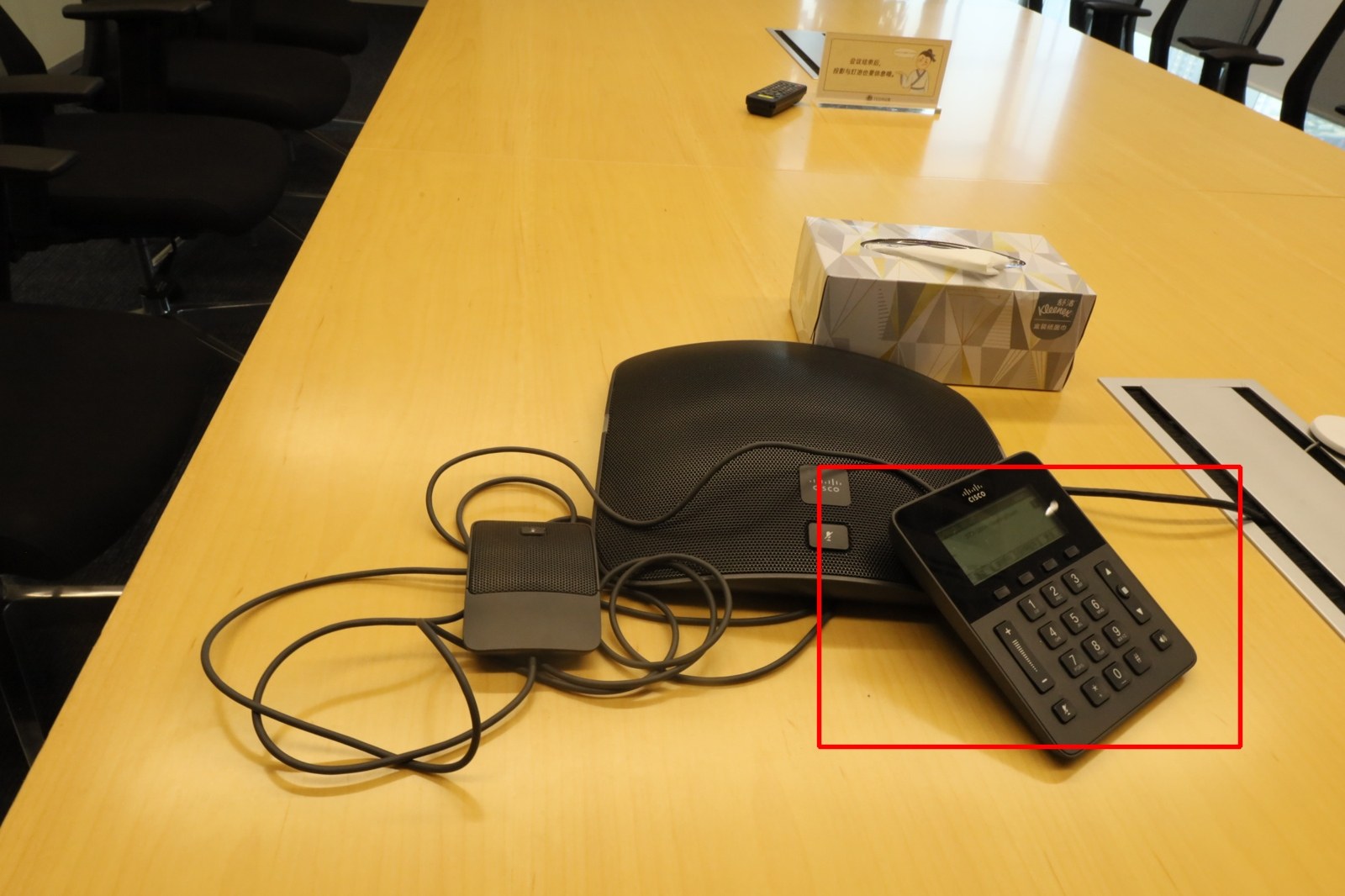}
        \end{subfigure}\hfill
        \begin{subfigure}[b]{0.198\linewidth}
            \includegraphics[width=\linewidth]{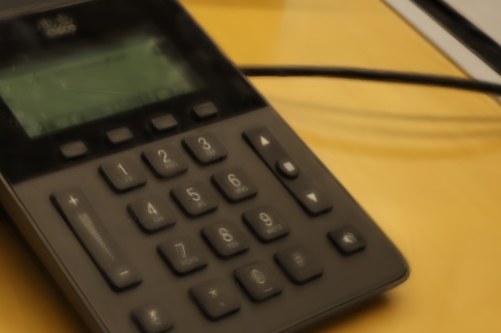}
        \end{subfigure}\hfill
        \begin{subfigure}[b]{0.198\linewidth}
            \includegraphics[width=\linewidth]{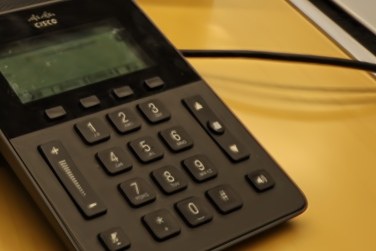}
        \end{subfigure}\hfill
        \begin{subfigure}[b]{0.198\linewidth}
            \includegraphics[width=\linewidth]{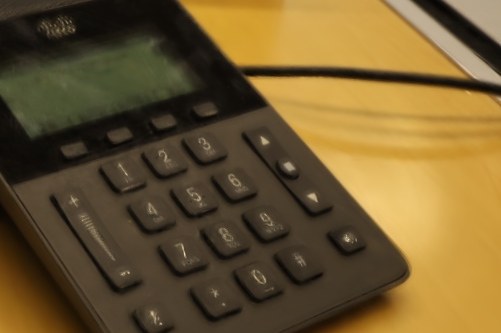}
        \end{subfigure}\hfill
        \begin{subfigure}[b]{0.198\linewidth}
            \includegraphics[width=\linewidth]{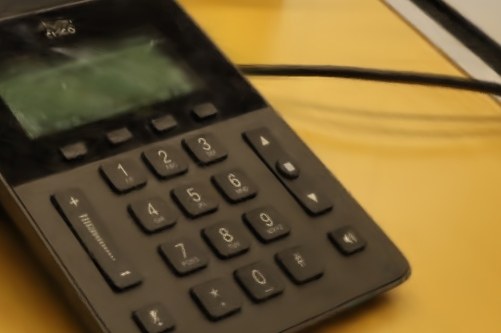}
        \end{subfigure}
    \end{minipage}

    \vspace{0.3em}

    \begin{minipage}[t]{\linewidth}
        \centering
        {\small \textbf{Sausage}}\\[0.1em]
        \begin{subfigure}[b]{0.198\linewidth}
            \includegraphics[width=\linewidth]{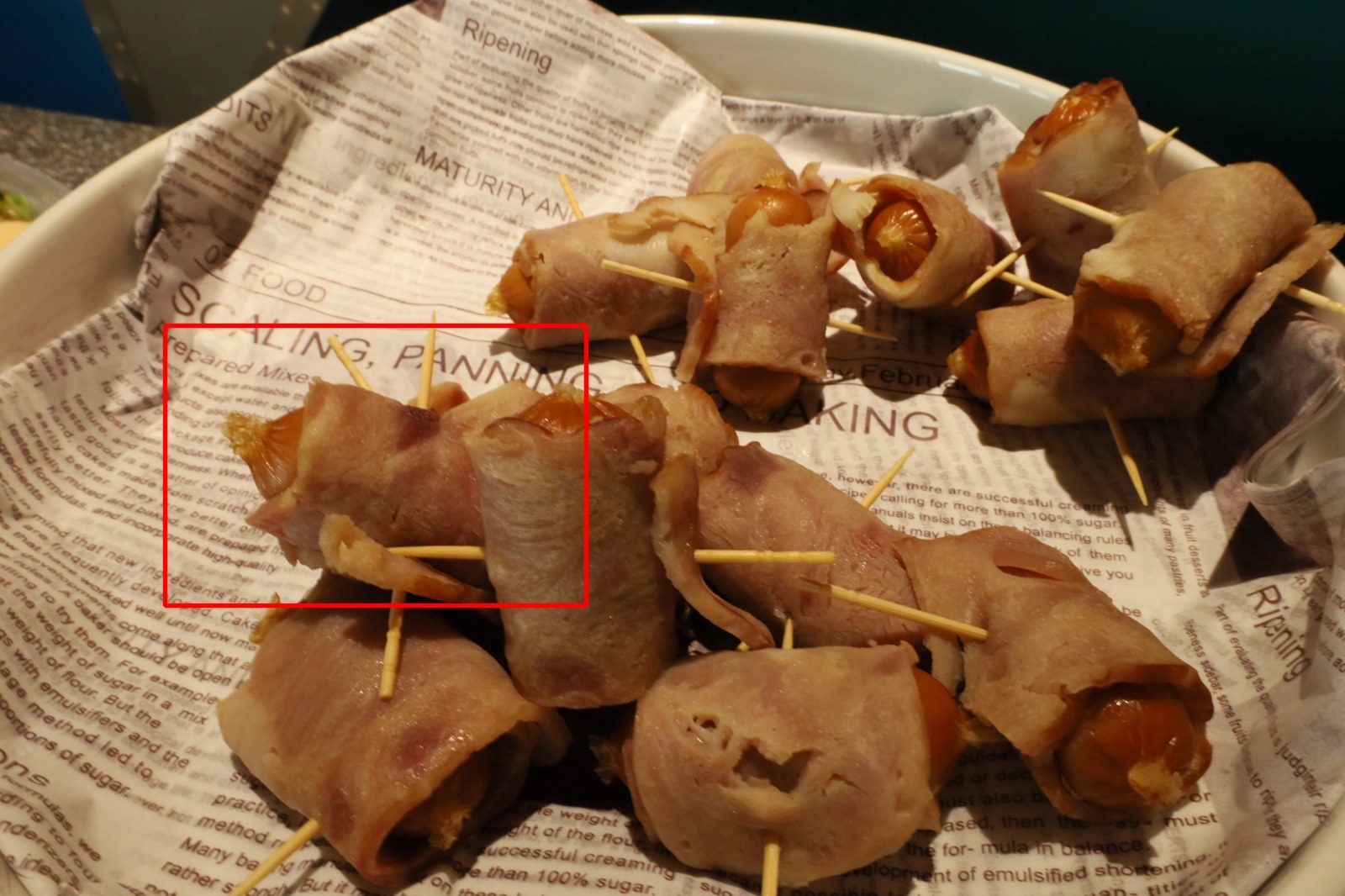}
        \end{subfigure}\hfill
        \begin{subfigure}[b]{0.198\linewidth}
            \includegraphics[width=\linewidth]{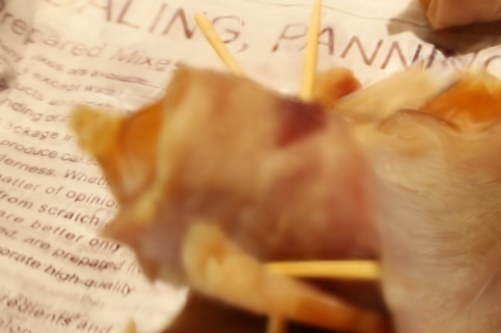}
        \end{subfigure}\hfill
        \begin{subfigure}[b]{0.198\linewidth}
            \includegraphics[width=\linewidth]{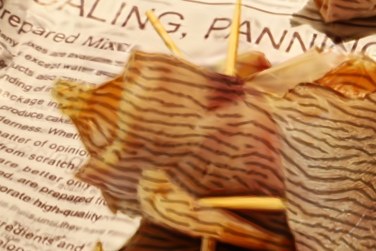}
        \end{subfigure}\hfill
        \begin{subfigure}[b]{0.198\linewidth}
            \includegraphics[width=\linewidth]{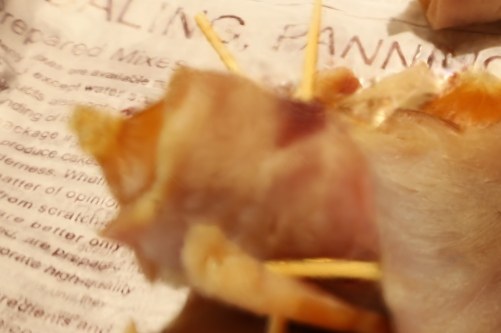}
        \end{subfigure}\hfill
        \begin{subfigure}[b]{0.198\linewidth}
            \includegraphics[width=\linewidth]{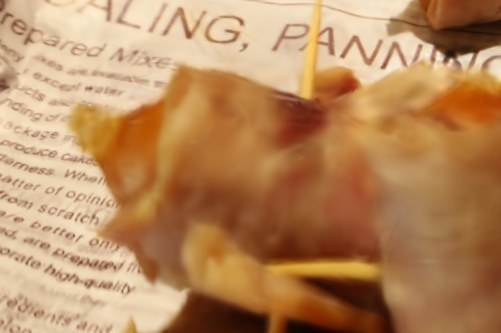}
        \end{subfigure}
    \end{minipage}

    \vspace{0.3em}

    \begin{minipage}[t]{\linewidth}
        \centering
        {\small \textbf{Tools}}\\[0.1em]
        \begin{subfigure}[b]{0.198\linewidth}
            \includegraphics[width=\linewidth]{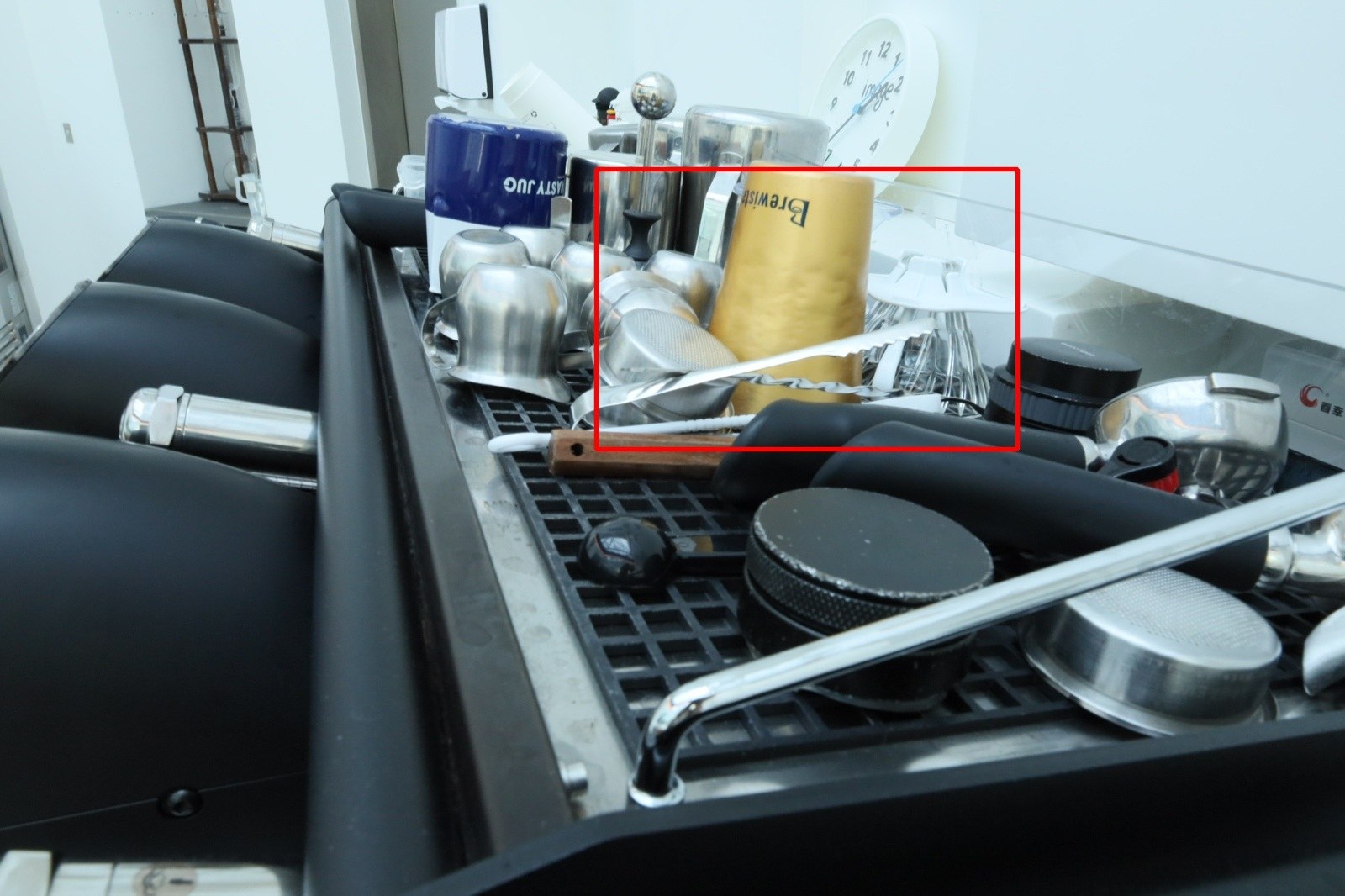}
            \caption*{GT (Full)}
        \end{subfigure}\hfill
        \begin{subfigure}[b]{0.198\linewidth}
            \includegraphics[width=\linewidth]{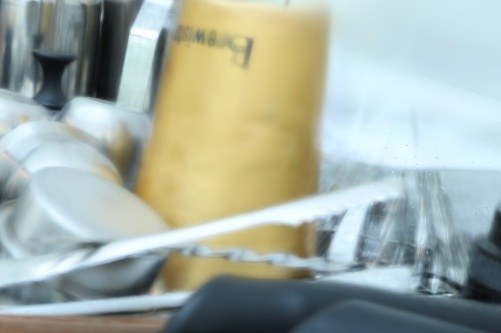}
            \caption*{3DGS}
        \end{subfigure}\hfill
        \begin{subfigure}[b]{0.198\linewidth}
            \includegraphics[width=\linewidth]{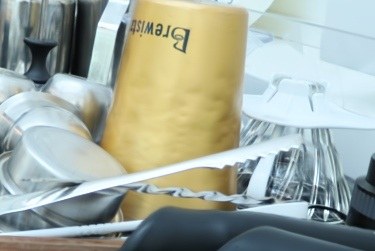}
            \caption*{BAGS}
        \end{subfigure}\hfill
        \begin{subfigure}[b]{0.198\linewidth}
            \includegraphics[width=\linewidth]{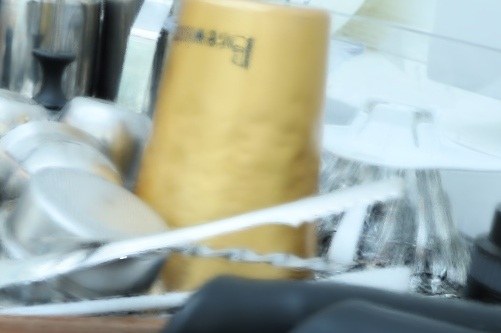}
            \caption*{DeblurGS}
        \end{subfigure}\hfill
        \begin{subfigure}[b]{0.198\linewidth}
            \includegraphics[width=\linewidth]{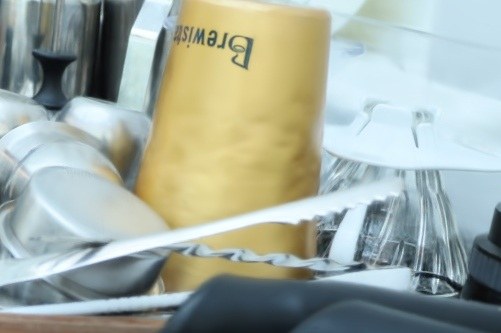}
            \caption*{Ours}
        \end{subfigure}
    \end{minipage}

    \caption{Qualitative comparison on the defocus benchmark. Cake, Cisco, and Sausage are 3 of the 7 quantitatively evaluated scenes (Table~\ref{tab:defocus-benchmark-appendix}); Tools is an additional captured scene shown for illustration only and is not part of the 7-scene quantitative benchmark. TrustGS preserves finer texture and edge details across diverse defocus patterns.}
    \label{fig:defocus-comparison}
\end{figure*}

Figures~\ref{fig:qualitative-comparison} and~\ref{fig:defocus-comparison} give additional qualitative comparisons on the real-world and defocus benchmarks (the Deblur-NeRF comparison, Figure~\ref{fig:deblurnerf-comparison}, appears in Section~\ref{sec:experiments}).

\section{Uncertainty Loss Derivation}
\label{sec:uncertainty-derivation}

In this section, we provide the detailed derivation of the uncertainty loss calculation for RGB images and the corresponding gradient computations. The uncertainty of RGB images is calculated by the variance of Gaussian points splatted in the image plane.

This appendix's gradient derivation with respect to $\alpha_i$ (Eq.~\ref{eq:appendix-alpha-grad-full}) already correctly includes the transmittance-recursion term for all $k>i$ Gaussians -- it was, and remains, the mathematically correct gradient. Our released CUDA implementation, however, did \emph{not} implement it: it used an incomplete approximation that dropped the recursive $k>i$ term and the transmittance factor entirely, which Section~\ref{sec:ablation} shows causes runaway densification and out-of-memory failure once $\hat{U}$ is optimized against a real target (Eq.~\ref{eq:hetero-loss}). We corrected the CUDA kernel to implement the derivation below in full (an additional recursive accumulator for the second moment $\mathbb{E}[c^2]$, analogous to the existing first-moment color-gradient accumulator), and all experimental results use the corrected kernel. We also generalize the loss below: rather than a hand-crafted target $U(x,y)$, the target residual in Eq.~\ref{eq:hetero-loss} is the true photometric residual itself, which calibrates substantially better; the derivation structure is unchanged and presented in its original, general form ($\hat{U}$ vs.\ an arbitrary target $U(x,y)$) below.

\subsection{Forward Projection of Uncertainty}

The uncertainty loss measures the squared difference between the rendered uncertainty $\hat{U}(x,y)$ and the target uncertainty $U(x,y)$:
\begin{equation}
L_{\text{unc}} = \sum_{x,y} \left( \hat{U}(x,y) - U(x,y) \right)^2.
\end{equation}

The forward projection of the uncertainty is defined as
\begin{equation}
\hat{U}(x,y) = \text{Var}(I(x,y)) = \mathbb{E}[I^2] - (\mathbb{E}[I])^2,
\end{equation}
where $\hat{U}(x,y)$ is the uncertainty of the RGB image in pixel $(x,y)$, and $I(x,y)$ is the RGB value in the pixel $(x,y)$.

The expectation of the RGB value is computed from the Gaussian points splatted to the image plane
\begin{equation}
\mathbb{E}[I(x,y)] = \sum_j w_j c_j,
\end{equation}
where $c_j$ is the RGB value of the $j$-th Gaussian point and $w_j$ is its weight. According to the rendering equation, the weight is defined as
\begin{equation}
w_j = \alpha_j G_j(x,y) T_j.
\end{equation}

The final formulation of the uncertainty is as follows.
\begin{equation}
\hat{U}(x, y) = \sum_j w_j c_j^2 - \left( \sum_j w_j c_j \right)^2.
\end{equation}

\subsection{Gradient Derivation}

For proper optimization, we derive gradients that include uncertainty effects. First, the color gradient incorporates the uncertainty weighting factor
\begin{equation}
\frac{\partial \mathcal{L}_{\text{recon}}}{\partial c_j} = \frac{2 p_j(x,y)}{\hat{U}(x,y) + \epsilon} (I_{\text{rendered}}(x,y) - I_{\text{target}}(x,y)).
\end{equation}

Next, the opacity gradient accounts for both the direct color contribution and the uncertainty effects
\begin{equation}
\frac{\partial \mathcal{L}_{\text{recon}}}{\partial \alpha_j} = \frac{\partial \mathcal{L}_{\text{recon}}}{\partial I_{\text{rendered}}} \frac{\partial I_{\text{rendered}}}{\partial \alpha_j} + \frac{\partial \mathcal{L}_{\text{recon}}}{\partial \hat{U}} \frac{\partial \hat{U}}{\partial \alpha_j},
\end{equation}
where the first term captures direct rendering effects, and the second term includes the downstream uncertainty influence on loss weighting. Similarly, the covariance gradients incorporate transmittance effects through the full rendering pipeline
\begin{equation}
\frac{\partial \mathcal{L}_{\text{recon}}}{\partial \Sigma_j} = \frac{\partial \mathcal{L}_{\text{recon}}}{\partial G_j} \frac{\partial G_j}{\partial \Sigma_j} + \sum_{k>j} \frac{\partial \mathcal{L}_{\text{recon}}}{\partial T_k} \frac{\partial T_k}{\partial G_j} \frac{\partial G_j}{\partial \Sigma_j}.
\end{equation}

\subsection{Backward Projection}

For the complete formulation using $w_{i,xy} = T_{i,xy} \alpha_i G_i(x,y)$, we must consider the transmittance effects.

\subsubsection{Gradient with Respect to Color $c_i$}
\begin{equation}
\begin{aligned}
\frac{\partial \mathcal{L}_{\text{unc}}}{\partial c_i} &= \sum_{x,y} 2(\hat{U}(x,y) - U(x,y)) \cdot \frac{\partial \hat{U}(x,y)}{\partial c_i} \\
&= \sum_{x,y} 2(\hat{U}(x,y) - U(x,y)) \cdot \left( w_{i,xy} (2c_i - 2\mathbb{E}[I]) \right) \\
&= \sum_{x,y} 4 (\hat{U}(x,y) - U(x,y)) \cdot w_{i,xy} (c_i - \mathbb{E}[I]).
\end{aligned}
\label{eq:appendix-color-grad}
\end{equation}
In the incomplete CUDA formulation, this color term is exact, while the terms below (opacity, position, covariance) omit transmittance-recursion contributions.

\subsubsection{Gradient with Respect to Opacity $\alpha_i$}
Since $w_{i,xy} = T_{i,xy} \alpha_i G_i(x,y)$, the gradient must consider both the direct dependency and the influence through the transmittance of later Gaussians.

The gradient of the uncertainty with respect to $\alpha_i$ is:
\begin{equation}
\begin{aligned}
\frac{\partial \mathcal{L}_{\text{unc}}}{\partial \alpha_i} &= \sum_{x,y} 2(\hat{U}(x,y) - U(x,y)) \cdot \frac{\partial \hat{U}(x,y)}{\partial \alpha_i} \\
&= \sum_{x,y} 2(\hat{U}(x,y) - U(x,y)) \\
&\sum_{k} \frac{\partial \hat{U}(x,y)}{\partial w_{k,xy}} \frac{\partial w_{k,xy}}{\partial \alpha_i},
\end{aligned}
\label{eq:appendix-alpha-grad}
\end{equation}
where
\begin{equation}
\frac{\partial \hat{U}(x,y)}{\partial w_{k,xy}} = c_k^2 - 2 \mathbb{E}[I] c_k
\end{equation}
and, crucially, $\partial w_{k,xy}/\partial \alpha_i$ is nonzero not only for $k=i$ but for \emph{every} $k>i$ -- increasing $\alpha_i$ reduces the transmittance available to every later Gaussian along the ray:
\begin{equation}
\frac{\partial w_{k,xy}}{\partial \alpha_i} =
\begin{cases}
T_{i,xy} G_i(x,y), & \text{if } k = i, \\
-\dfrac{T_{k,xy} \alpha_k G_k(x,y) G_i(x,y)}{1-\alpha_i G_i(x,y)}, & \text{if } k > i, \\
0, & \text{if } k < i.
\end{cases}
\end{equation}
The transmittance-recursive CUDA kernel evaluates the $k>i$ sum via a recursive second-moment accumulator built during the same back-to-front traversal already used for the (correctly-implemented) color gradient's first-moment accumulator, rather than a per-$i$ explicit sum, giving $O(1)$ additional memory per Gaussian rather than $O(N)$.

Thus,
\begin{equation}
\begin{aligned}
\frac{\partial \mathcal{L}_{\text{unc}}}{\partial \alpha_i} &= \sum_{x,y} 2(\hat{U}(x,y) - U(x,y)) \\
&\Bigg[(c_i^2 - 2\mathbb{E}[I]c_i) T_{i,xy} G_i(x,y) \nonumber \\
&\quad - \sum_{k>i} (c_k^2 - 2\mathbb{E}[I]c_k) \frac{T_{k,xy} \alpha_k G_k(x,y) G_i(x,y)}{1-\alpha_i G_i(x,y)} \Bigg].
\end{aligned}
\label{eq:appendix-alpha-grad-full}
\end{equation}
The incomplete kernel uses a non-recursive approximation for this expression (a fixed $0.33{\times}$ per-channel scaling of the direct, $k=i$ term, with the entire $k>i$ sum and the $T_{i,xy}$ transmittance factor omitted). Section~\ref{sec:ablation} shows this is the proximate cause of the OOM failure discussed above: without the $k>i$ term, gradients into position and covariance below are likewise incomplete (Sections~\ref{sec:appendix-position-grad}--\ref{sec:appendix-covariance-grad} inherit $\partial w_{k,xy}/\partial\alpha_i$'s structure), and we hypothesize the resulting ill-scaled position/covariance updates are what drives the observed uncontrolled densification.

\subsubsection{Gradient with Respect to Position $\mu_i$}
\label{sec:appendix-position-grad}
Similarly, since $w_{i,xy}$ depends on $\mu_i$ through $G_i(x,y)$, and $T_{k,xy}$ also depends on $G_i(x,y)$ if $k > i$, the chain rule applies.

The gradient is given by
\begin{align}
\frac{\partial \mathcal{L}_{\text{unc}}}{\partial \mu_i} &= \sum_{x,y} 2(\hat{U}(x,y) - U(x,y)) \sum_k \frac{\partial \hat{U}(x,y)}{\partial w_{k,xy}} \frac{\partial w_{k,xy}}{\partial \mu_i},
\end{align}
where
\begin{equation}
\frac{\partial w_{k,xy}}{\partial \mu_i} =
\begin{cases}
T_{i,xy} \alpha_i \frac{\partial G_i(x,y)}{\partial \mu_i}, & \text{if } k = i, \\
-\frac{T_{k,xy} \alpha_k G_k(x,y)}{1-\alpha_i G_i(x,y)} \alpha_i \frac{\partial G_i(x,y)}{\partial \mu_i}, & \text{if } k > i, \\
0, & \text{if } k < i,
\end{cases}
\end{equation}
and
\begin{equation}
\frac{\partial G_i(x,y)}{\partial \mu_i} = G_i(x,y) \cdot \Sigma_i^{-1}(p - \mu_i)
\end{equation}
since
\begin{equation}
G_i(x,y) = \exp\left( -\frac{1}{2} (p-\mu_i)^T \Sigma_i^{-1} (p-\mu_i) \right).
\end{equation}

Thus,
\begin{equation}
\begin{aligned}
\frac{\partial \mathcal{L}_{\text{unc}}}{\partial \mu_i} &= \sum_{x,y} 2(\hat{U}(x,y) - U(x,y)) \\
&\Bigg[(c_i^2 - 2\mathbb{E}[I]c_i) T_{i,xy} \alpha_i G_i(x,y) \nonumber \\
&\quad - \sum_{k>i} (c_k^2 - 2\mathbb{E}[I]c_k) \frac{T_{k,xy} \alpha_k G_k(x,y) \alpha_i G_i(x,y)}{1-\alpha_i G_i(x,y)} \Bigg] \\
&\cdot \Sigma_i^{-1}(p - \mu_i).
\end{aligned}
\end{equation}

\subsubsection{Gradient with Respect to Covariance $\Sigma_i$}
\label{sec:appendix-covariance-grad}
The derivation towards $\Sigma_i$ is similar, using:
\begin{equation}
\frac{\partial G_i(x,y)}{\partial \Sigma_i} = \frac{1}{2} G_i(x,y) \Sigma_i^{-1} (p-\mu_i)(p-\mu_i)^T \Sigma_i^{-1}.
\end{equation}

Thus, the full expression becomes
\begin{equation}
\begin{aligned}
\frac{\partial \mathcal{L}_{\text{unc}}}{\partial \Sigma_i} &= \sum_{x,y} 2(\hat{U}(x,y) - U(x,y)) \\
&\Bigg[(c_i^2 - 2\mathbb{E}[I]c_i) T_{i,xy} \alpha_i G_i(x,y) \nonumber \\
&\quad - \sum_{k>i} (c_k^2 - 2\mathbb{E}[I]c_k) \frac{T_{k,xy} \alpha_k G_k(x,y) \alpha_i G_i(x,y)}{1-\alpha_i G_i(x,y)} \Bigg] \nonumber \\
&\quad \cdot \frac{1}{2} \Sigma_i^{-1} (p-\mu_i)(p-\mu_i)^T \Sigma_i^{-1}.
\end{aligned}
\end{equation}

\subsubsection{Numerical Verification Scope}
\label{sec:appendix-gradcheck}
The analytic derivation and the divergence of an incomplete gradient (Section~\ref{sec:ablation}) do not by themselves validate the CUDA implementation. We therefore compared the corrected kernel with central finite differences on a small synthetic scene isolated from dataset loading. For an isolated single Gaussian, the gradients of $\hat{U}$ with respect to position $\mu_i$, color $c_i$, and opacity $\alpha_i$ match finite differences within $2$--$3\%$ relative error.

Scale and rotation are outside the verified subset. Their finite-difference discrepancies are tens to hundreds of percent and remain stable for step sizes from $10^{-2}$ to $10^{-3}$, which rules out truncation noise as the main explanation. The same discrepancy occurs when the loss is ordinary rendered color rather than $\hat{U}$, locating it in the shared covariance-backward path of the base renderer rather than in the uncertainty-specific gradient. The base renderer's 3D-covariance backward function matches its forward formula, further localizing the discrepancy to the upstream 2D/EWA covariance-backward input. Accordingly, our numerical correctness claim covers position, color, and opacity only; it does not cover scale or rotation.

\section{Heuristic Trust-Weighting Details}
\label{sec:adaptive-weighting-appendix}

This appendix gives the full formulation of the image/pixel trust-weighting heuristics summarized in Section~\ref{sec:adaptive-weighting}. As discussed there and evaluated in Section~\ref{sec:ablation} (Table~\ref{tab:smart-trust-removal}), this entire mechanism is replaced in the final configuration by the calibrated uncertainty loss of Section~\ref{sec:uncertainty-loss} and is specified here for completeness and reproducibility of the heuristic ablation baseline.

\textbf{Multiscale Sharpness Analysis.} Per-image sharpness is quantified using four complementary indicators: high-frequency spectral energy ratio $S_{\text{hf}}$~\cite{pertuz2013analysis}, gradient variance $S_{\text{grad}} = \mathrm{Var}(\|\nabla I\|)$ via Sobel operators~\cite{sobel1968isotropic}, Laplacian variance $S_{\text{lap}} = \mathrm{Var}(\nabla^2 I)$~\cite{canny2009computational}, and band-pass spectral power ratio
\begin{equation}
S_{\text{hfr}} = \frac{\sum_{f_1<|f|<f_2}|\hat{I}(f)|^2}{\sum_f |\hat{I}(f)|^2}
\end{equation}
(complementing the broadband $S_{\text{hf}}$). Each metric is min-max normalized and fused into a single score:
\begin{equation}
S_{\text{overall}} = \sum_{k} w_k \cdot S_k^{\text{norm}}, \quad \textstyle\sum_k w_k = 1,
\label{eq:multi-scale-sharpness}
\end{equation}
where $k \in \{\text{hf}, \text{grad}, \text{lap}, \text{hfr}\}$ and $w_k$ are fixed scalar weights (values in Section~\ref{sec:experiments}).

\textbf{Multi-Level Image Classification.} Given input images $\{I_i\}_{i=1}^{N}$ with sharpness scores $\{S_i\}$ and inter-indicator agreement $c_i = 1 - \mathrm{CoV}(S_i^{\text{hf}}, S_i^{\text{grad}}, S_i^{\text{lap}}, S_i^{\text{hfr}})$ (coefficient of variation, $c_i \in [0,1]$), images are partitioned into clusters by score quantiles, $\mathcal{C}_k = \{I_i \mid Q_{k/3}(S) < S_i \leq Q_{(k+1)/3}(S)\}$ for $k \in \{0,1,2\}$, where $Q_p(S)$ is the $p$-th quantile. Clear images are then
\begin{equation}
\mathcal{I}_{\text{clear}} = \mathcal{I}_{\text{clear}}^{(1)} \cup \mathcal{I}_{\text{clear}}^{(2)} \cup \mathcal{I}_{\text{clear}}^{(3)},
\end{equation}
where Level 1 applies relaxed confidence thresholds, $\mathcal{I}_{\text{clear}}^{(1)} = \{I_i \in \mathcal{C}_{\text{sharp}} \mid c_i > \tau_c\}$; Level 2 performs high-score direct classification, $\mathcal{I}_{\text{clear}}^{(2)} = \{I_i \mid S_i \geq Q_{\text{high}}(S)\}$; and Level 3 enforces multi-indicator consensus, $\mathcal{I}_{\text{clear}}^{(3)} = \{I_i \mid S_i \geq Q_{\text{mid}}(S) \wedge \sum_{m} \mathbb{I}[S_i^m > Q_m(S^m)] \geq \tau_{\text{consensus}}\}$, with $S_i^m$ the $m$-th sharpness indicator and $\mathbb{I}[\cdot]$ the indicator function.

\textbf{Differentiated Weight Assignment.} For clear images $I_i \in \mathcal{I}_{\text{clear}}$, the weight is
\begin{equation}
\begin{aligned}
w_i^{\text{clear}}
={}& w_0 + \alpha
\frac{S_i-S_{\text{thresh}}}
{\max(1,\,S_{\max}-S_{\text{thresh}})} \\
&+ \beta c_i
+ \gamma\,\mathbb{I}\!\left[S_i \geq Q_{\text{top}}(S)\right]c_i,
\end{aligned}
\label{eq:weight-clear}
\end{equation}
where $S_i$ is from Eq.~\ref{eq:multi-scale-sharpness}, $w_0$ is the base weight, and $\alpha, \beta, \gamma$ control the clarity, confidence, and top-tier bonus terms. Blurred images receive minimal weight $w_j^{\text{blur}} = \max(w_{\min}, \eta \cdot S_j / \bar{S} \cdot c_j)$, and medium-quality images use $w_k^{\text{medium}} = \min(w_{\text{cap}}, \max(w_{\text{floor}}, \lambda_{\text{med}} \cdot S_k / S_{\text{thresh}} \cdot c_k))$, where $\lambda_{\text{med}}$ is distinct from the DSSIM balance $\lambda_{\text{dssim}}$ (Eq.~\ref{eq:masked_weighted}).

\textbf{Dynamic Threshold Selection.} The sharpness threshold is re-derived during training from the distribution of the per-pixel uncertainty $\hat{U}$ (Section~\ref{sec:uncertainty-loss}): after a warm-up phase (iterations 1--500) in which all pixels are included, $\hat{U}$ is computed at each step and used to derive
\begin{equation}
\tau = \text{topk}(\hat{U}, k),\quad k = \lfloor \rho \cdot N \rfloor, \label{eq:threshold}
\end{equation}
where $\rho$ is the fraction of high-uncertainty pixels excluded and $N$ is the pixel count, giving a binary reliability mask $M(x,y) = \mathbb{I}[\hat{U}(x,y) < \tau]$ that retains the $(1{-}\rho)$ lowest-uncertainty pixels. We use $\rho{=}0.5$ throughout.

\textbf{Hyperparameters.} Core training settings: DSSIM balance $\lambda_{\text{dssim}}{=}0.2$, regularization $\lambda_{\text{anti}}{=}1.0$, $\lambda_{\text{reg}}{=}0.01$, uncertainty mask ratio $\rho{=}0.5$ (Eq.~\ref{eq:threshold}). For the heuristic stack above: multi-scale sharpness scoring (Eq.~\ref{eq:multi-scale-sharpness}) uses $w_{\text{hf}}{=}0.3$, $w_{\text{grad}}{=}0.3$, $w_{\text{lap}}{=}0.2$, $w_{\text{hfr}}{=}0.2$; classification thresholds $\tau_c{=}0.6$, $Q_{\text{high}}{=}0.75$, $Q_{\text{mid}}{=}0.50$, $Q_{\text{top}}{=}0.90$, $\tau_{\text{consensus}}{=}3$; weight assignment $w_0{=}1.0$, $\alpha{=}0.8$, $\beta{=}0.3$, $\gamma{=}0.3$, $w_{\min}{=}0.05$, $\eta{=}0.2$, $w_{\text{cap}}{=}0.8$, $w_{\text{floor}}{=}0.2$, $\lambda_{\text{med}}{=}0.6$, giving a clear/blur weight ratio $r{\approx}8$.

\textbf{Anti-Smearing Regularization.} For clear images with high quality scores, we add regularization terms intended to preserve high-frequency content and prevent smearing artifacts:
\begin{equation}
\begin{aligned}
\mathcal{L}_{\text{anti-smear}}
={}& \lambda_{\text{hf}}\,
\mathcal{L}_{\text{high-freq}}(I_{\text{rendered}},I_{\text{gt}}) \\
&+ \lambda_{\text{tex}}\,
\mathcal{L}_{\text{texture}}(I_{\text{rendered}},I_{\text{gt}}),
\end{aligned}
\end{equation}
where $\mathcal{L}_{\text{high-freq}} = \|\nabla^2 I_{\text{rendered}} - \nabla^2 I_{\text{gt}}\|_1$ enforces high-frequency consistency via discrete Laplacian operators, and $\mathcal{L}_{\text{texture}} = \|G_\theta {*} I_{\text{rendered}} - G_\theta {*} I_{\text{gt}}\|_1$ uses a bank of Gabor filters $G_\theta$ at orientations $\theta \in \{0^\circ, 45^\circ, 90^\circ, 135^\circ\}$ to penalize texture smearing. We set $\lambda_{\text{hf}}{=}0.1$ and $\lambda_{\text{tex}}{=}0.05$. As with the rest of this appendix, Table~\ref{tab:smart-trust-removal} shows this term is net-negative under held-out evaluation and it is not part of the final configuration.

\end{document}